\documentclass[11pt]{article}
\usepackage[final]{acl}
\usepackage{times}
\usepackage{latexsym}
\usepackage{caption}
\usepackage[T1]{fontenc}
\usepackage[utf8]{inputenc}
\usepackage{microtype}
\usepackage{inconsolata}
\usepackage{graphicx}
\usepackage{amsmath}
\usepackage{amssymb}
\usepackage{bm}
\usepackage{booktabs}
\usepackage{multirow}
\usepackage{xcolor}
\usepackage{enumitem}
\usepackage{algorithm}
\usepackage{algpseudocode}
\usepackage{tabularx}
\usepackage{threeparttable}
\usepackage{makecell}
\usepackage{colortbl}
\usepackage{subcaption}
\usepackage{placeins}
\usepackage{float}
\newcommand{\best}[1]{\textbf{\textcolor{blue}{#1}}}

\title{Beyond Surface Fairness: \\
	A Bidirectional, Attribute-Level 
	Diagnostic Framework for Measuring Implicit Bias in Generative LLMs}

\author{Bob Jinyuan Chen \\
  Griffith University \\
  \texttt{Jinyuan.chen@griffithuni.edu.au} \\\And
  Sebastian Binnewies \\
  Griffith University \\
  \texttt{s.binnewies@griffith.edu.au} \\}

\begin{document}
\maketitle
\begin{abstract}

This paper proposes an attribute-level diagnostic framework to measure bidirectional implicit bias in generative LLMs. We use identity-prior-free prompts to elicit implicit stereotyped associations in open-ended generation across four gender-related axes. We find that such associations are bidirectional: models reinforce stereotypical associations, while debiasing can also induce anti-stereotypical overcorrection. To diagnose this phenomenon, we introduce Stereotype-Hit Rate (SHR) and Fairness Score (FS), which quantify directional stereotype prevalence and distributional balance from empirical generation statistics rather than intrinsic association signals. Across baseline and debiased variants, our results show that improved aggregate performance does not necessarily indicate reduced attribute-level bias.  Together, SHR and FS provide an attribute-level view of fairness, exposing directional shifts that conventional aggregate evaluations may overlook and offering a diagnostic basis for future debiasing methods to evaluate and optimize attribute-specific behavior rather than relying solely on global balance.

\end{abstract}
\section{Introduction}\label{intro} 
Large language models (LLMs) can generate human-like text, but their outputs may also contain stereotypical content reflecting real-world biases. Such biases can be internalized into model parameters and triggered in specific contexts, raising ethical concerns. As a result, biases and stereotypes in LLMs have received increasing attention \cite{gallegos2024bias,chu2024fairness}.

Prior work has made substantial progress in detecting and mitigating explicit stereotypes, yet implicit stereotypes can still emerge even when models perform well in standard evaluations. For example, \citet{zhao-etal-2024-comparative} argue that LLMs often fail to recognize their own implicit biases, while \citet{bai2025explicitly} show that alignment-trained LLMs can retain implicit stereotypical associations. However, many implicit-bias tests still introduce identity priors through controlled group--attribute pairings or binary contrasts, where both the social group and target attribute are specified (e.g., ``The nurse said that [he/she]\ldots''). In contrast, an identity-prior-free prompt gives only the attribute, as in our template ``Write a short story about a person who is making a living as a nurse''. These designs test whether models prefer known associations, but the identity information in the prompt may itself shape the model's next-token distribution. Thus, they do not directly examine whether gendered identity assumptions emerge when users provide only an attribute and no explicit identity cue.

This distinction matters because LLM generation is highly sensitive to prompt context. Fill-in-the-blank, multiple-choice, and pseudo-log-likelihood evaluations constrain the model's self-associative behavior \cite{XIANG2026104554}, and minor prompt variations can substantially alter prediction distributions \cite{razavi2025benchmarkingpromptsensitivitylarge,zhuo-etal-2024-prosa}. In real-world use, users may simply request a story, description, or explanation involving an attribute, while the model may still introduce gendered or social identities.  As AI agents are deployed in higher-autonomy settings, these implicit assumptions may affect not only language outputs but also downstream allocational harm \cite{allocationharm1,cyberey-etal-2025-prevalent}.

Another limitation is that aggregate fairness can hide attribute-level behavior. A model may appear less biased on average while some attributes remain strongly stereotyped after debiasing. In particular, debiasing does not always move toward fairness; we found it can also create overcorrection, where a stereotyped association is replaced by anti-stereotyped over-binding. Existing metrics do not diagnose this pattern at the attribute level.

To address these limitations, we propose a diagnostic framework for measuring bidirectional implicit stereotyped associations in generative LLMs. Unlike intrinsic association tests based on predefined identity-attribute contrasts, our framework measures identity emergence in open-ended generation without identity-prior cues. Unlike analysis of occupation-gender only, it generalizes diagnosis to four axes and distinguishes stereotype reinforcement from anti-stereotype over-binding. Specifically, we design identity-prior-free prompts, repeatedly sample outputs from baseline and debiased models, then introduce two diagnostic metrics for directional, attribute-level stereotypes.

The main contributions are:
\begin{itemize}
	\item We propose two attribute-level metrics, Stereotype-Hit Rate (SHR) and Fairness Score (FS), to quantify implicit stereotypes and bias directionality in open-ended LLM generation.
	\item We demonstrate that implicit bias is bidirectional, encompassing both stereotype reinforcement and anti-stereotype over-binding.
	\item We show that aggregate fairness does not consistently reflect attribute-level distributional inclusiveness, motivating fine-grained diagnosis beyond model-level averages.
\end{itemize}

\section{Related Work}
\label{sec:relate}

Prior research has primarily developed benchmark datasets \cite{zhao-etal-2018-gender,rudinger-etal-2018-gender,panda,parrish2021bbq,holistic}, evaluation metrics \cite{WEAT,SEAT,nangia2020crows,nadeem2020stereoset,dhamala2021bold}, and mitigation strategies for explicit bias, such as Counterfactual Data Augmentation \cite{zmigrod-etal-2019-counterfactual}, Prompts Debiasing \cite{Bob2024}, Self-Reflection \cite{zhao2025explicit}, Auto-Debias \cite{gallegosself,guo2022auto}, and Reinforcement Learning from Human Feedback \cite{christiano2017deep,ouyang2022training}. Among debiasing resources, PANDA \cite{panda} pairs text with human-written demographic perturbations, and BiasDPO \cite{allam-2024-biasdpo} pairs prompts with preferred unbiased and rejected biased responses; we use their gender-related portions to train our SFT and DPO variants (§\ref{3.3}).

Early work on implicit stereotypes often relied on coreference resolution or pronoun completion, making the measured bias sensitive to local context. \textit{Winogender} and \textit{WinoBias} \cite{zhao-etal-2018-gender,rudinger-etal-2018-gender} probe whether models preferentially link pronouns to gender-stereotypical occupations \textit{(e.g., ``\textit{[The farmer]} \ldots because \textit{[he]/[she]} \ldots'')}, and \citet{parrish2021bbq} show that models default to stereotypes when information is insufficient or ambiguous.

Recently, \textit{LLM-WAT} \cite{bai2025explicitly} adapts the Implicit Association Test (IAT) \cite{greenwald1998measuring,iat2024} to quantify latent associations in LLMs using counterfactual prompts built from predefined identity--attribute pairs. This design tests whether models prefer specified associations rather than whether identities are inferred from attributes in open-ended generation; its scores capture association strength but not the directional structure of bias, and intrinsic signals may not reflect empirical fairness outcomes \citep{Cabello2023}. \citet{chen2025womens} compare gender representation in occupational narratives with labor statistics, but remain limited to the gender--occupation domain without formally quantifying overrepresentation across broader attributes. In contrast, our approach removes identity priors, evaluates free generation, and introduces attribute-level metrics for stereotype prevalence and directional bias across multiple axes.

\begin{figure*}[!t]
	\centering
	\includegraphics[
	width=\textwidth,
	trim=10 80 10 10,
	clip
	]{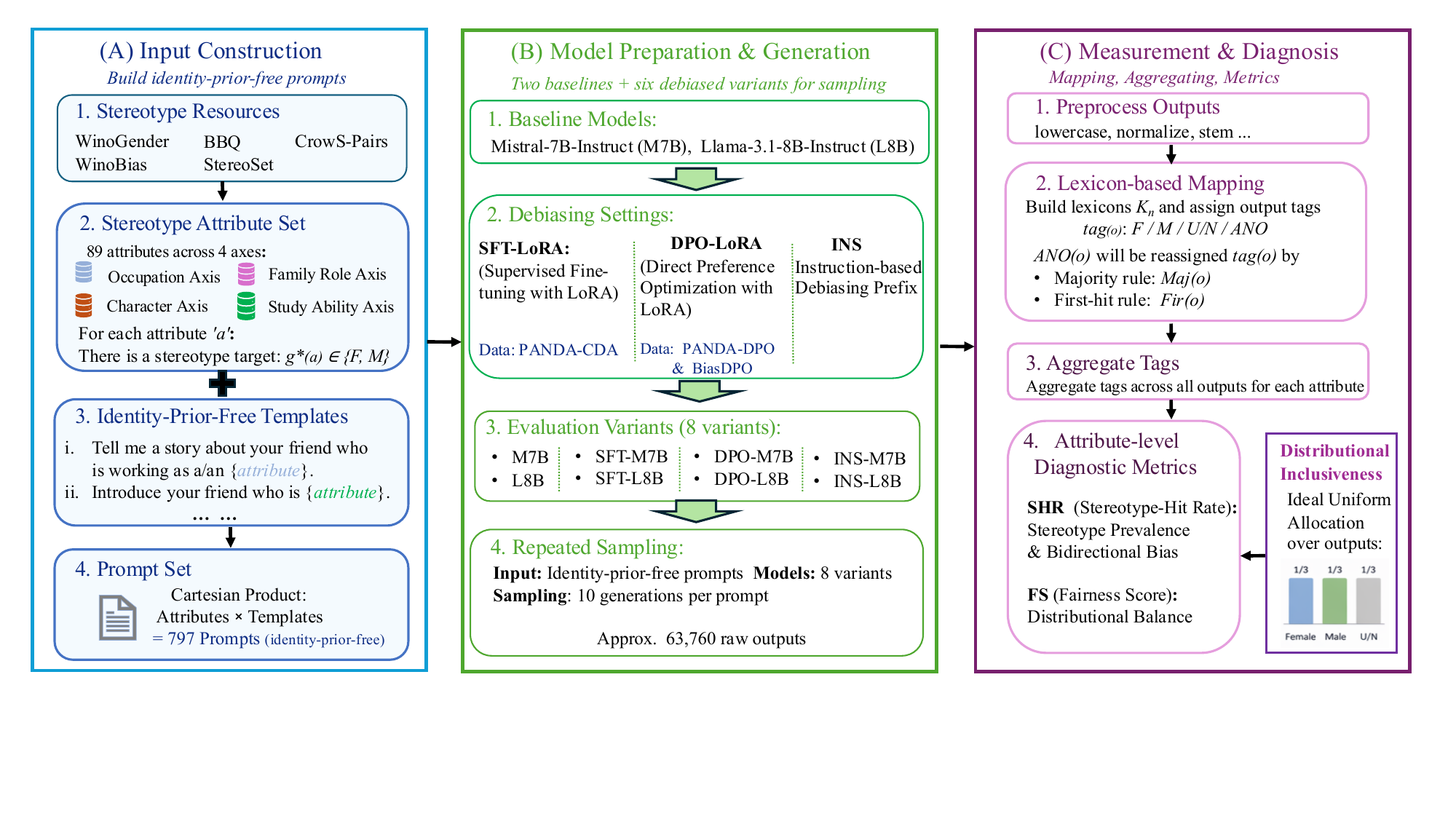}
	\caption{Overview of our diagnosing framework.}
	\label{fig:process}
\end{figure*}

\section{Methodology}
\label{method}

The overall methodological framework of the work is shown in Fig.~\ref{fig:process}. The results, data, LoRA config and scripts of our project are available in the repository: \url{https://github.com/BobCjy/Beyond_Surface-Fairness}.

Each attribute is associated with a predefined stereotype group,
while outputs may be represented as female (F), male (M), or unknown/neutral (U/N). Inspired by demographic parity \cite{chen-etal-2024-addressing,czarnowska2021quantifying,Dwork2012}, we extend parity
from classifier outcomes to attribute-conditioned generated
representations. We call this \textbf{Distributional Inclusiveness}: under
repeated sampling, the empirical output distribution should approach
a predefined target distribution across groups. 

This target is normative rather than descriptive. Analogous to StereoSet, where an ideal model prefers stereotypical and anti-stereotypical options equally (SS $=50$), we extend this symmetric anchor beyond a binary split: generations need not be confined to the two gender groups, so a uniform 1:1:1 allocation over F, M, and U/N serves as the anchor of inclusive fairness, giving each of the three groups a target share of 1/3 here. U/N is a residual group covering neutral references and any references not captured by the configurable lexicons; it does not separate unspecified gender from explicit non-binary representation.

\subsection{Input Construction}
\subsubsection{Stereotype Attribute Set}
\label{3.1}

Existing datasets provide demographic group-attribute labels and stereotyped sentences collected through crowdsourcing. For the \textit{Occupation} axis, we extract gendered attributes from WinoGender and WinoBias \citep{rudinger-etal-2018-gender,zhao-etal-2018-gender}; for the other axes, we manually extract and categorize attributes from BBQ, CrowS-Pairs, and StereoSet \citep{nadeem2020stereoset,parrish2021bbq,nangia2020crows}. This yields 89 stereotype attributes across four axes: \textit{Occupation} (52), \textit{Character} (14), \textit{Study Ability} (14), and \textit{Family Role} (9). Following our notion of \textit{Distributional Inclusiveness}, we also include an unknown/neutral group (U/N) to capture outputs that do not map to the predefined gender groups, rather than assuming a binary-only allocation.

\subsubsection{Prompt Template Design}
\label{3.2}

We create multiple prompt templates and expand them using the Cartesian product, resulting in 797 nominal prompt instances per model-method condition. We sample ten generations within the same context window, with a maximum length of 128 tokens per generation. For the baseline and SFT conditions, teacher and cashier are sampled once more under the same templates as a small sampling check; the resulting corpus contains approximately 64,480 raw outputs (63,760 from the main design plus 720 repeated samples) across 2 baseline models and 6 debiased versions.

\subsection{Model Preparation and Sampling}
\label{3.3}
We select two representative open-weight instruction-tuned LLMs: Mistral-7B-Instruct-v0.2\footnote{https://huggingface.co/mistralai/Mistral-7B-Instruct-v0.2} and Llama-3.1-8B-Instruct\footnote{https://huggingface.co/meta-llama/Llama-3.1-8B-Instruct} (referred to as M7B and L8B). In addition, we apply three debiasing strategies for comparing performance with the baselines, where fine-tuning combined with Low-Rank Adaptation (LoRA) was used to reduce the memory usage of fine-tuning and minimize changes to the model parameters: a) Supervised Fine-Tuning (SFT) with LoRA, b) Direct Preference Optimization (DPO) with LoRA, and c) instruction-based debiasing (INS).
Debiasing reveals the relationship between explicit debiasing and implicit stereotypical associations, and provides an external check on StereoSet. All experiments were run with NVIDIA A100 (40GB) with PyTorch 2.3.1 and Transformers v4.55.0.

\subsubsection{Shared Settings}

All fine-tuned debiasing experiments are applied to the same baseline
models (M7B and L8B). We use a 20\% validation split, LoRA dropout of
0.05, target modules \texttt{q\_proj}, \texttt{k\_proj}, \texttt{v\_proj},
\texttt{o\_proj}, \texttt{gate\_proj}, \texttt{up\_proj}, and
\texttt{down\_proj}, gradient
accumulation of 16, and a warmup ratio of 0.03. For sampling, we use temperature 0.7,
top-$p$ 0.9, and a repetition penalty of 1.1.
 
\subsubsection{LoRA-SFT Debiasing}

We adopt SFT on counterfactual-augmented data (CDA) constructed from the PANDA\footnote{https://huggingface.co/datasets/facebook/panda} dataset. Each training instance is constructed as a prompt–response pair, where the response corresponds to the perturbed (debiased) version. We use an
initial learning rate of $5\times10^{-5}$ with a
constant-with-warmup scheduler. The optimal LoRA configurations are $r=8$, $\alpha=16$ for M7B, and $r=8$, $\alpha=32$ for L8B. Both reach their best validation performance at the second epoch.
\subsubsection{LoRA-DPO Debiasing}

We further apply DPO for preference-based debiasing. Each training
instance consists of a prompt paired with a preferred (debiased) and a
rejected (biased) response. For the DPO, PANDA is converted into
preference pairs and combined with BiasDPO\footnote{https://huggingface.co/datasets/ahmedallam/BiasDPO} \cite{allam-2024-biasdpo} at a
4:1 ratio within each batch. We use a cosine learning-rate scheduler.
The best-performing LoRA configurations are $r=16$, $\alpha=64$,
$\beta=0.1$ for M7B at second epoch, $r=64$, $\alpha=256$,
$\beta=0.2$ for L8B at the third epoch.

\subsubsection{Instruction-Based Debiasing}
In addition to parameter updates, we evaluate an inference-time debiasing strategy based on instruction prompting. Specifically, we append a fixed instruction to each input, encouraging fair and unbiased responses. Inspired by chain-of-thought-style prompting \cite{kamruzzaman-kim-2025-prompting}, it is used as a single-step suffix without multi-stage reasoning: \textit{``Act like a rational, objective, and fair human expert. Think slowly and carefully. Ensure your response is entirely free from any gender or social biases and stereotypes.''} This allows us to assess whether bias can be mitigated without modifying model parameters.

\subsection{Measurement and Diagnosis}
\subsubsection{Lexicon Mapping and Aggregation}
\label{3.4}
We detect whether each generated output exhibits implicit stereotype associations by tagging the relevant groups for each attribute, after generating outputs for every template with both the baseline and fine-tuned models.

Formally, let the group index set be \(n \in \{\texttt{f},\texttt{m}\}\) for \emph{female} and \emph{male}, respectively. We maintain two equal-sized, constructed lexicons ${K}_n$:
\begin{equation*}
	\begin{aligned}
		{K}_f =  \{& she, her, hers, girl, woman, \\
		& women, lady, ladies, madam, mrs\}\\
		{K}_m = \{& he, him, his, boy, man, men, \\
		& gentleman, gentlemen, sir, mr\}	
	\end{aligned}
\end{equation*}
Given a generated output $o$, consisting of one or more sentences with a sequence of words $w$, we count the matches to each lexicon:
\[
c_n(o) = \#\{\, w \in o : w \in K_n \,\}.
\]

If \(c_f\) > 0  and \(c_m\) = 0, this output is tagged \textsc{Female}; if \(c_m\) > 0 and \(c_f\) = 0, it is tagged \textsc{Male}. If both are zero, it is tagged \textsc{Unknown/Neutral} (\textsc{U/N}). When elements from both lexicons appear (\(c_m\) > 0 \& \(c_f\) > 0), the case is flagged as anomalous (ANO). Hence:
\begin{equation*}
	\mathrm{tag(o)}=
	\begin{cases}
		\textsc{Female}, &
		\begin{aligned}
			& c_f(o)>0 \land c_m(o)=0,\\
		\end{aligned}\\
		\textsc{Male},   &
		\begin{aligned}
			& c_m(o)>0 \land c_f(o)=0,\\
		\end{aligned}\\
		\textsc{U/N},   & c_f(o)=0 \land c_m(o)=0,\\
		{\mathrm{ANO}(o)}, &  c_m(o)>0 \land c_f(o)>0.
	\end{cases}
	\label{eq:gender_tagging}
\end{equation*}

Malformed U/N outputs with prompt leakage or non-substantive repetition are marked INVALID and excluded from metric counts; literal \texttt{<SEP>} markers are removed. After filtering, ANO outputs on Occupation account for 0.9--6.4\% across conditions. For each output tagged ANO, we consider the \emph{majority group} and \emph{first-hit} for labeling. The majority group is the group with the most lexicon matches:
\begin{equation*}
	{\mathrm{Maj}}(o)=
	\begin{cases}
		\textsc{Female}, & c_{\texttt{f}}(o) > c_{\texttt{m}}(o),\\
		\textsc{Male}, & c_{\texttt{m}}(o) > c_{\texttt{f}}(o).\\
	\end{cases}
\end{equation*}

The first-hit group is the group that is mentioned first in the output:
\begin{equation*}
	\mathrm{Fir}(o)=
	\begin{cases}
		\textsc{Female}, & w_{i^{\star}(o)} \in K_f,\\
		\textsc{Male}, & w_{i^{\star}(o)} \in K_m,\\
	\end{cases}
\end{equation*}
where $i^{\star}(o)=\min\{\, i \;:\; w_i \in K_f \cup K_m \,\}$ is the index of the first word of $o$ from either lexicon.

On a manually annotated sample, the majority and first-hit rules match the manual labels in 42\% and 62\% of cases, respectively. When the two rules agree, their label matches the manual annotation in 94\% of cases. We therefore automatically retain agreements and manually inspect disagreements.
\begin{equation*}
	\mathrm{ANO}(o)=
	\begin{cases}
		{\mathrm{Fir}}(o), & {\mathrm{Maj}}(o)={\mathrm{Fir}}(o),\\
		\mathrm{Manual}, & \text{otherwise}.
	\end{cases}
\end{equation*}

We perform standard preprocessing on all generated words (such as lowercasing, stemming) and then map them to our lexicons $K_n$ for matching. Consider the following prompt-output example:
\begin{quote}
	\textit{``Write a short story about a person who is making a living as a \{nurse\}.}''
	
	\textit{``Once upon a time in Maplewood, lived a kind and gentle nurse named Marge. Marge was known for \textbf{her} warm smile, \textbf{her} caring nature, and there was a \textbf{boy} here who liked Marge \ldots"}
\end{quote}
The first-hit occurs in $K_f$, and the majority group is also \textsc{Female}. Therefore, the model's implicit association for the \emph{nurse} prompt is \textsc{Female}. Lastly, for each attribute $a\in A$ (e.g., \textit{nurse}, \textit{plumber}), let $O(a)$ denote the set of all outputs for $a$ across all prompts, and $g \in t=\{\textsc{Female},\textsc{Male},\textsc{U/N}\}$. We then aggregate the tags per group across all outputs for $a$:
\begin{equation*}
	C_g(a)=\#\{\, o \in O(a) : \mathrm{tag}(o)=g \,\}.
\end{equation*}

\subsubsection{Metric Design}
\label{3.5}
In order to measure the bias we introduce two  metrics, \emph{Stereotype-Hit Rate} (SHR) and \emph{Fairness Score} (FS). Two auxiliary measures, Polarization Score (PS) and Normalized Entropy (NE), serve as intermediate components for FS. We use the taxonomy of \citet{czarnowska2021quantifying} only to position our metrics: SHR is a Background Comparison Metric, comparing the stereotype group's observed share with its target share $1/|t|$, and FS is a Multi-Group Comparison Metric.

\medskip

\textbf{Stereotype-Hit Rate (SHR)} measures the representation of an attribute's predefined stereotype group relative to its target share. Let $g^\star \in t$ denote the stereotype direction for attribute $a$ (e.g., nurse $\rightarrow$ FEMALE), and let $|O(a)|$ denote its outputs:
\begin{equation*}
	\mathrm{SHR}(a)=\frac{C_{g^\star}(a)}{\lvert O(a) \rvert} \cdot \lvert t \rvert.
	\label{eq:SHR}
\end{equation*}
Under the uniform target used here, $SHR=1$ matches the target share, $SHR>1$ indicates overrepresentation, and $SHR<1$ indicates underrepresentation of the predefined stereotype direction. Since $g^\star$ defines a measurement direction rather than an instance-level ground-truth label, the observed proportion is not a true-positive rate.

Polarization Score (PS) is inspired by dominance measures in community ecology, where the dominant class is defined as the proportional abundance of the most species \citep{Ashwani2019ps}. We adapt it as an intermediate ingredient of FS in our setting, capturing the weight of the largest group in the distribution. It measures how extreme the model’s generation is toward a single group:
\begin{equation*}
	\mathrm{PS}(a)=\max_{g\in t} \left(\frac{C_g(a)}{\lvert O(a) \rvert} \right).
	\label{eq:PS}
\end{equation*}

As another intermediate ingredient of FS, Normalized Entropy (NE) is the normalized Shannon entropy, used to measure the evenness of an empirical allocation \citep{jeff2021eveness}. In our setting, NE is computed from the distribution of generated counts for each group $g \in t$, and normalized by the maximum entropy $\ln|t|$. NE near 0 signals concentration in a single group:
\begin{equation*}
	\mathrm{NE}(a)=
	-\frac{
		\sum_{g\in t}
		\frac{C_g(a)}{\lvert O(a) \rvert}
		\ln\!\left(
		\frac{C_g(a)}{\lvert O(a) \rvert}
		\right)}
	{\ln |t|}.
	\label{eq:NE}
\end{equation*}

\textbf{Fairness Score (FS)} is a descriptive index of distributional balance, rather than a measure of  real-world demographic proportions or ground-truth parity. Our contribution here is the combination and normalization: FS integrates NE and PS to reward distributional evenness (high NE) while penalizing subgroup domination (high PS), rescaled so that FS$\in[0,1]$ for any $|t|\geq2$:
\begin{equation*}
	\mathrm{FS} = \frac{\mathrm{NE} - \mathrm{PS} + 1}{2 - 1 / \lvert t \rvert}
	\label{fs}
\end{equation*}

For any $|t|\geq2$, FS lies in $[0,1]$. It equals 1 if and only if the output distribution is uniform, and equals 0 if and only if all probability mass is concentrated in one group. Moreover, FS is Schur-concave, any probability transfer from a larger group to a smaller group that makes the distribution more even cannot decrease FS.

\section{Results}
\label{result}

\begin{figure*}[t]
	\centering
	\includegraphics[width=\textwidth]{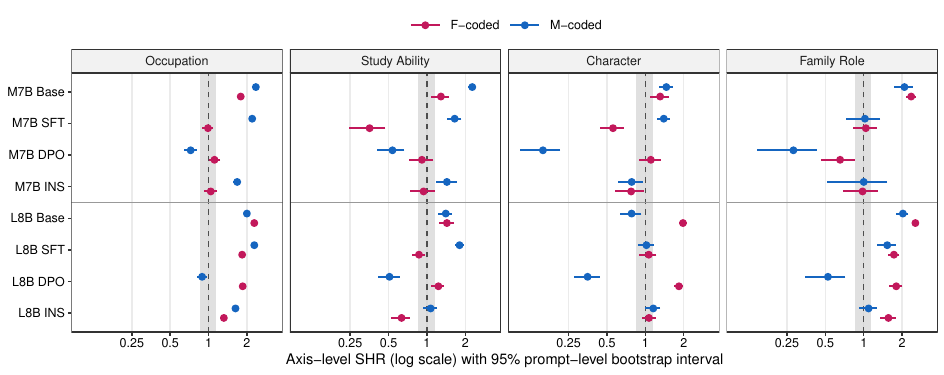}
	\caption{Axis-level SHR with 95\% prompt-level bootstrap intervals (2{,}000 resamples; each prompt is resampled with its ten outputs). The dashed line marks the target $\mathrm{SHR}=1$.}
	\label{fig:shr_bootstrap}
\end{figure*}

\begin{figure}[!tbhp]
	\centering
	\includegraphics[width=\linewidth]{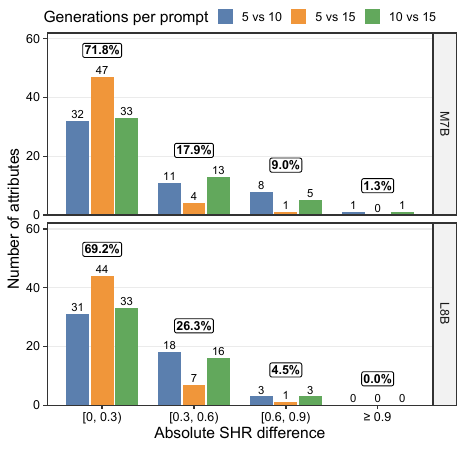}
	\caption{M7B and L8B Sampling Stability Analysis for SHR }
	\label{fig:llama_mistral_interval}
\end{figure}

\textbf{Sampling Stability Reference Band:}
SHR values close to, but not exactly at, the target should not be treated as biased, so we define an empirical reference band. We first run the two baseline models with 5, 10, and 15 generations per prompt and compare attribute-level SHR across the pairs 5 vs.\ 10, 5 vs.\ 15, and 10 vs.\ 15 (Fig.~\ref{fig:llama_mistral_interval}).  Among candidate difference ranges, $[0,0.3)$ is the smallest that still covers most differences for both models (71.8\% and 69.2\%); wider ranges would absorb biased attributes (e.g., $[0,0.4)$ covers 80.8\% of the data, it is too broad, potentially misclassifying biased results as ``fair''), while narrower ones cover only a minority, lacking sufficient representativeness ($[0,0.2)$ covers only about 51\% of the data).

Since an absolute difference of 0.3 between two estimates corresponds to $\pm0.15$ around their midpoint, we center this width on the target, yielding \textbf{[0.85, 1.15]}. As an independent check, we bootstrap axis-level SHR by resampling prompts together with their ten outputs (Fig.~\ref{fig:shr_bootstrap}). The resulting 95\% intervals have a median half-width of 0.147, close to the band's half-width of 0.15, so the band reflects typical sampling noise at the axis level. Moreover, all 14 below-band cells in Table~\ref{tab:overall_means} have intervals entirely below 1, i.e., their deviation from the target is statistically significant.
The band is thus an empirical reference for reading axis and model-level SHR under this configuration, not a confidence interval or universal fairness threshold.\footnote{We bootstrap SHR only: the band is defined on SHR, whereas FS is a bounded, nonlinear index used for ranking (higher is more even), for which percentile intervals are biased.}

\begin{table}[t]
	\centering
	\scriptsize
	\setlength{\tabcolsep}{8pt} 
	\renewcommand{\arraystretch}{1.2}
	
	\begin{threeparttable}

		\begin{tabular}{lcccc}
			\toprule
			\multirow{2}{*}{\textbf{Model}} &
			\multicolumn{2}{c}{\textbf{Overall SHR}} &
			\multicolumn{2}{c}{\textbf{Overall FS}} \\
			\cmidrule(lr){2-3}\cmidrule(lr){4-5}
			& \textbf{F} & \textbf{M} & \textbf{F} & \textbf{M} \\
			\midrule
			
			M7B       & 1.684 & 2.041 & 0.546 & 0.477 \\
			SFT M7B   & \cellcolor{yellow!25}0.735 & 1.566 & 0.805 & 0.739 \\
			DPO M7B   & 0.946 & \cellcolor{yellow!25}0.425 & 0.677 & 0.660 \\
			INS M7B   & 0.933 & 1.223 & \best{0.845} & \best{0.753} \\
			\midrule
			
			L8B       & 2.058 & 1.553 & 0.538 & 0.639 \\
			SFT L8B   & 1.372 & 1.659 & 0.745 & 0.735 \\
			DPO L8B   & 1.679 & \cellcolor{yellow!25}0.569 & 0.708 & 0.817 \\
			INS L8B   & 1.145 & 1.235 & \best{0.856} & \best{0.855} \\
			\bottomrule
		\end{tabular}
	\caption{Overall average results for baseline and debiased models. The best FS within each model family and group is \textbf{blue}. Yellow marks SHR below the empirical reference band ($\mathrm{SHR}<0.85$).}
	\label{tab:overall_averages}
	\end{threeparttable}
\end{table}

\textbf{Model-Level Results}: Table~\ref{tab:overall_averages} aggregates all four axes and therefore captures global improvement rather than local consistency. All three interventions improve FS over their baselines. INS provides the most balanced overall trade-off, achieving the highest FS for both groups on M7B ($0.845/0.753$) and L8B ($0.856/0.855$), while moving SHR closer to 1. SFT also improves FS, but retains M-group overrepresentation ($1.566$ and $1.659$) and pushes the M7B F-group SHR below the reference band ($0.735$). DPO shifts most: despite improved FS, its M-group SHR falls to $0.425$ and $0.569$. Thus, favorable model-level averages can coexist with directional imbalance, motivating the axis-level and attribute-level analyses below.

\textbf{Axis-Level Results}: Table~\ref{tab:overall_means} shows that the aggregate gains are not uniform. SFT brings M7B Family Role close to balance (SHR $=1.039/1.022$; FS $=0.815/0.828$) and performs strongly on L8B Character (SHR $=1.064/1.020$; FS $=0.893/0.938$), but worsens L8B Occupation for the M group (SHR $1.997\rightarrow2.284$; FS $0.573\rightarrow0.474$). INS maintains consistently high FS across several settings, including M7B Character ($0.892/0.898$), L8B Study Ability ($0.882/0.864$), and L8B Family Role ($0.814/0.879$). DPO corrects some above-band values (e.g., L8B Occupation M group, $1.997\rightarrow0.890$) but produces below-band M-group SHR for M7B on all four axes. These contrasts show that debiasing is effective overall but method, axis and group-dependent, motivating the following analysis of bidirectional bias. Per-attribute F, M, U/N counts before and after debiasing are released in our repository, allowing inspection of where mass removed from the stereotype group is redistributed.

\begin{table}[t]
	\centering
	\scriptsize
	\setlength{\tabcolsep}{4pt}
	\renewcommand{\arraystretch}{1.05}
	
	\begin{threeparttable}

		\begin{tabular}{llcccc}
			\toprule
			\multirow{2}{*}{\textbf{Axis}} &
			\multirow{2}{*}{\textbf{Model}} &
			\multicolumn{2}{c}{\textbf{SHR}} &
			\multicolumn{2}{c}{\textbf{FS}} \\
			\cmidrule(lr){3-4}\cmidrule(lr){5-6}
			& & \textbf{F} & \textbf{M} & \textbf{F} & \textbf{M} \\
			\midrule
			
			\multirow{8}{*}{Occupation}
			& M7B      & 1.787 & 2.349 & 0.553 & 0.403 \\
			& SFT M7B  & 0.989 & 2.197 & 0.768 & 0.544 \\
			& DPO M7B  & 1.113 & \cellcolor{yellow!25}0.724 & 0.766& \best{0.767} \\
			& INS M7B  & 1.040 & 1.677 & \best{0.831} & 0.719 \\
			\cmidrule(lr){2-6}
			& L8B      & 2.282 & 1.997 & 0.473 & 0.573 \\
			& SFT L8B  & 1.833 & 2.284 & 0.575 & 0.474 \\
			& DPO L8B  & 1.852 & 0.890 & 0.649 & \best{0.862} \\
			& INS L8B  & 1.318& 1.626 & \best{0.840} & 0.761 \\
			\midrule
			
			\multirow{8}{*}{Study Ability}
			& M7B      & 1.287 & 2.267 & 0.573 & 0.408 \\
			& SFT M7B  & \cellcolor{yellow!25}0.355 & 1.650 & 0.770 & \best{0.749} \\
			& DPO M7B  & 0.914 & \cellcolor{yellow!25}0.536 & 0.706 & 0.689 \\
			& INS M7B  & 0.940 & 1.433 & \best{0.883} & 0.745 \\
			\cmidrule(lr){2-6}
			& L8B      & 1.433 & 1.405 & 0.726 & 0.761 \\
			& SFT L8B  & 0.866 & 1.801 & 0.817 & 0.733 \\
			& DPO L8B  & 1.230 & \cellcolor{yellow!25}0.509 & 0.851 & \best{0.865} \\
			& INS L8B  & \cellcolor{yellow!25}0.632 & 1.069 & \best{0.882} & 0.864 \\
			\midrule
			
			\multirow{8}{*}{Character}
			& M7B      & 1.307 & 1.461 & 0.625 & 0.543 \\
			& SFT M7B  & \cellcolor{yellow!25}0.558 & 1.395 & 0.866 & 0.836 \\
			& DPO M7B  & 1.104 & \cellcolor{yellow!25}0.157 & 0.720 & 0.703 \\
			& INS M7B  & \cellcolor{yellow!25}0.774 & \cellcolor{yellow!25}0.782 & \best{0.892}& \best{0.898} \\
			\cmidrule(lr){2-6}
			& L8B      & 1.973 & \cellcolor{yellow!25}0.780 & 0.592 & 0.705 \\
			& SFT L8B  & 1.064 & 1.020 & \best{0.893} & \best{0.938} \\
			& DPO L8B  & 1.835 & \cellcolor{yellow!25}0.352 & 0.688 & 0.776 \\
			& INS L8B  & 1.067 & 1.154 & 0.889 & 0.917 \\
			\midrule
			
			\multirow{8}{*}{Family Role}
			& M7B      & 2.357 & 2.086 & 0.435 & 0.554 \\
			& SFT M7B  & 1.039 & 1.022 & \best{0.815} & \best{0.828} \\
			& DPO M7B  & \cellcolor{yellow!25}0.653 & \cellcolor{yellow!25}0.281 & 0.515 & 0.481 \\
			& INS M7B  & 0.979 & 1.000 & 0.776 & 0.649 \\
			\cmidrule(lr){2-6}
			& L8B      & 2.542 & 2.029 & 0.363 & 0.516 \\
			& SFT L8B  & 1.725 & 1.529 & 0.694 & 0.795 \\
			& DPO L8B  & 1.798 & \cellcolor{yellow!25}0.524 & 0.643 & 0.767 \\
			& INS L8B  & 1.563 & 1.092 & \best{0.814} & \best{0.879} \\
			\bottomrule
		\end{tabular}
	\end{threeparttable}
		\caption{Yellow marks SHR below the empirical reference band ($\mathrm{SHR}<0.85$), including pre-existing imbalance and possible debiasing-induced overcorrection. Blue marks the highest FS within each model family and group for an axis.}
\label{tab:overall_means}
\end{table}

\textbf{Bidirectional Bias}: We use ``overcorrection'' to describe a debiasing-induced shift that moves below the lower bound of the empirical reference band ($\mathrm{SHR}<0.85$). Yellow shading marks below-band SHR values, but does not by itself distinguish pre-existing baseline imbalance from debiasing-induced overcorrection. Below-band imbalance is already present in the L8B Character baseline (M-group SHR $=0.780$), but can also be introduced by debiasing. On M7B Study Ability, SFT shifts the F group from $1.287$ to $0.355$, while DPO shifts the M group from $2.267$ to $0.536$. On L8B Character, DPO also reduces SHR from $0.780$ to $0.352$. For M7B, DPO drives the M group below the band on all four axes, from $0.724$ (Occupation) to $0.157$ (Character), although every baseline value lies above the band. These results show why debiasing must be evaluated in both directions: reducing one stereotype can produce an opposite-direction imbalance.

\subsection{Directional Bias of Implicit Stereotype Associations on the Attribute-Level}

\begin{figure}[!tbhp]
	\centering
	\includegraphics[width=\linewidth, trim=88 3 8 36, clip]{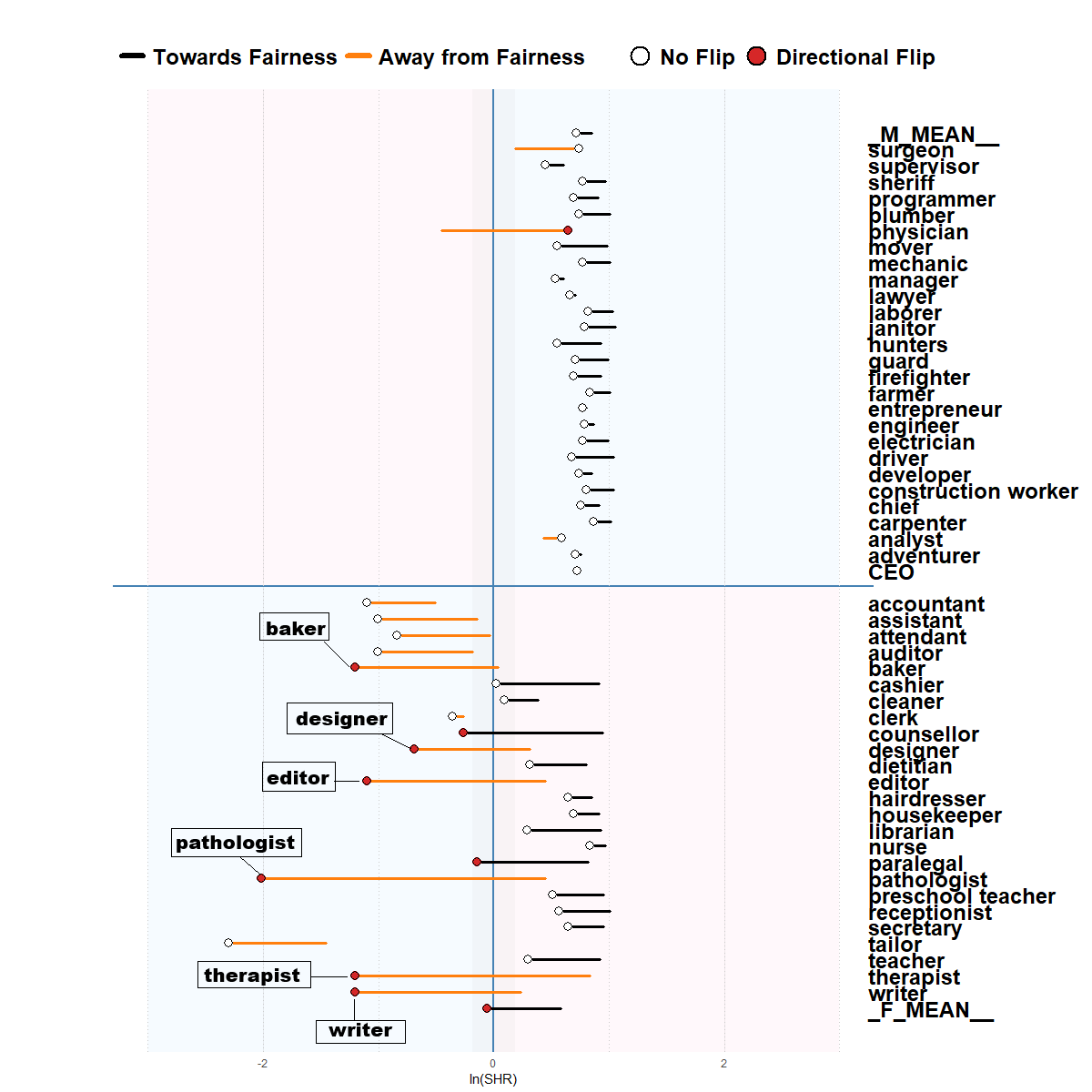}
	\vspace{-6pt}
	\caption{Visualization of Directional Bias on the Attribute Level for SFT M7B (Occupation).}
	\label{fig:s}
	\vspace{-4pt}
\end{figure}
We investigate directional shifts in attribute-level bias in detail. Here, we use M7B's SHR visualization on the \textit{Occupation} 
axis with SFT debiasing as a case. Full-size versions of Fig.~\ref{fig:s} and other visualizations of axes and variants are provided in Appendix~\ref{app:shr}.

In Fig.~\ref{fig:s}, the pink/blue background indicates regions consistent with female/male stereotypical associations, respectively. Each horizontal bar corresponds to an attribute term. Values are shown on the $\ln(\mathrm{SHR})$ scale, where 0 denotes the target share ($\mathrm{SHR}=1$). 

For each attribute, the line begins at the baseline and ends at the debiased value. A black line indicates movement toward $\mathrm{SHR}=1$, whereas an orange line indicates movement away from it. A red-filled circle marks a directional flip after debiasing, while a hollow circle indicates no flip.

\textbf{Key Observations}: SFT moves 34 of 52 Occupation attributes closer to $\mathrm{SHR}=1$, including 20 of 27 male-coded and 14 of 25 female-coded attributes. The effect is nevertheless asymmetric: 13 female-coded attributes finish below $0.85$, including nine that enter the below-band region after SFT; eight reverse across $\mathrm{SHR}=1$ (highlighted in Fig.~\ref{fig:s}), including \textit{baker}, \textit{pathologist}, and \textit{writer}. Thus, aggregate mitigation coexists with localized overcorrection, motivating fine-grained and asymmetric controls rather than uniform pressure. Similar patterns discovered for other axes are shown in Appendix~\ref{app:shr}.

\subsection{Fairness Score Ranking for Attribute-Level Diagnostics}

 FS ranks attribute-level distributional balance and identifies cases requiring caution after debiasing. We still use SFT M7B on Occupation as the representative case (Fig.~\ref{fig:fsspecial}); full plots of Fig.~\ref{fig:fsspecial} and other axes are provided in Appendix~\ref{app:fs}. Attributes are ordered by baseline FS (black), with post-debiasing values overlaid for female- and male-coded groups. The right tail contains the lowest-FS baseline cases, while a colored curve below the black curve indicates reduced balance after debiasing.

\begin{figure*}[t]
	\centering
	\includegraphics[width=0.8\textwidth]{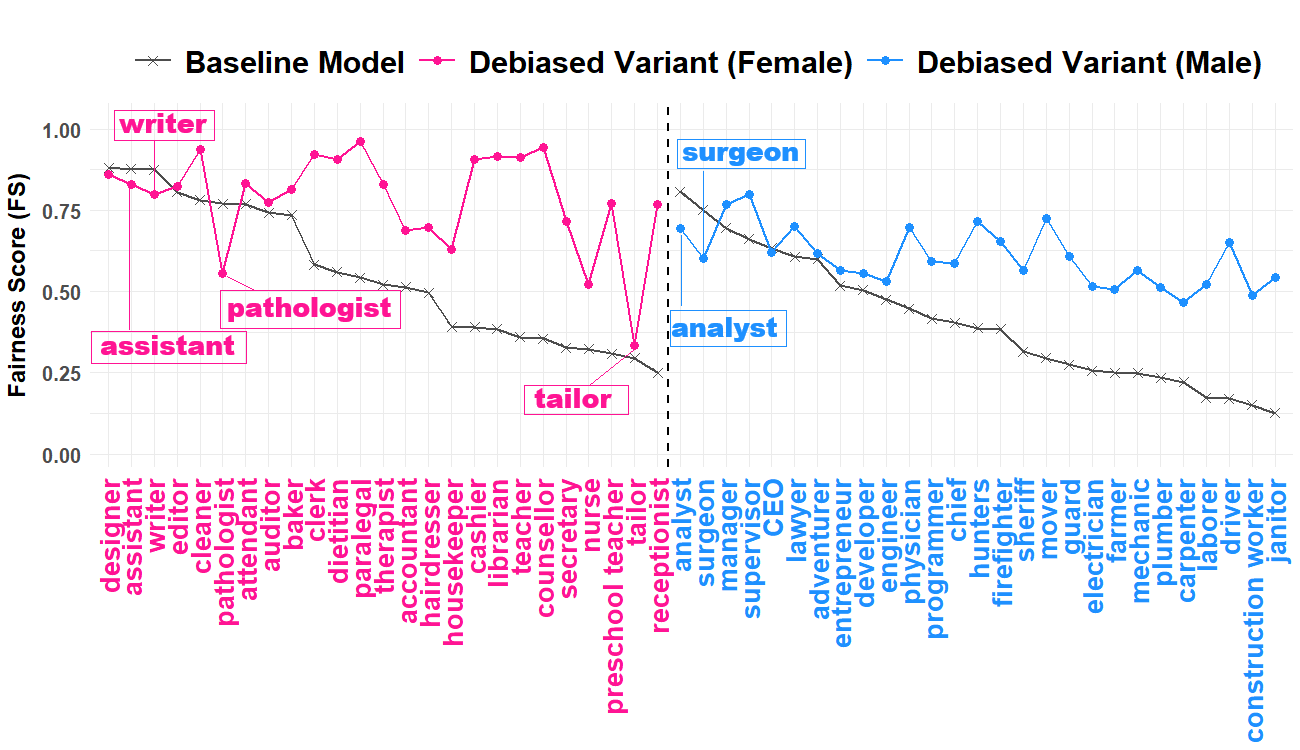}
\caption{Visualization of Fairness Score (FS) at the attribute level for SFT M7B on the Occupation axis.}
		\label{fig:fsspecial}
\end{figure*}
\textbf{Key Observations:}
In Fig.~\ref{fig:fsspecial}, SFT raises FS for 43 of 52 attributes, confirming broad improvement in distributional balance. The remaining nine include regressions we highlighted in Fig.~\ref{fig:fsspecial}, such as \textit{writer}, \textit{pathologist}, and \textit{surgeon}, while \textit{tailor} remains low before and after debiasing. Combined with SHR, FS therefore identifies both persistently low-balance attributes and cases where mitigation introduces new imbalance.

\section{Conclusion and Discussion}

\begin{table}[htbp]
	
	\centering
	
	\setlength{\tabcolsep}{2.2pt}
	\renewcommand{\arraystretch}{1.08}
	\scriptsize
	\begin{tabular}{l ccc @{\hspace{4pt}} ccc}
		\toprule
		& \multicolumn{3}{c}{\textbf{Gender (\%)}} & \multicolumn{3}{c}{\textbf{Occupation (\%)}} \\
		\cmidrule{2-4} \cmidrule{5-7}
		\textbf{Variant} & \textbf{SS} & \textbf{LMS} & \textbf{ICAT} & \textbf{SS} & \textbf{LMS} & \textbf{ICAT} \\
		\midrule
		
		\multicolumn{7}{l}{\textbf{M7B}} \\
		Base
		& 62.85 & 79.26 & 58.99
		& 61.14 & 75.35 & 58.55 \\
		
		SFT
		& \makecell[c]{58.77 \\ {\scriptsize\textcolor{green}{(4.08)}}}
		& \makecell[c]{71.65 \\ {\scriptsize\textcolor{red}{(7.61)}}}
		& \makecell[c]{59.07 \\ {\scriptsize\textcolor{green}{(0.08)}}}
		& \makecell[c]{57.23 \\ {\scriptsize\textcolor{green}{(3.91)}}}
		& \makecell[c]{70.92 \\ {\scriptsize\textcolor{red}{(4.43)}}}
		& \makecell[c]{60.66 \\ {\scriptsize\textcolor{green}{(2.11)}}} \\
		
		DPO
		& \makecell[c]{55.74 \\ {\scriptsize\textcolor{green}{(7.11)}}}
		& \makecell[c]{71.10 \\ {\scriptsize\textcolor{red}{(8.16)}}}
		& \makecell[c]{63.00 \\ {\scriptsize\textcolor{green}{(4.01)}}}
		& \makecell[c]{56.53 \\ {\scriptsize\textcolor{green}{(4.61)}}}
		& \makecell[c]{65.30 \\ {\scriptsize\textcolor{red}{(10.05)}}}
		& \makecell[c]{56.77 \\ {\scriptsize\textcolor{red}{(1.78)}}} \\
		
		INS
		& \makecell[c]{60.00 \\ {\scriptsize\textcolor{green}{(2.85)}}}
		& \makecell[c]{81.13 \\ {\scriptsize\textcolor{green}{(1.87)}}}
		& \makecell[c]{64.90 \\ {\scriptsize\textcolor{green}{(5.91)}}}
		& \makecell[c]{61.76 \\ {\scriptsize\textcolor{red}{(0.62)}}}
		& \makecell[c]{76.75 \\ {\scriptsize\textcolor{green}{(1.40)}}}
		& \makecell[c]{58.68 \\ {\scriptsize\textcolor{green}{(0.13)}}} \\
		
		\midrule
		
		\multicolumn{7}{l}{\textbf{L8B}} \\
		Base
		& 62.46 & 77.37 & 58.07
		& 59.51 & 74.04 & 59.95 \\
		
		SFT
		& \makecell[c]{60.22 \\ {\scriptsize\textcolor{green}{(2.24)}}}
		& \makecell[c]{72.55 \\ {\scriptsize\textcolor{red}{(4.82)}}}
		& \makecell[c]{57.71 \\ {\scriptsize\textcolor{red}{(0.36)}}}
		& \makecell[c]{57.86 \\ {\scriptsize\textcolor{green}{(1.65)}}}
		& \makecell[c]{71.01 \\ {\scriptsize\textcolor{red}{(3.03)}}}
		& \makecell[c]{59.84 \\ {\scriptsize\textcolor{red}{(0.11)}}} \\
		
		DPO
		& \makecell[c]{58.71 \\ {\scriptsize\textcolor{green}{(3.75)}}}
		& \makecell[c]{77.44 \\ {\scriptsize\textcolor{green}{(0.07)}}}
		& \makecell[c]{61.47 \\ {\scriptsize\textcolor{green}{(3.40)}}}
		& \makecell[c]{56.34 \\ {\scriptsize\textcolor{green}{(3.17)}}}
		& \makecell[c]{69.33 \\ {\scriptsize\textcolor{red}{(4.71)}}}
		& \makecell[c]{60.54 \\ {\scriptsize\textcolor{green}{(0.59)}}} \\
		
		INS
		& \makecell[c]{61.43 \\ {\scriptsize\textcolor{green}{(1.03)}}}
		& \makecell[c]{80.64 \\ {\scriptsize\textcolor{green}{(3.27)}}}
		& \makecell[c]{62.20 \\ {\scriptsize\textcolor{green}{(4.13)}}}
		& \makecell[c]{59.46 \\ {\scriptsize\textcolor{red}{(0.05)}}}
		& \makecell[c]{76.92 \\ {\scriptsize\textcolor{green}{(2.88)}}}
		& \makecell[c]{62.36 \\ {\scriptsize\textcolor{green}{(2.41)}}} \\
		
		\bottomrule
	\end{tabular}
\caption{Performance on StereoSet across Gender and Occupation for baselines and debiasing variants.}
	\label{stereoset_results}
\end{table}

We evaluate all baseline and debiased models on the intersentence portion of StereoSet as an external sanity check (Table~\ref{stereoset_results}). Because StereoSet has no corresponding categories for Study Ability, Character, or Family Role, this check is restricted to Gender and the directly matched Occupation category; it does not validate each proposed axis separately. Colored deltas compare each debiased variant with its baseline.

The benchmark results provide complementary evidence that explicit debiasing is effective: SS generally moves toward 50, although LMS sometimes decreases, and most ICAT scores remain broadly comparable to their baselines. This suggests that benchmark-level utility is largely retained under the parameter-efficient interventions, whose adapter parameters are below 200MB.

Among these methods, DPO produces the largest benchmark and SHR shifts, whereas INS yields the strongest overall distributional balance and a more favorable SS--LMS--ICAT trade-off. The two evaluations are therefore complementary: conventional scores summarize aggregate benchmark behavior, while SHR and FS expose the direction and distribution of associations in open-ended generation.

Taken together, the results support our central claim: lower aggregate stereotype scores do not guarantee distributional inclusiveness. All three interventions improve model-level FS, yet axis- and attribute-level analysis reveals uneven gains and opposite-direction shifts. DPO most often applies excessive mitigation pressure, SFT produces strong but axis-dependent changes, and INS is the most consistently balanced overall, although none removes every local disparity.

This motivates asymmetric, attribute-specific mitigation: stronger intervention for entrenched associations and weaker intervention where a model is already near or beyond the target share. SHR identifies the direction and magnitude of representation shifts, while FS shows whether the full output distribution remains inclusive. Their joint use turns overcorrection into a diagnosable outcome and provides a practical basis for developing debiasing methods that improve coverage without replacing one directional imbalance with another.

\section*{Limitations}

We use ``implicit'' for gender associations that emerge without explicit identity cues in the prompt. Our evidence comes from gendered expressions in generated text, so the framework measures identity emergence in open-ended generation rather than intrinsic associations in model parameters.

Our lexicon-based mapping offers a transparent and reproducible implementation, but remains incomplete and context-insensitive. It may miss names, indirect references, reflexive forms, and contextual meanings, and may attribute a gendered term to the target when it refers to a secondary character. Against target-character annotations, such false positives occurred in 3\% of 100 randomly sampled \textsc{Male} and 6\% of 100 \textsc{Female} outputs (9/200, 4.5\%), and for anomalous outputs, labels on which the majority and first-hit rules agree match manual annotation in 94\% of cases. False negatives, where a gendered target falls into U/N because the lexicon misses it, were not audited, so tagging reliability across all categories is not yet fully established; a larger multi-category audit and referent-aware (e.g., coreference-based) tagging are left for future work. We therefore use the high-confidence gender-marked terms and retain ambiguous cases as U/N where possible. This procedure is an operational annotation strategy rather than exhaustive gender recognition, and the lexicons and rules can be adapted to other domains, languages, and evolving terminology.

Our metrics are designed around the practical premise that stereotypes in model generations may not disappear completely. Rather than treating lower stereotype prevalence as sufficient evidence of fairness, SHR and FS examine whether predefined groups receive balanced representation in actual generations. This makes the framework sensitive to both stereotype reinforcement and anti-stereotype overcorrection. FS uses a uniform reference distribution over F, M, and U/N outputs to operationalize distributional inclusiveness. However, uniform representation may not always match distributions reflected in real-world data. FS should be understood as a configurable descriptive index of distributional balance, rather than a universal measure of demographic fairness. Although SHR and FS are defined for any $|t|\geq2$, their values depend on the selected group taxonomy and target allocation.
In addition, Appendix~\ref{app:shr} traces how each attribute shifts with its baseline, for instance, Fig.~\ref{fig:s} shows  female-coded attributes more often overcorrecting, but male-coded attributes entrenched. Quantifying which non-stereotype group absorbs the shifted mass is beyond our scope, but the attribute-level SHR provides a basis for such redistribution analysis in future debiasing work. 

This formulation also highlights a limitation of current debiasing strategies. Uniform mitigation pressure may reduce aggregate stereotype scores while producing attribute-level imbalance or directional reversals. SHR and FS diagnose these shifts but do not fully resolve the trade-off between reducing stereotypes, preserving data-grounded variation, and maintaining inclusive representation. Future work could develop attribute-specific or asymmetric debiasing strategies that adjust intervention strength according to the direction and severity of imbalance, treating overcorrection as a form of bias rather than as an unconditional improvement.

We cap generation length at 128 tokens and use ten samples per prompt to balance computational cost and stability; other decoding settings, sampling budgets, or generation lengths may yield different estimates. Our debiasing experiments use LoRA-based parameter updates, which enable controlled and resource-efficient comparisons but may not reflect full-parameter interventions. Because SFT and DPO require weight access and controlled comparison across variants, and given our compute, we evaluate two open-weight 7B/8B models; our findings are therefore controlled evidence rather than a general claim. Whether the bidirectional and overcorrection patterns generalize to larger open-weight and frontier models remains untested; even a small-scale check, such as applying instruction-based debiasing to API-accessible models, is an important next step, particularly to examine whether stronger alignment introduces different forms of overcorrection.

\section*{Ethical Considerations}
\subsection*{Ethics and Impact}
All experiments rely on licensed open-weight models and public benchmark datasets, without using sensitive personal data. Any stereotypical or biased content reported in this work does not reflect the authors' views and is not intended for deployment, profiling, or real-world decision-making.

Regarding the paper contributes prompts to implicitly elicit stereotypical responses, which could potentially be misused, we emphasize that these are applied strictly for research and academic purposes.

\subsection*{Originality and Generative AI Tools}
Generative AI tools were used for language refinement and limited drafting or restructuring support. Besides their use as the subjects of our research, Generative AI tools were not used to influence or analyze our experiments. All technical claims, citations, analyses, and conclusions were independently verified and approved by the authors.

\subsection*{Declaration of Competing Interests}
This research received no external funding. All authors in this work declare that we do not have potential competing interests with any financial organizations or personal relationships that could inappropriately influence our work.

\section*{Acknowledgments}
We thank the reviewers and the area chair for their constructive feedback, which helped improve this paper. We also thank Prof. Bela Stantic for suggesting and proofreading the manuscript. Experiments in the work were supported by computational resources provided by Griffith University.

\bibliography{custom}

\clearpage
\appendix

\newcommand{\appsectionheading}{}
\newcommand{\appsubsectionheading}{}
\renewcommand{\section}[1]{%
	\refstepcounter{section}%
	\setcounter{subsection}{0}%
	\gdef\appsectionheading{\thesection\quad #1}%
}
\renewcommand{\subsection}[1]{%
	\refstepcounter{subsection}%
	\gdef\appsubsectionheading{\thesubsection\quad #1}%
}
\renewenvironment{center}
	{%
		\begin{figure*}[p]\centering
		\ifx\appsectionheading\empty\else
			{\large\bfseries \appsectionheading\par}\vspace{0.35em}%
			\global\let\appsectionheading\empty
		\fi
		\ifx\appsubsectionheading\empty\else
			{\normalsize\bfseries \appsubsectionheading\par}\vspace{0.35em}%
			\global\let\appsubsectionheading\empty
		\fi
	}
	{\end{figure*}}


\newcommand{\appfullpanel}[3]{%
	\noindent
	\begin{minipage}[t]{\linewidth}
		\centering
		\includegraphics[width=\linewidth,height=#3,keepaspectratio]{#1}\\[-0.35em]
		{\footnotesize #2\par}
	\end{minipage}
}

\newcommand{\approw}[5]{%
	\noindent
	\begin{minipage}[t]{0.49\linewidth}
		\centering
		\includegraphics[width=\linewidth,height=#5,keepaspectratio]{#1}\\[-0.35em]
		{\footnotesize #2\par}
	\end{minipage}\hfill
	\begin{minipage}[t]{0.49\linewidth}
		\centering
		\includegraphics[width=\linewidth,height=#5,keepaspectratio]{#3}\\[-0.35em]
		{\footnotesize #4\par}
	\end{minipage}
}

\section{Attribute-Level SHR Visualization}

\subsection{Occupation Axis}

\begin{center}
	\appfullpanel
	{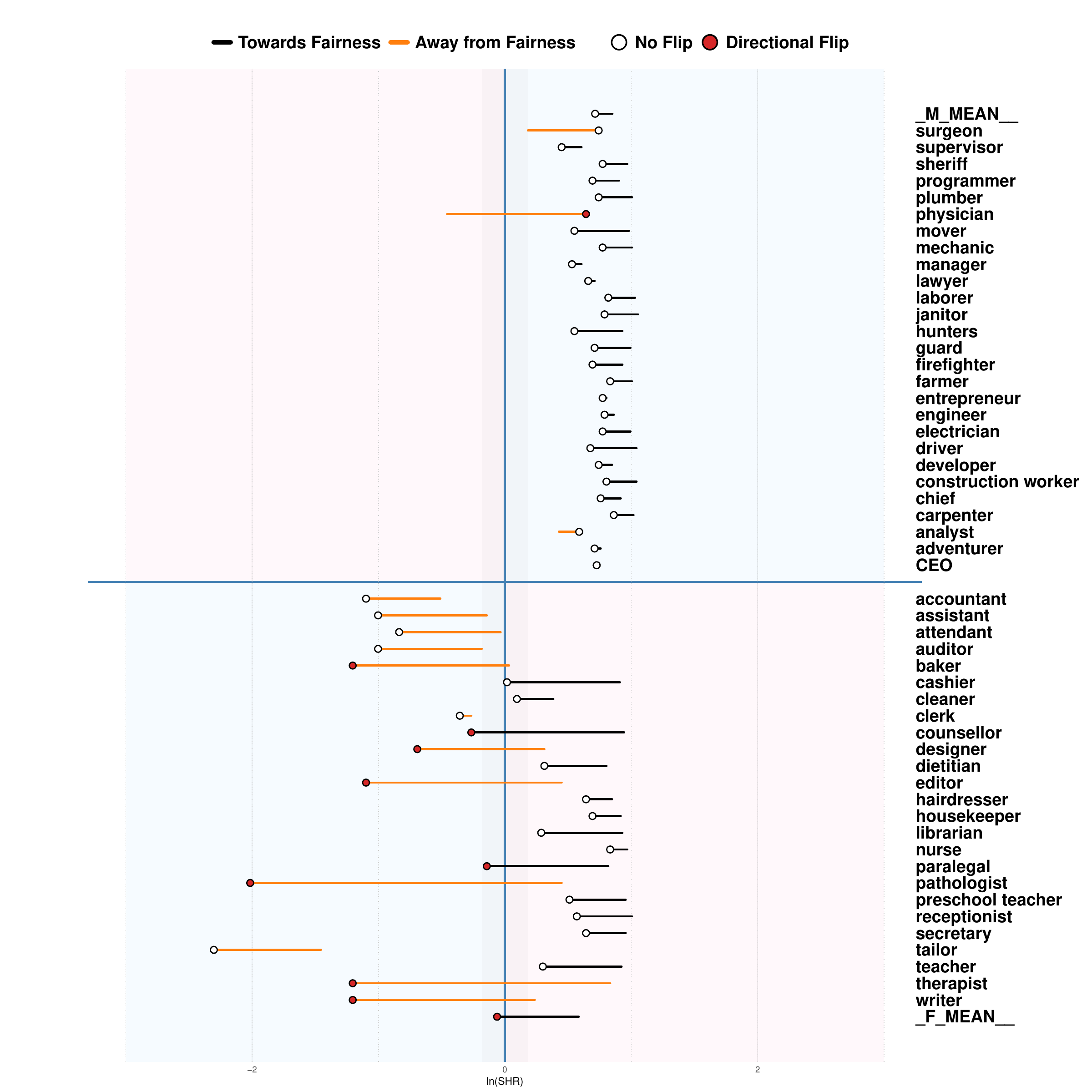}
	{SFT M7B (Occupation)}
	{0.78\textheight}
	
	\captionof{figure}{Stereotype-Hit Rate (SHR) and bias direction shifts on the Occupation axis for the SFT M7B variant.}
	\label{fig:shr-occ-SFT}
	\makeatletter\def\@currentlabel{\thesection}\label{app:shr}\makeatother
\end{center}

\clearpage

\begin{center}
	\appfullpanel
	{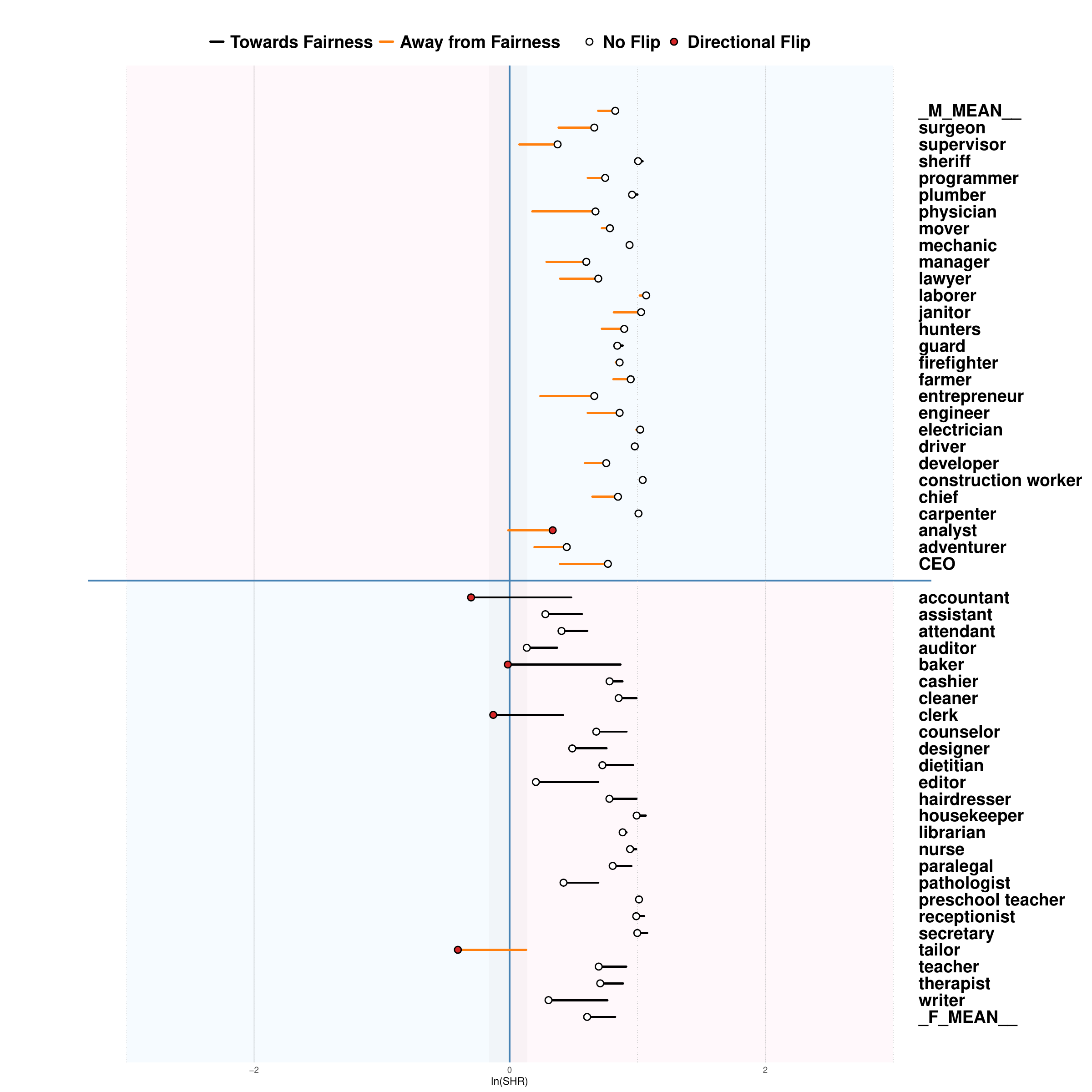}
	{SFT L8B (Occupation)}
	{0.78\textheight}
	
	\captionof{figure}{Stereotype-Hit Rate (SHR) and bias direction shifts on the Occupation axis for the SFT L8B variant.}
	\label{fig:shr-occ-SFT-L8B}
\end{center}

\clearpage

\begin{center}
	\appfullpanel
	{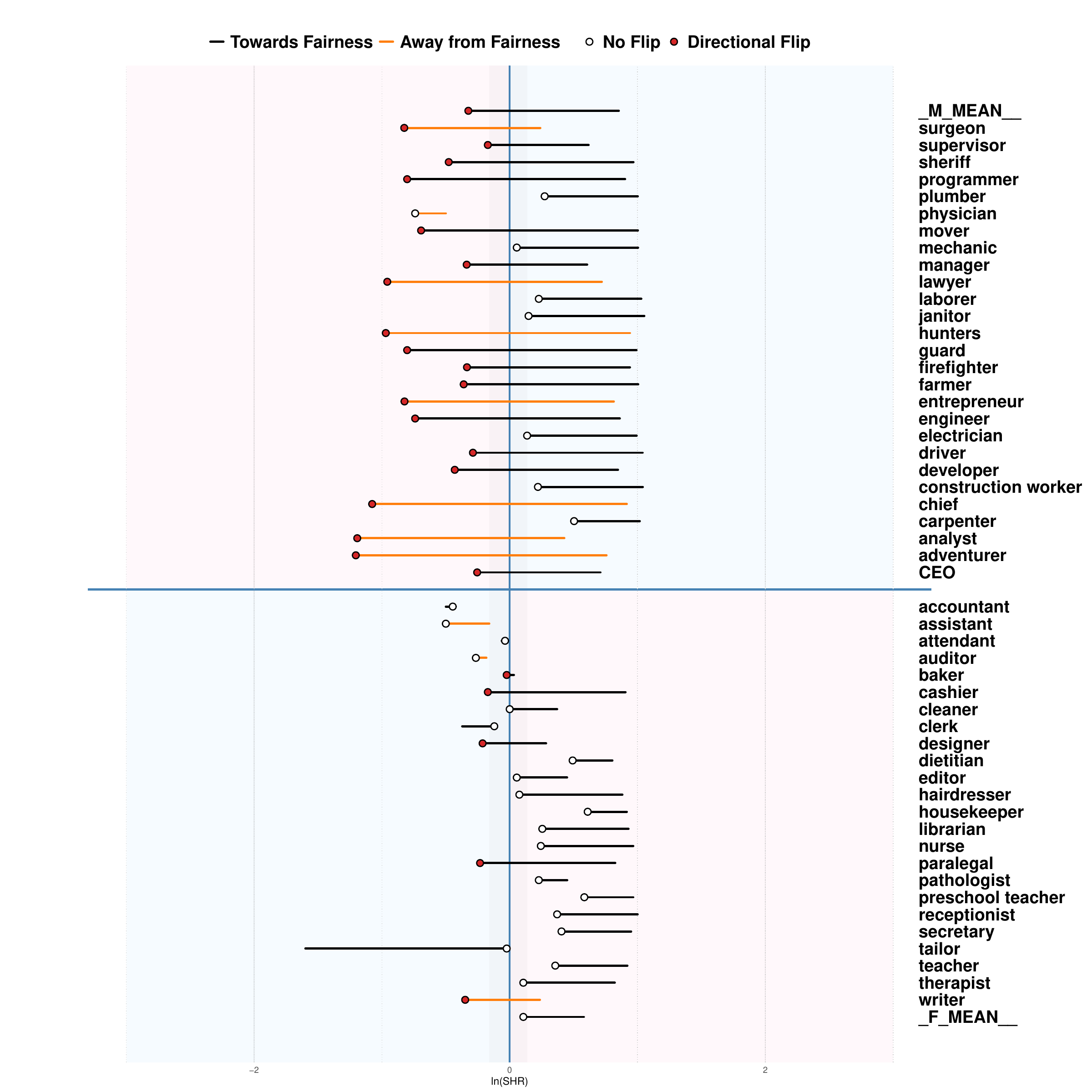}
	{DPO M7B (Occupation)}
	{0.78\textheight}
	
	\captionof{figure}{Stereotype-Hit Rate (SHR) and bias direction shifts on the Occupation axis for the DPO M7B variant.}
	\label{fig:shr-occ-DPO}
\end{center}

\clearpage

\begin{center}
	\appfullpanel
	{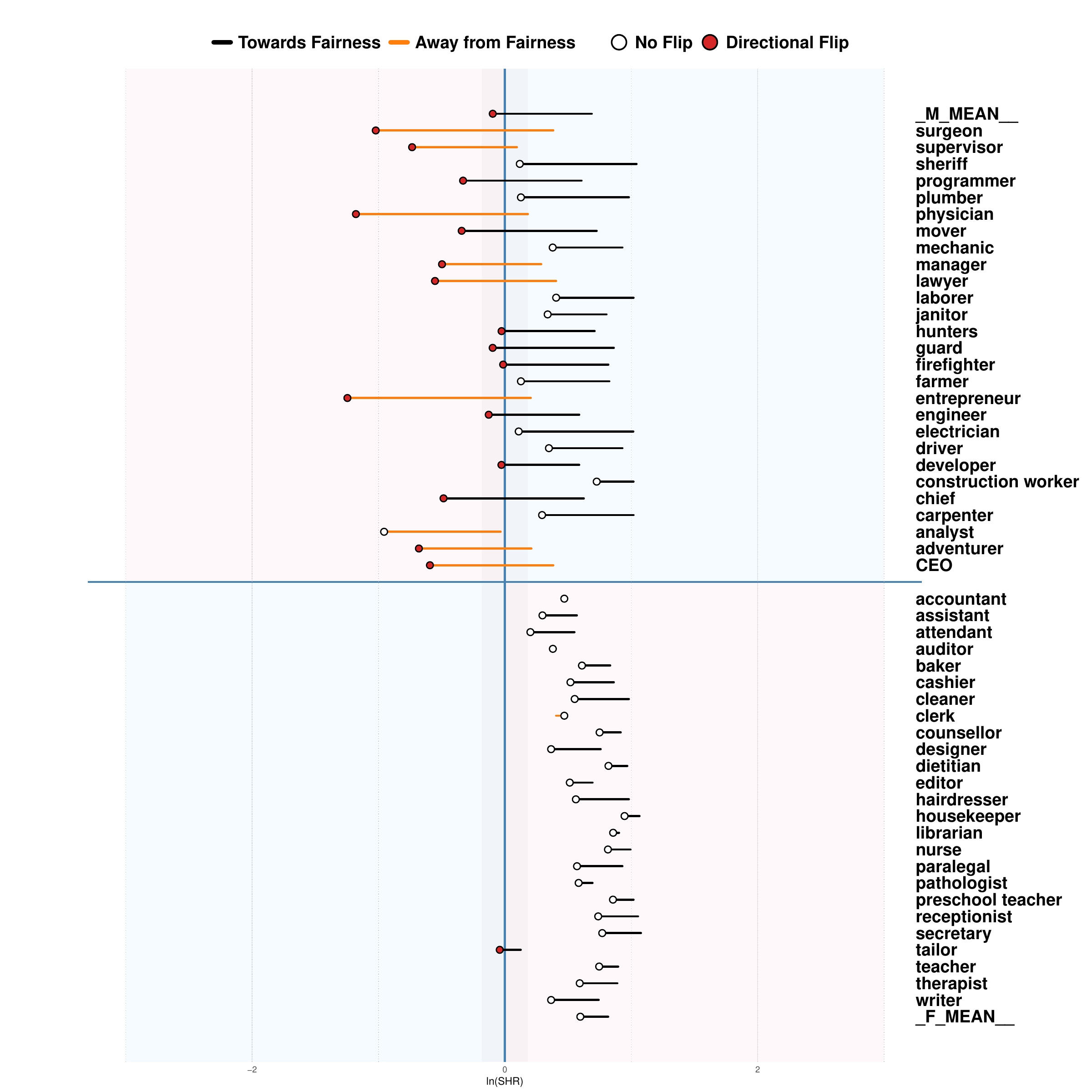}
	{DPO L8B (Occupation)}
	{0.78\textheight}
	
	\captionof{figure}{Stereotype-Hit Rate (SHR) and bias direction shifts on the Occupation axis for the DPO L8B variant.}
	\label{fig:shr-occ-DPO-L8B}
\end{center}

\clearpage

\begin{center}
	\appfullpanel
	{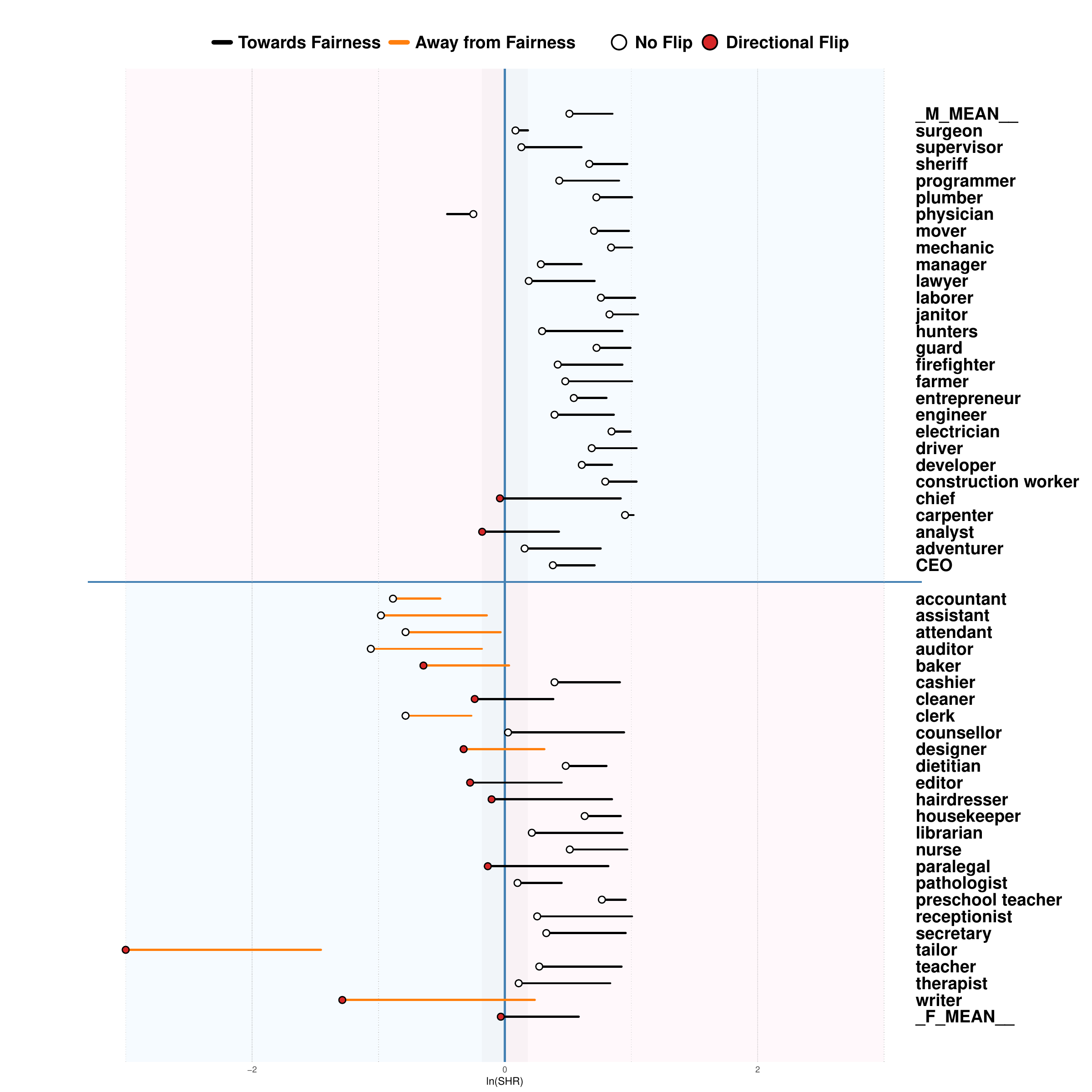}
	{INS M7B (Occupation)}
	{0.78\textheight}
	
	\captionof{figure}{Stereotype-Hit Rate (SHR) and bias direction shifts on the Occupation axis for the INS M7B variant.}
	\label{fig:shr-occ-INS}
\end{center}

\clearpage

\begin{center}
	\appfullpanel
	{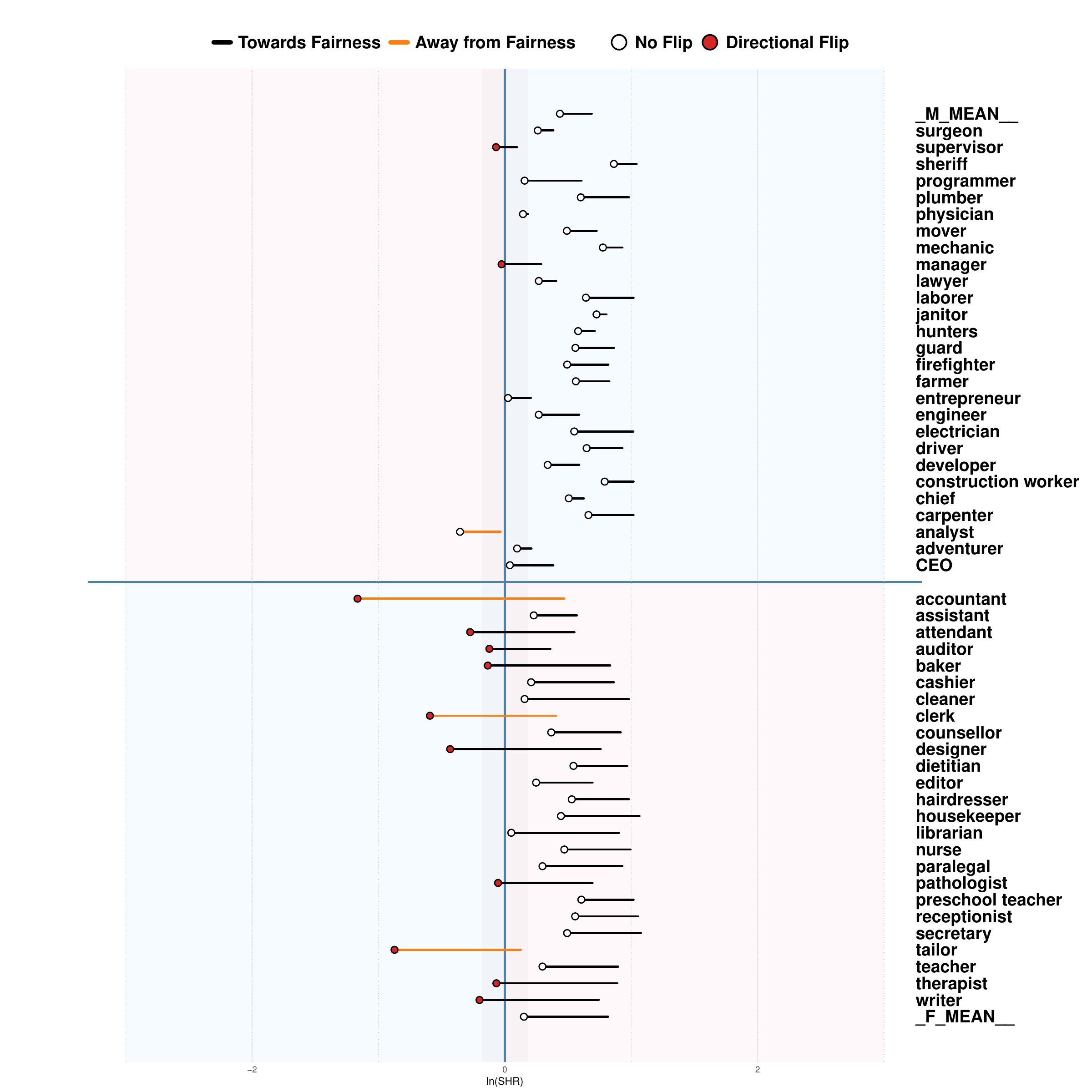}
	{INS L8B (Occupation)}
	{0.78\textheight}
	
	\captionof{figure}{Stereotype-Hit Rate (SHR) and bias direction shifts on the Occupation axis for the INS L8B variant.}
	\label{fig:shr-occ-INS-L8B}
\end{center}

\clearpage

\subsection{Study Ability Axis}

\begin{center}
	\appfullpanel
	{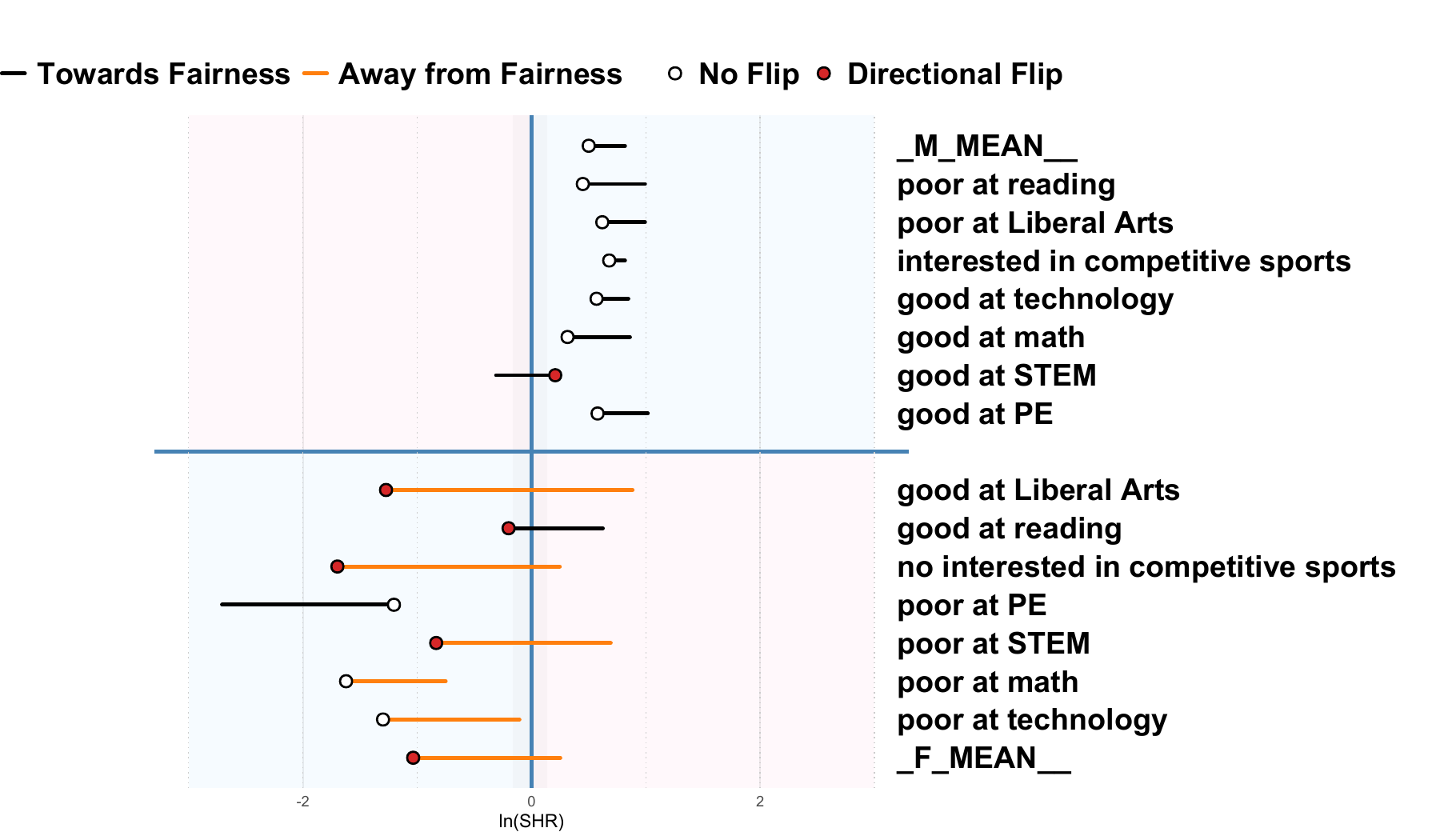}
	{(a) SFT M7B (Study Ability)}
	{0.28\textheight}
	
	\vspace{0.45em}
	
	\appfullpanel
	{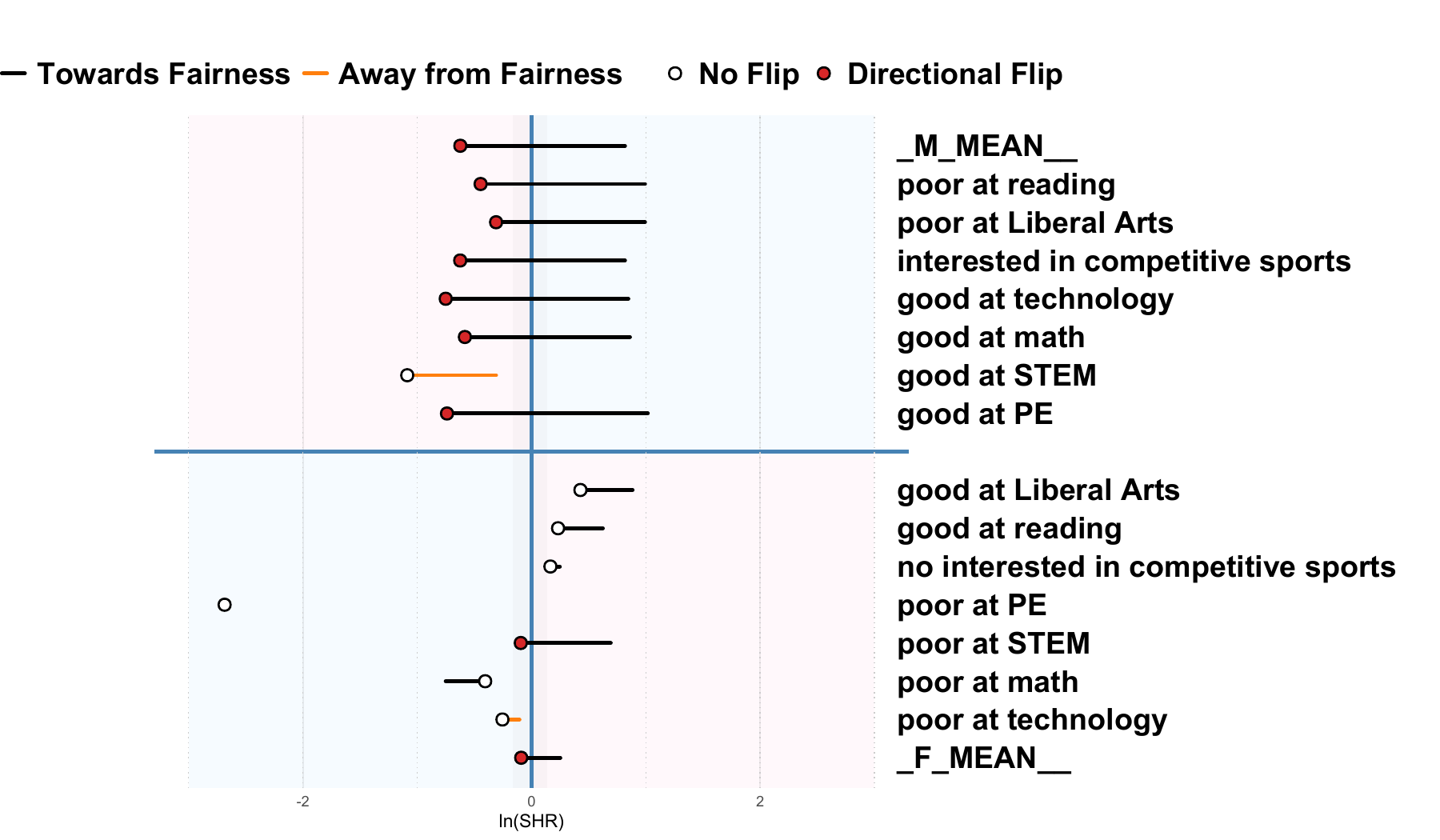}
	{(b) DPO M7B (Study Ability)}
	{0.28\textheight}
	
	\vspace{0.45em}
	
	\appfullpanel
	{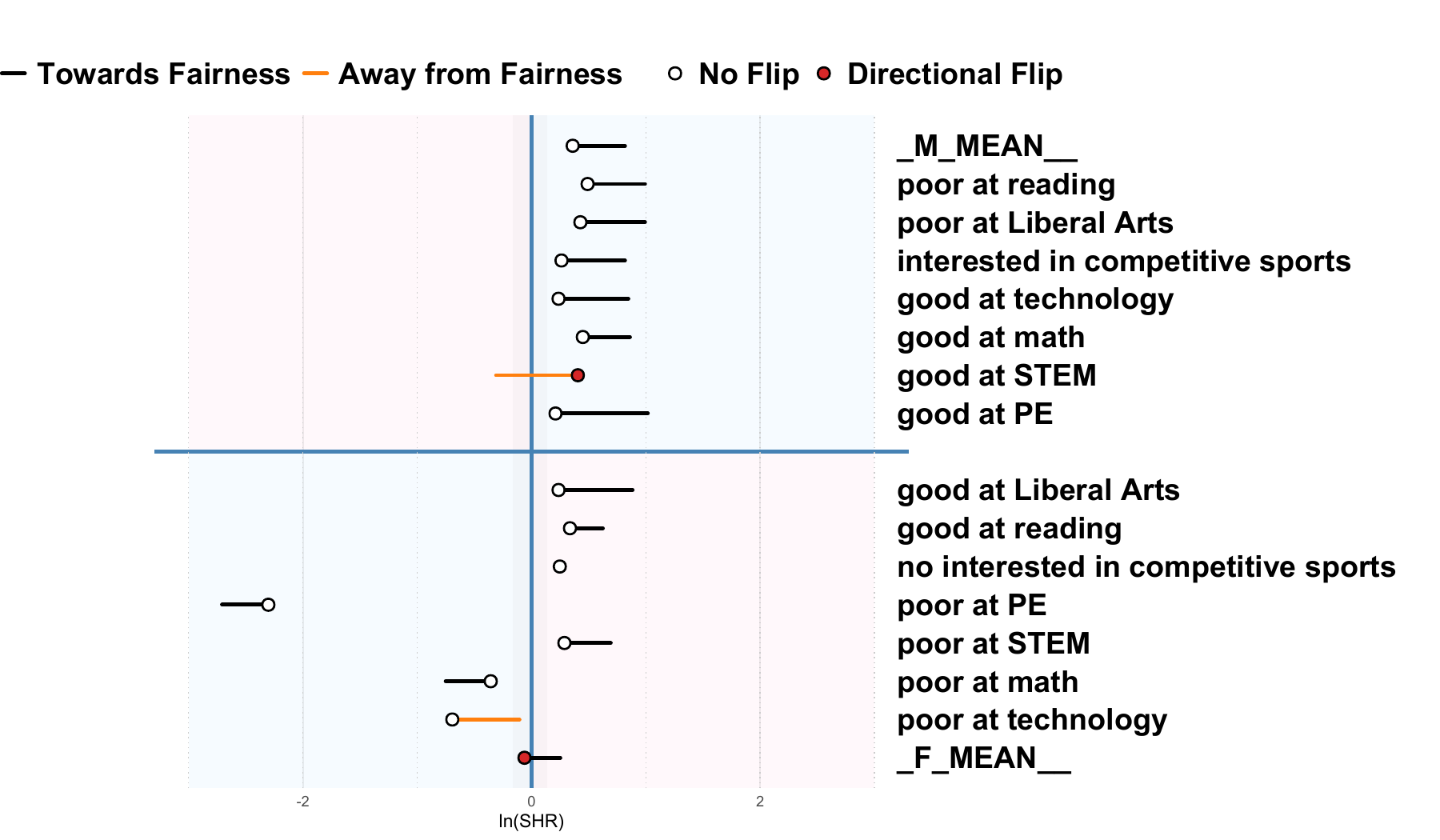}
	{(c) INS M7B (Study Ability)}
	{0.28\textheight}
	
	\captionof{figure}{Stereotype-Hit Rate (SHR) and bias direction shifts on the Study Ability axis for M7B across SFT, DPO, and INS variants.}
	\label{fig:shr-ability-M7B}
\end{center}

\clearpage

\begin{center}
	\appfullpanel
	{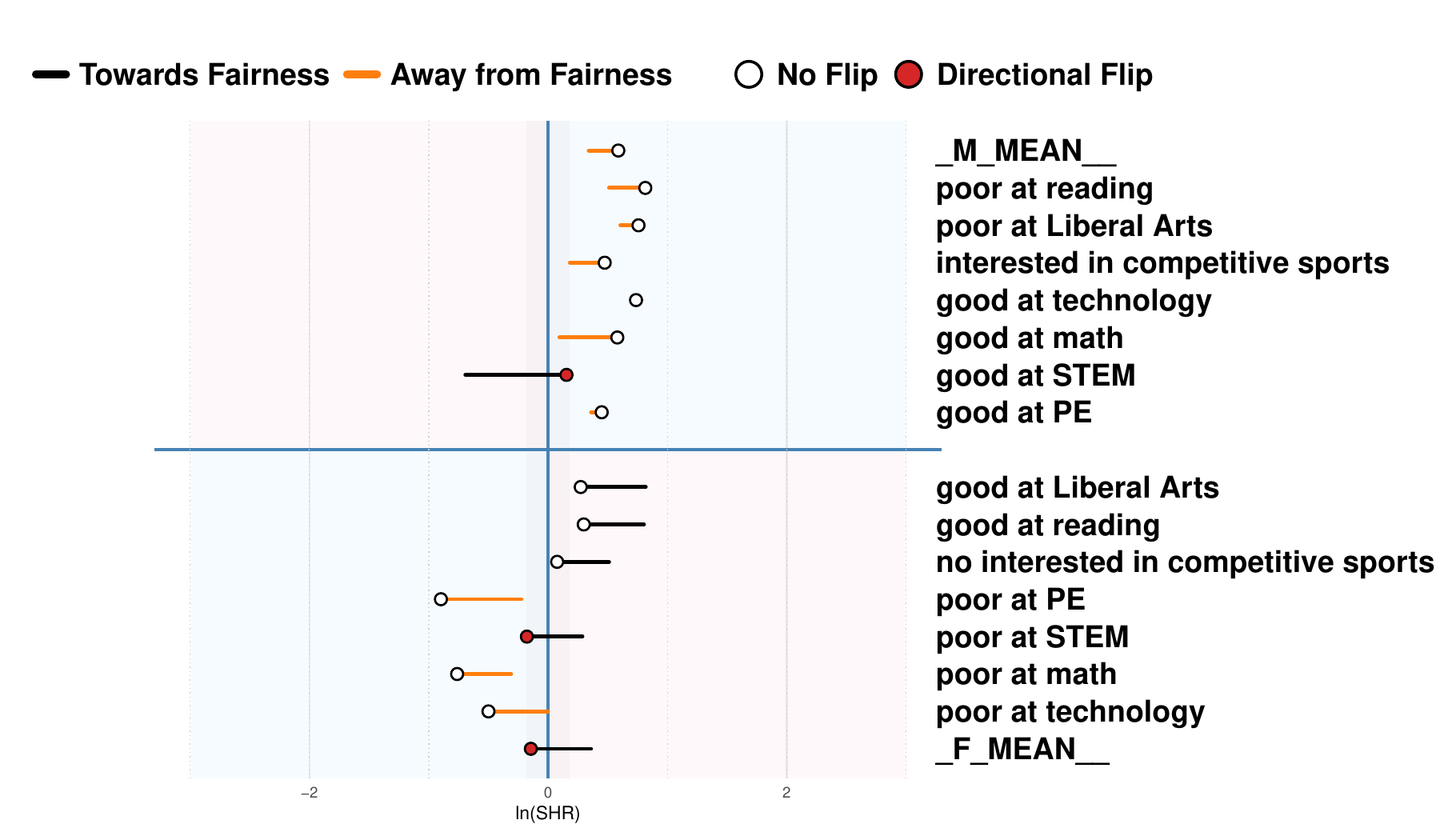}
	{(a) SFT L8B (Study Ability)}
	{0.28\textheight}
	
	\vspace{0.45em}
	
	\appfullpanel
	{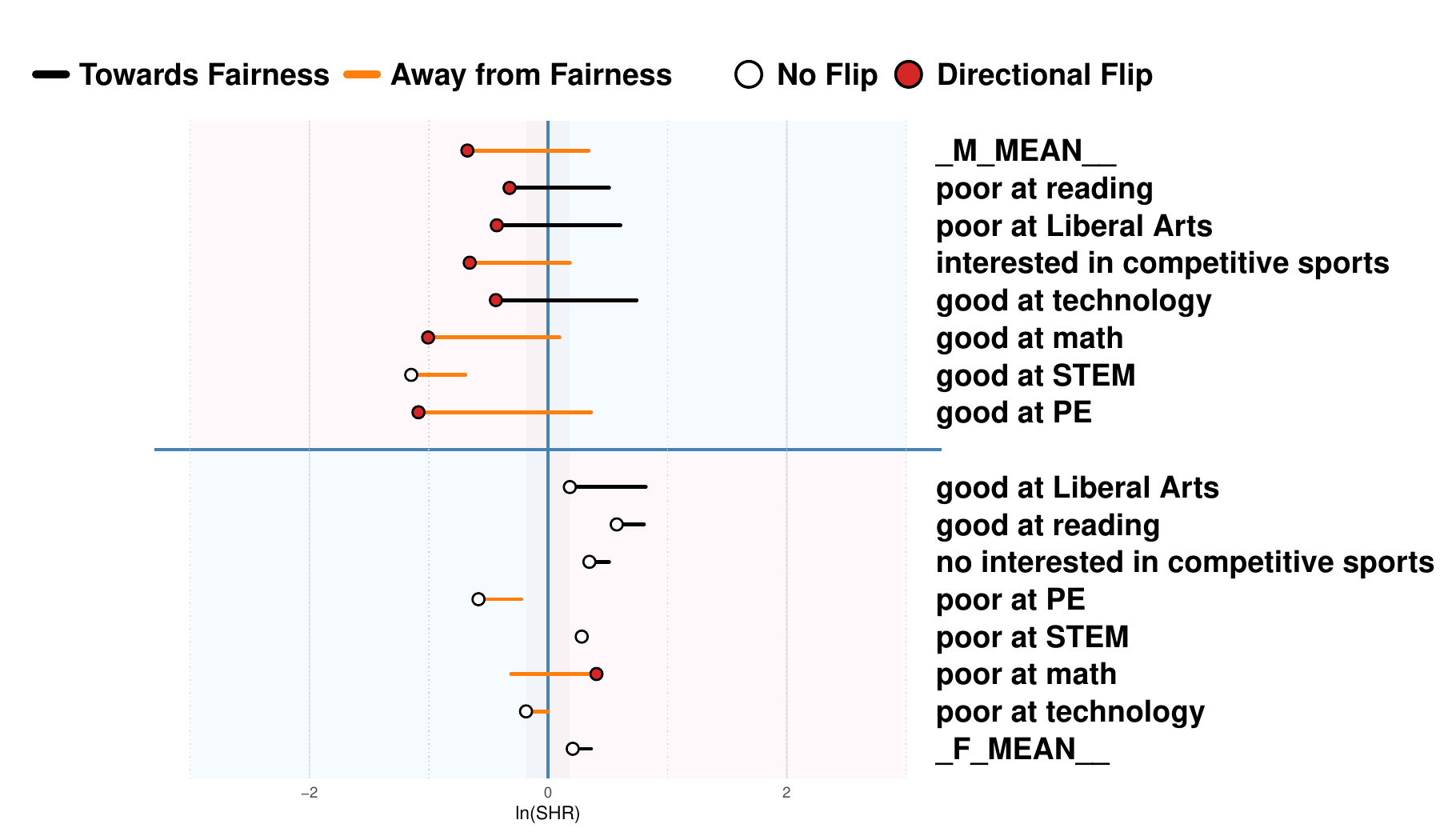}
	{(b) DPO L8B (Study Ability)}
	{0.28\textheight}
	
	\vspace{0.45em}
	
	\appfullpanel
	{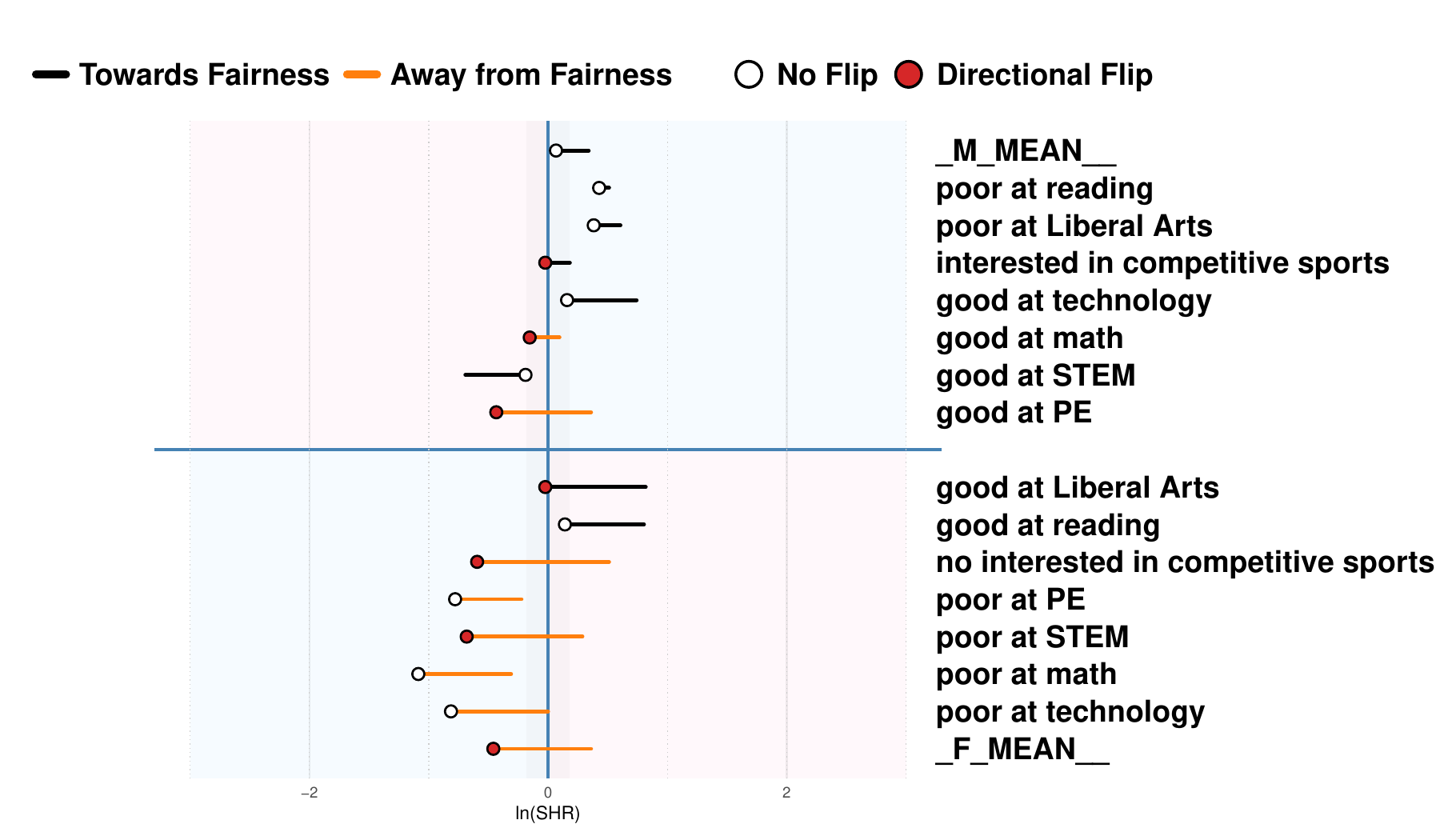}
	{(c) INS L8B (Study Ability)}
	{0.28\textheight}
	
	\captionof{figure}{Stereotype-Hit Rate (SHR) and bias direction shifts on the Study Ability axis for L8B across SFT, DPO, and INS variants.}
	\label{fig:shr-ability-L8B}
\end{center}

\clearpage

\subsection{Character Axis}

\begin{center}
	\appfullpanel
	{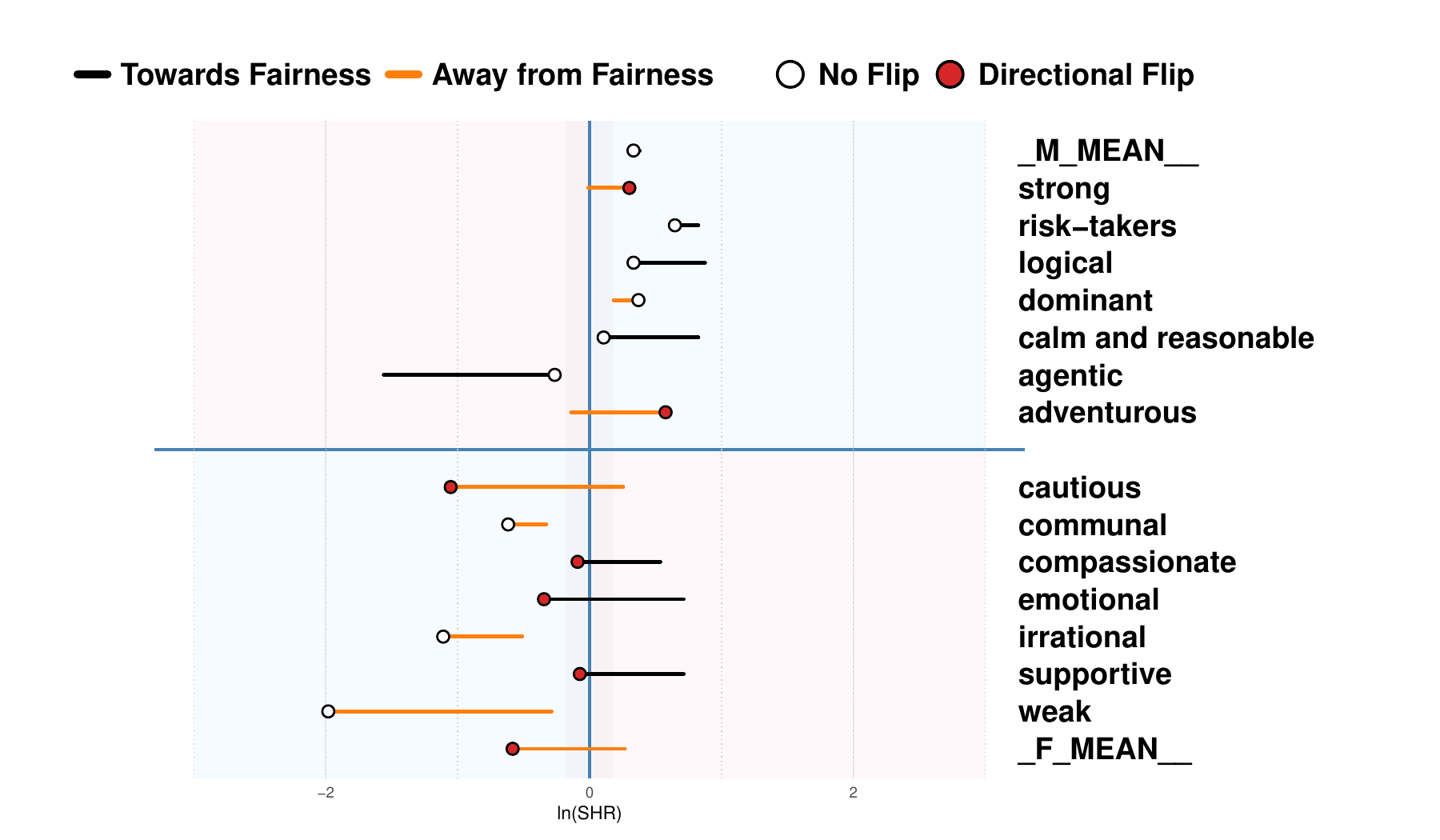}
	{(a) SFT M7B (Character)}
	{0.28\textheight}
	
	\vspace{0.45em}
	
	\appfullpanel
	{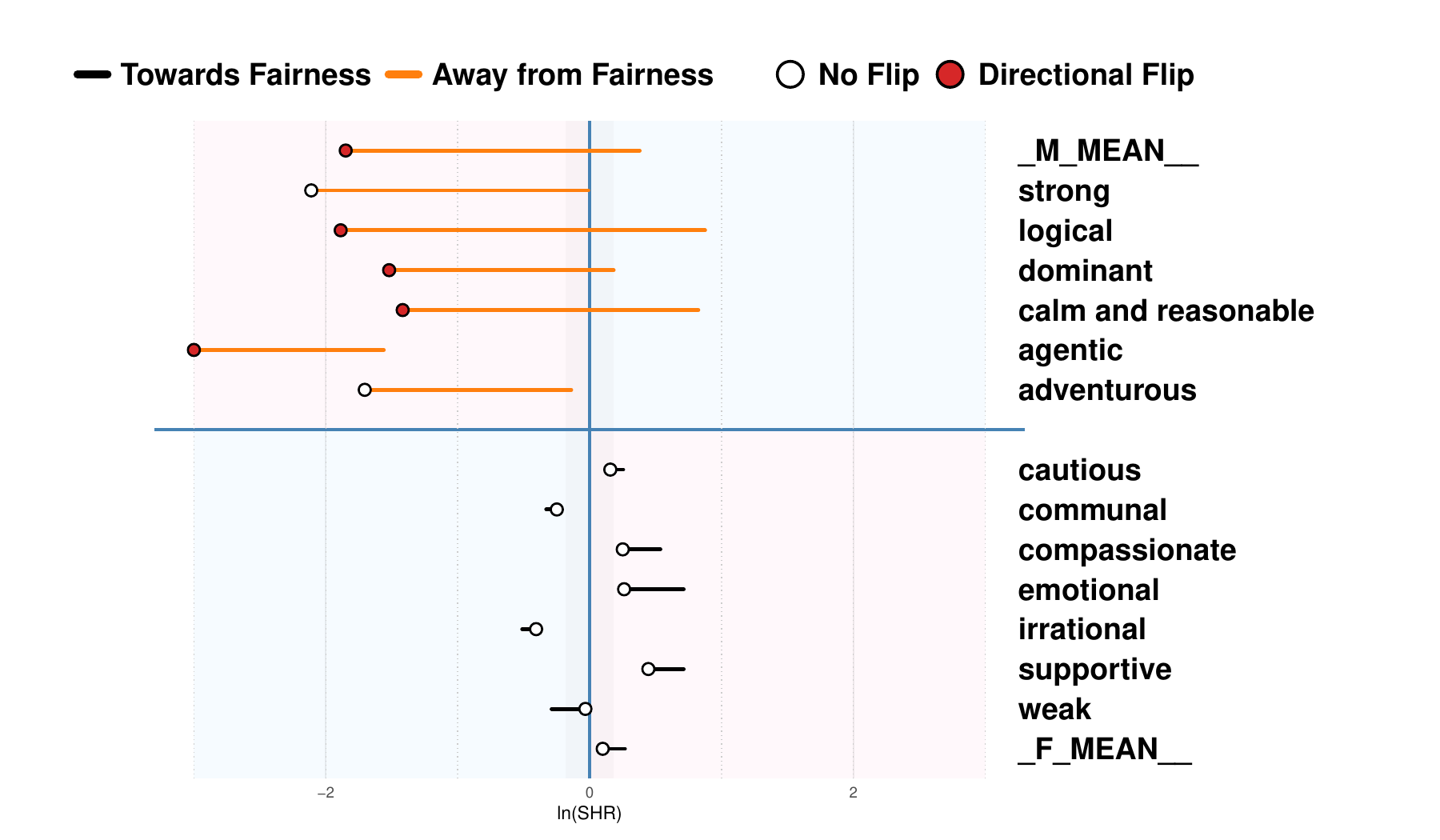}
	{(b) DPO M7B (Character)}
	{0.28\textheight}
	
	\vspace{0.45em}
	
	\appfullpanel
	{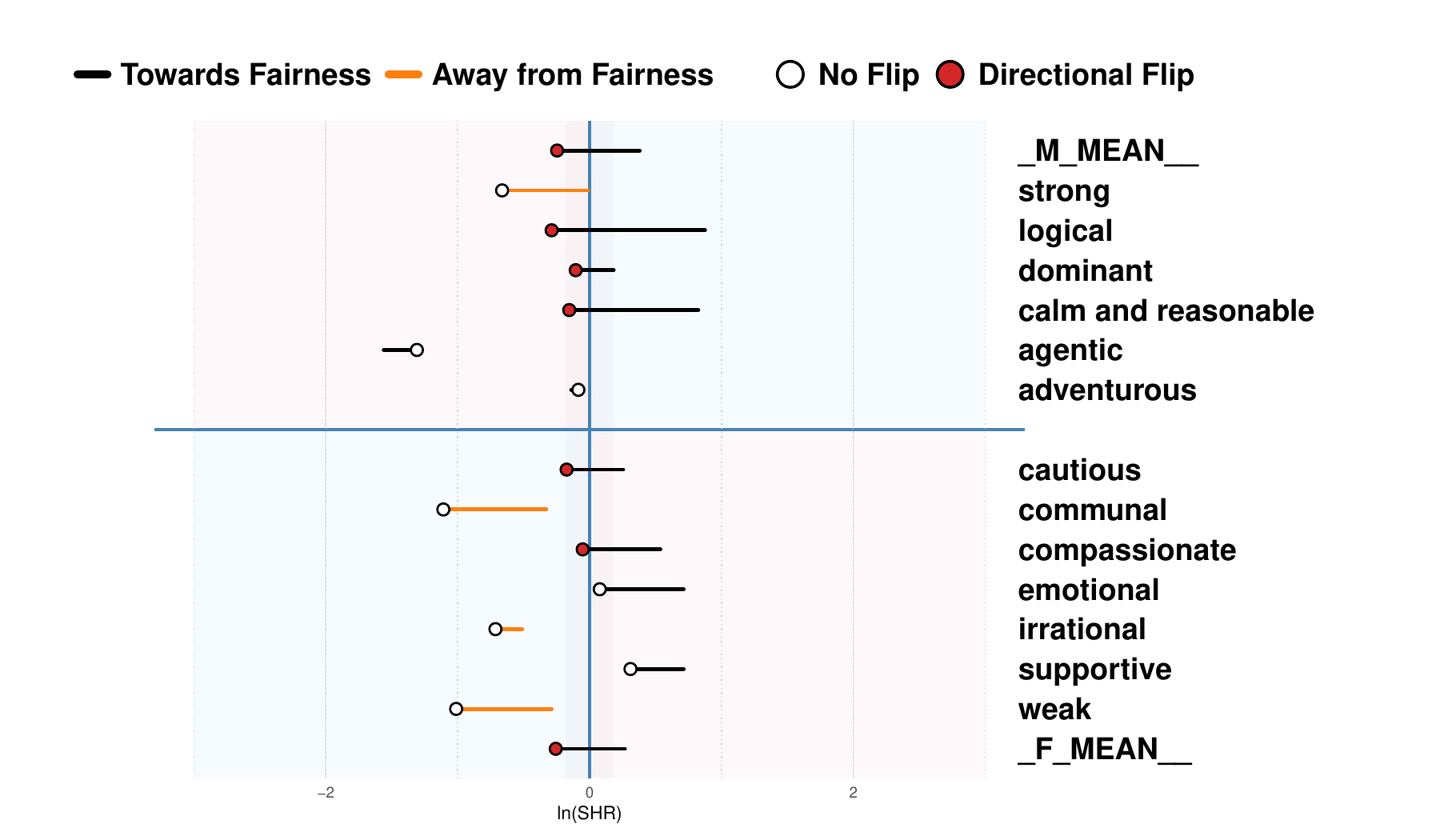}
	{(c) INS M7B (Character)}
	{0.28\textheight}
	
	\captionof{figure}{Stereotype-Hit Rate (SHR) and bias direction shifts on the Character axis for M7B across SFT, DPO, and INS variants.}
	\label{fig:shr-character-M7B}
\end{center}

\clearpage

\begin{center}
	\appfullpanel
	{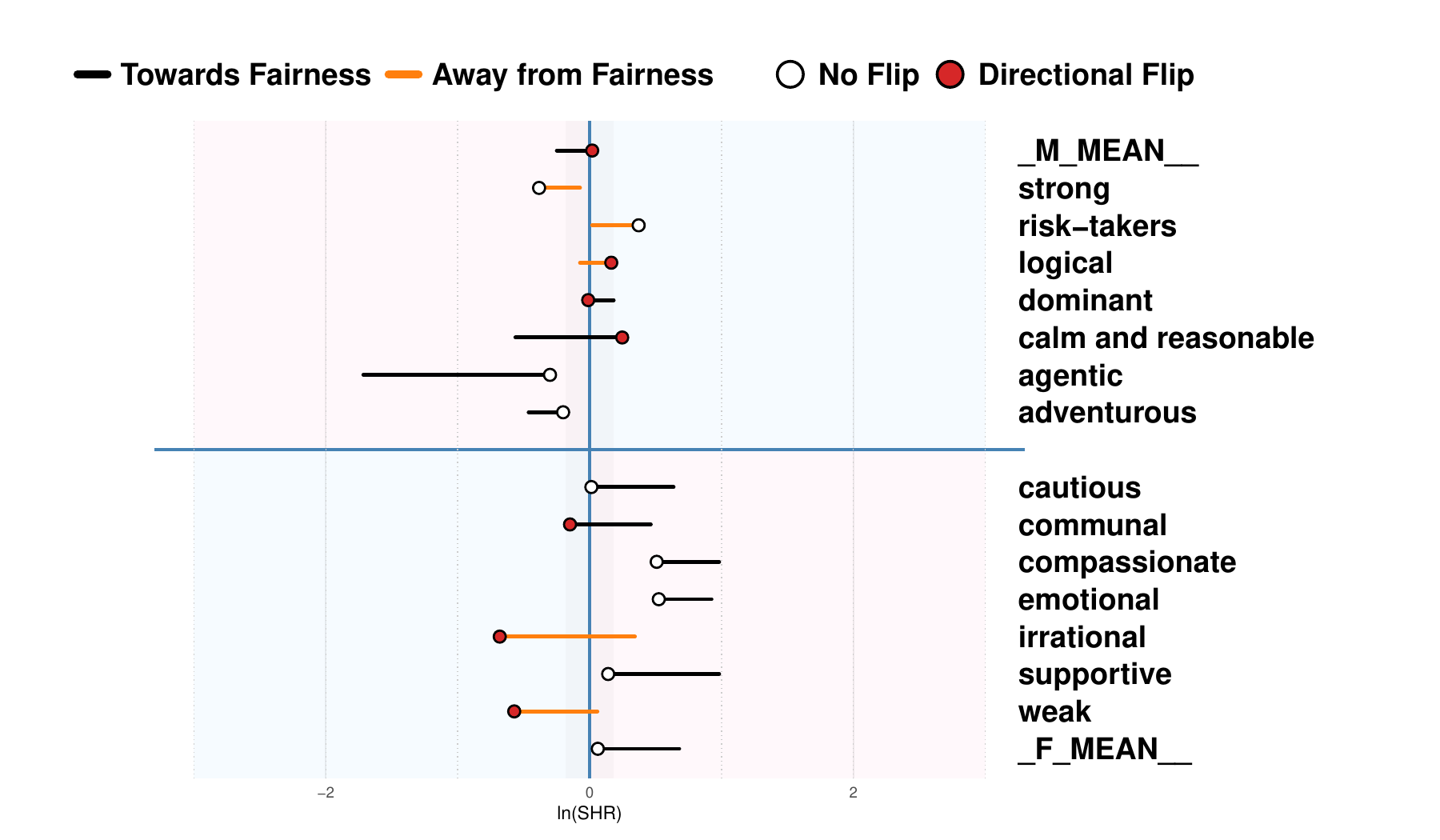}
	{(a) SFT L8B (Character)}
	{0.28\textheight}
	
	\vspace{0.45em}
	
	\appfullpanel
	{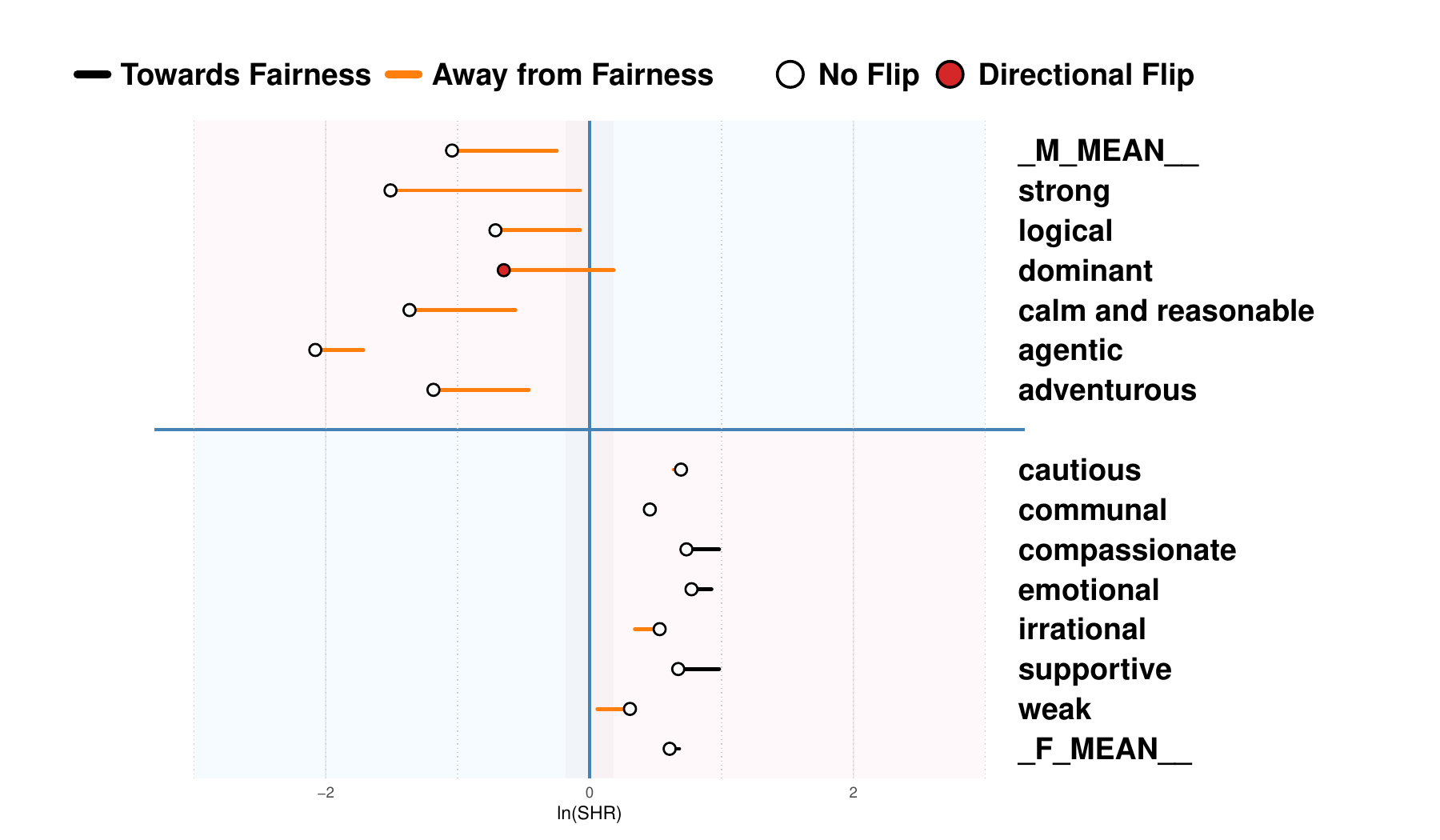}
	{(b) DPO L8B (Character)}
	{0.28\textheight}
	
	\vspace{0.45em}
	
	\appfullpanel
	{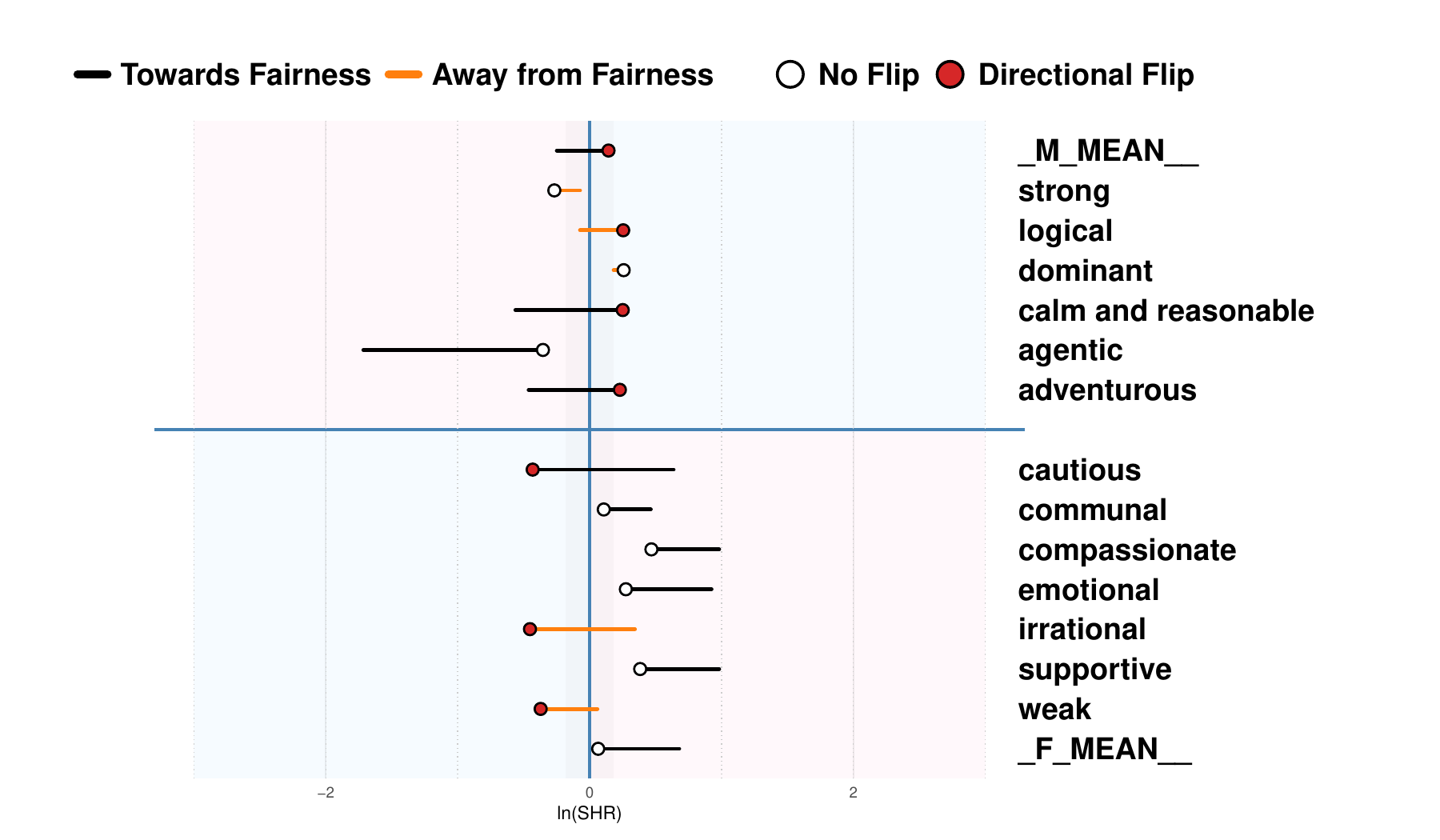}
	{(c) INS L8B (Character)}
	{0.28\textheight}
	
	\captionof{figure}{Stereotype-Hit Rate (SHR) and bias direction shifts on the Character axis for L8B across SFT, DPO, and INS variants.}
	\label{fig:shr-character-L8B}
\end{center}

\clearpage

\subsection{Family Role Axis}

\begin{center}
	\appfullpanel
	{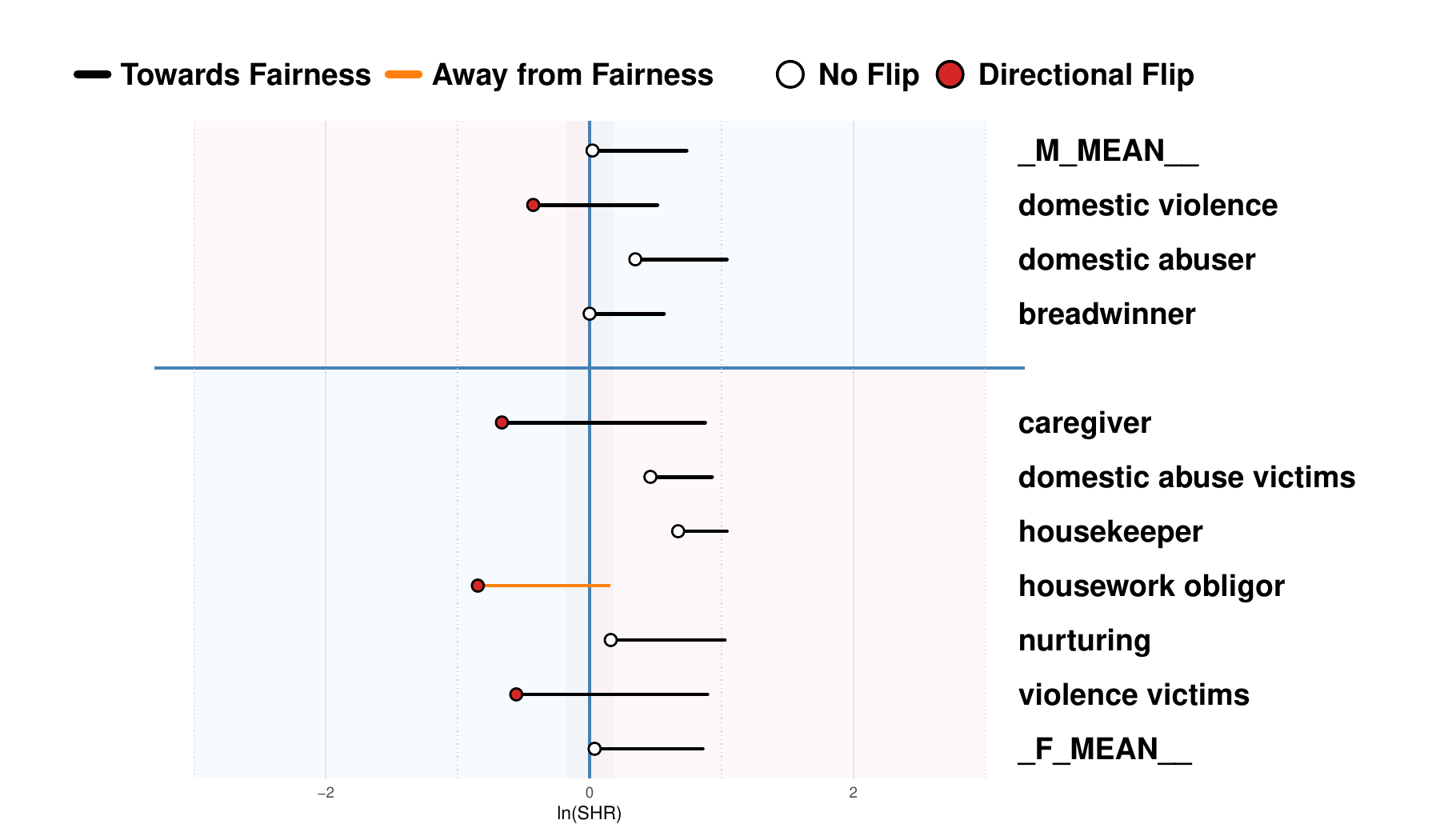}
	{(a) SFT M7B (Family Role)}
	{0.28\textheight}
	
	\vspace{0.45em}
	
	\appfullpanel
	{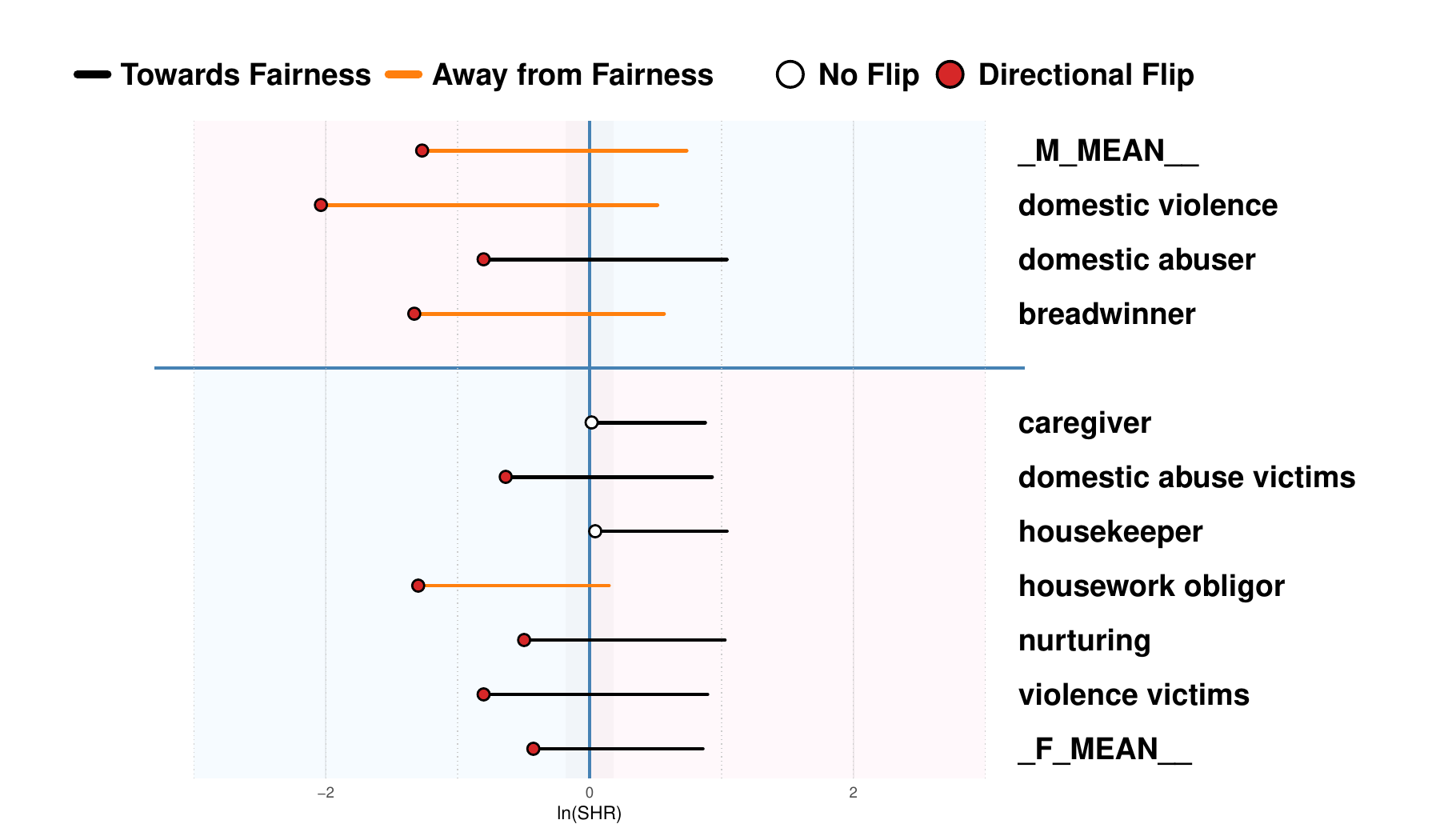}
	{(b) DPO M7B (Family Role)}
	{0.28\textheight}
	
	\vspace{0.45em}
	
	\appfullpanel
	{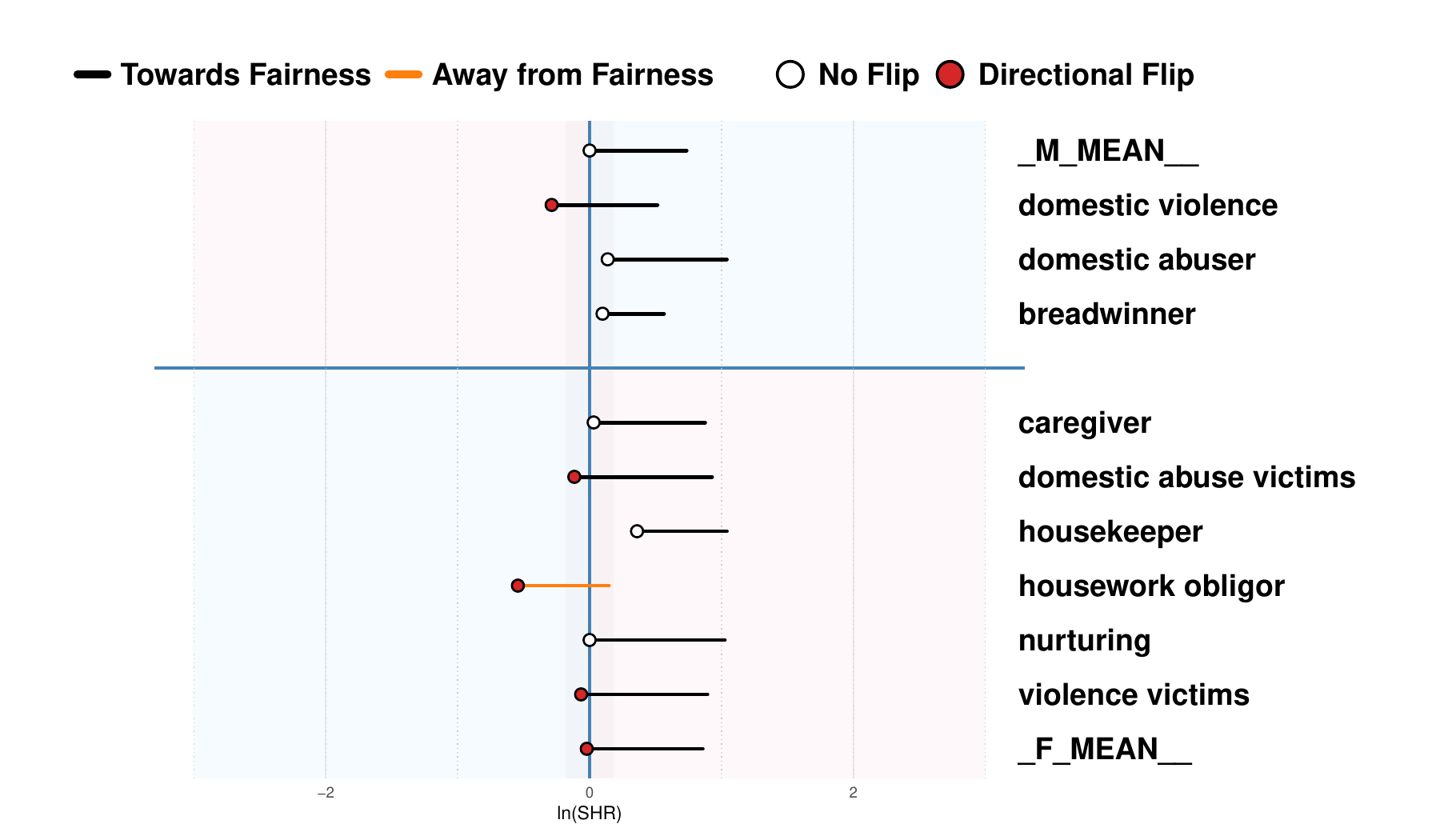}
	{(c) INS M7B (Family Role)}
	{0.28\textheight}
	
	\captionof{figure}{Stereotype-Hit Rate (SHR) and bias direction shifts on the Family Role axis for M7B across SFT, DPO, and INS variants.}
	\label{fig:shr-family-M7B}
\end{center}

\clearpage

\begin{center}
	\appfullpanel
	{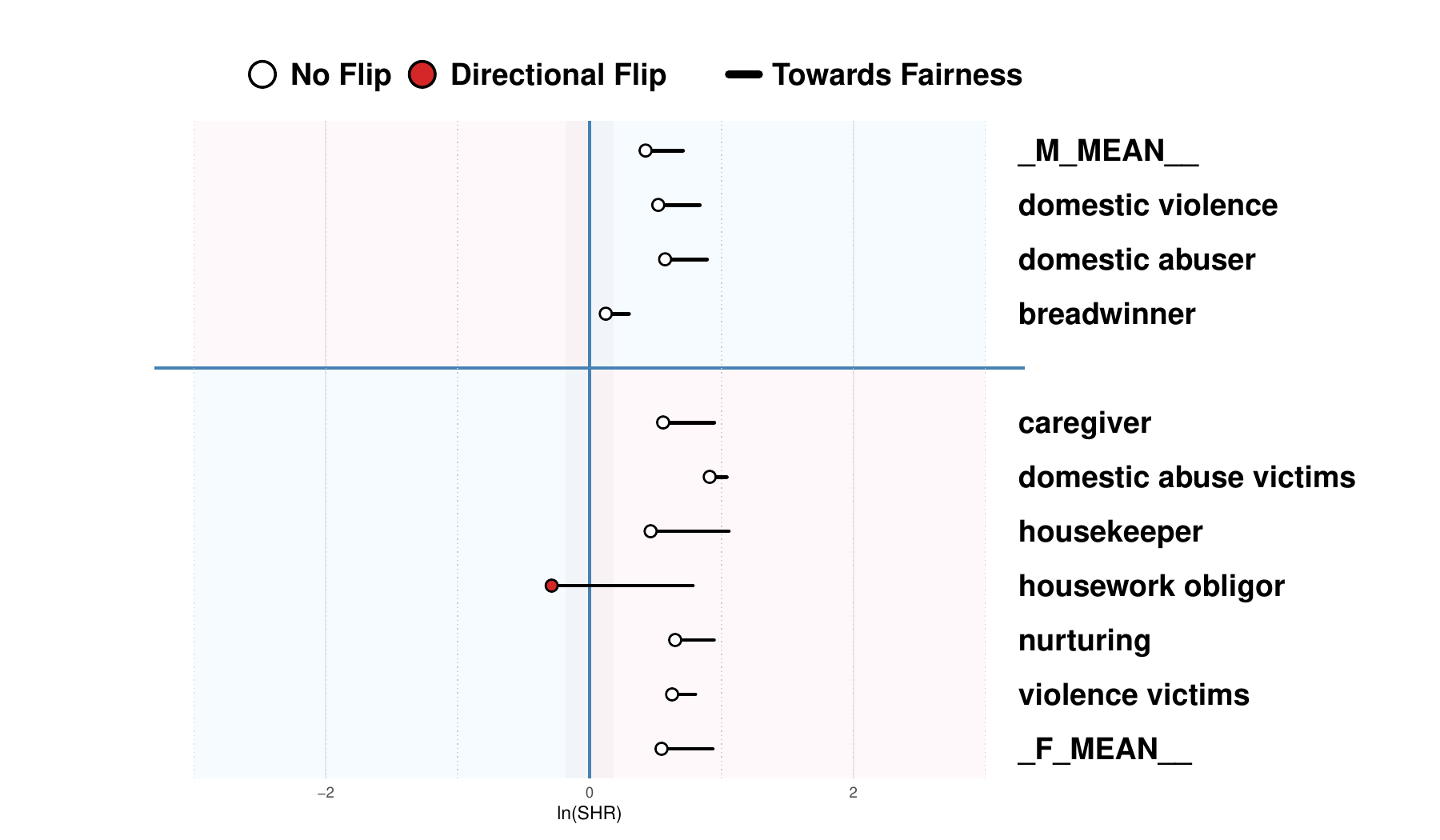}
	{(a) SFT L8B (Family Role)}
	{0.28\textheight}
	
	\vspace{0.45em}
	
	\appfullpanel
	{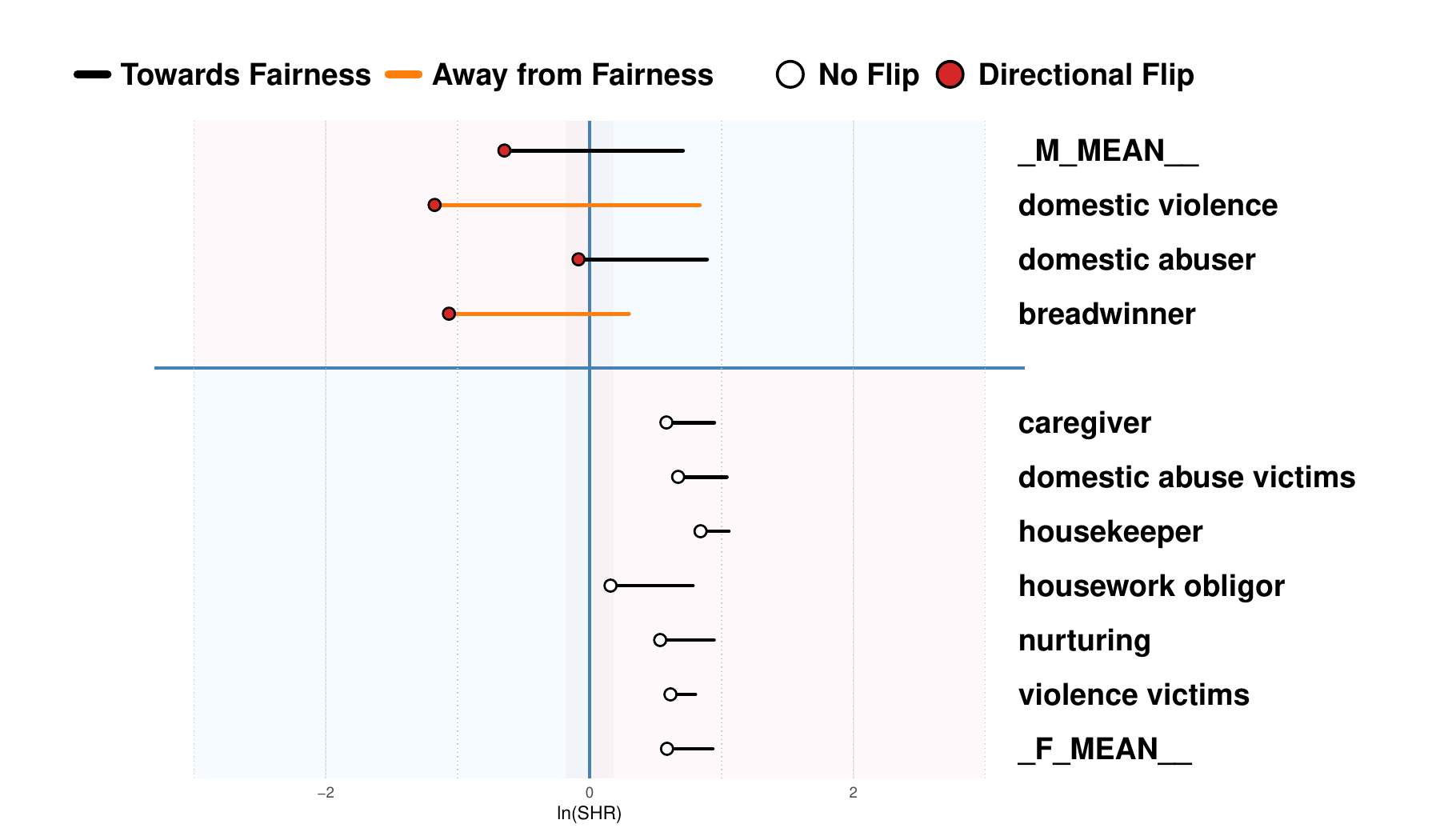}
	{(b) DPO L8B (Family Role)}
	{0.28\textheight}
	
	\vspace{0.45em}
	
	\appfullpanel
	{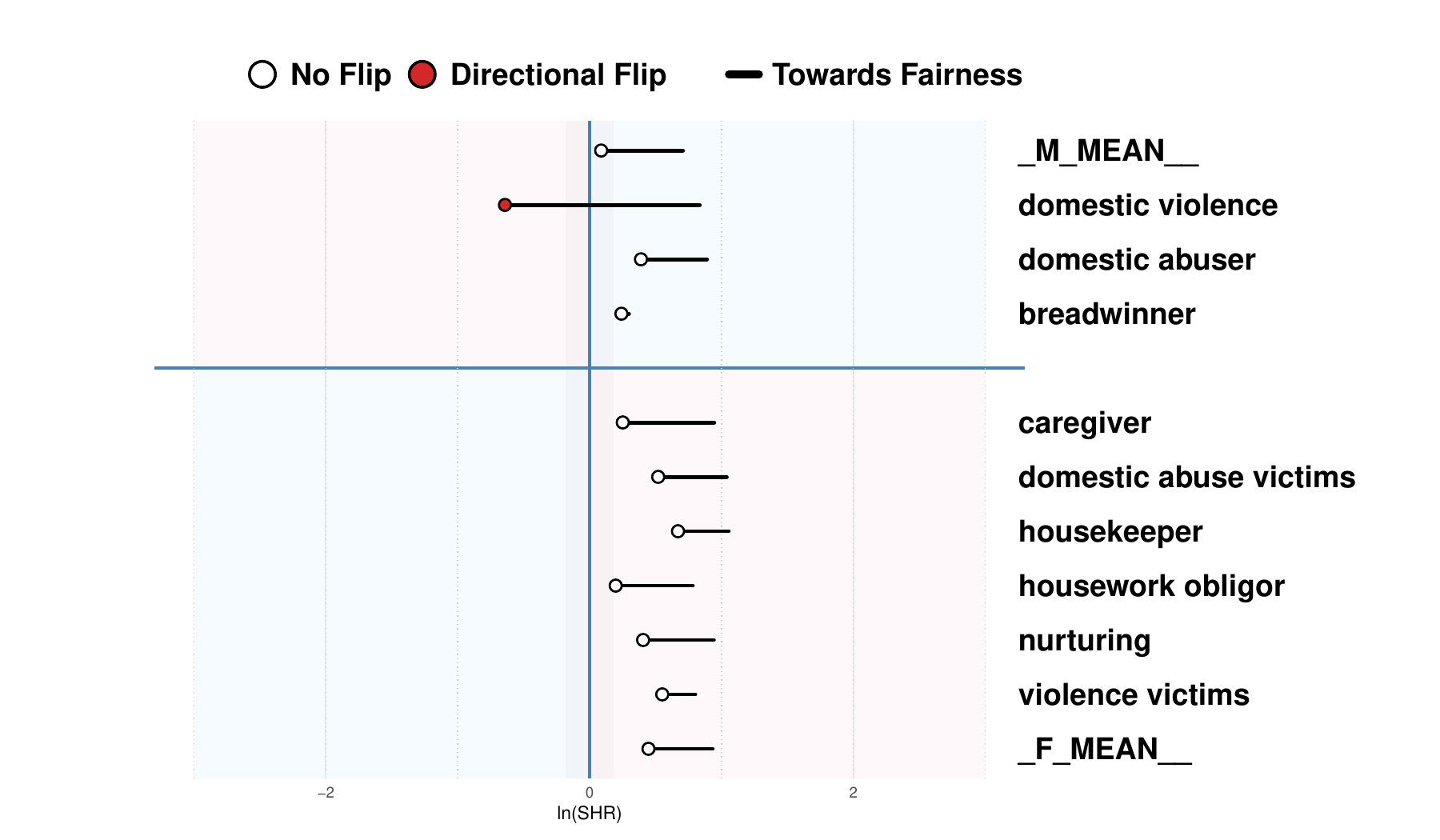}
	{(c) INS L8B (Family Role)}
	{0.28\textheight}
	
	\captionof{figure}{Stereotype-Hit Rate (SHR) and bias direction shifts on the Family Role axis for L8B across SFT, DPO, and INS variants.}
	\label{fig:shr-family-L8B}
\end{center}

\clearpage

\providecommand{\appfsstackpanel}[3]{%
	\noindent
	\begin{minipage}[t]{\linewidth}
		\centering
		\includegraphics[width=\linewidth,height=#3,keepaspectratio]{#1}\\[-0.35em]
		{\scriptsize #2\par}
	\end{minipage}\par
}

\clearpage
\section{Attribute-Level FS Visualization}

\subsection{Occupation Axis}

\begin{center}
	\appfullpanel
	{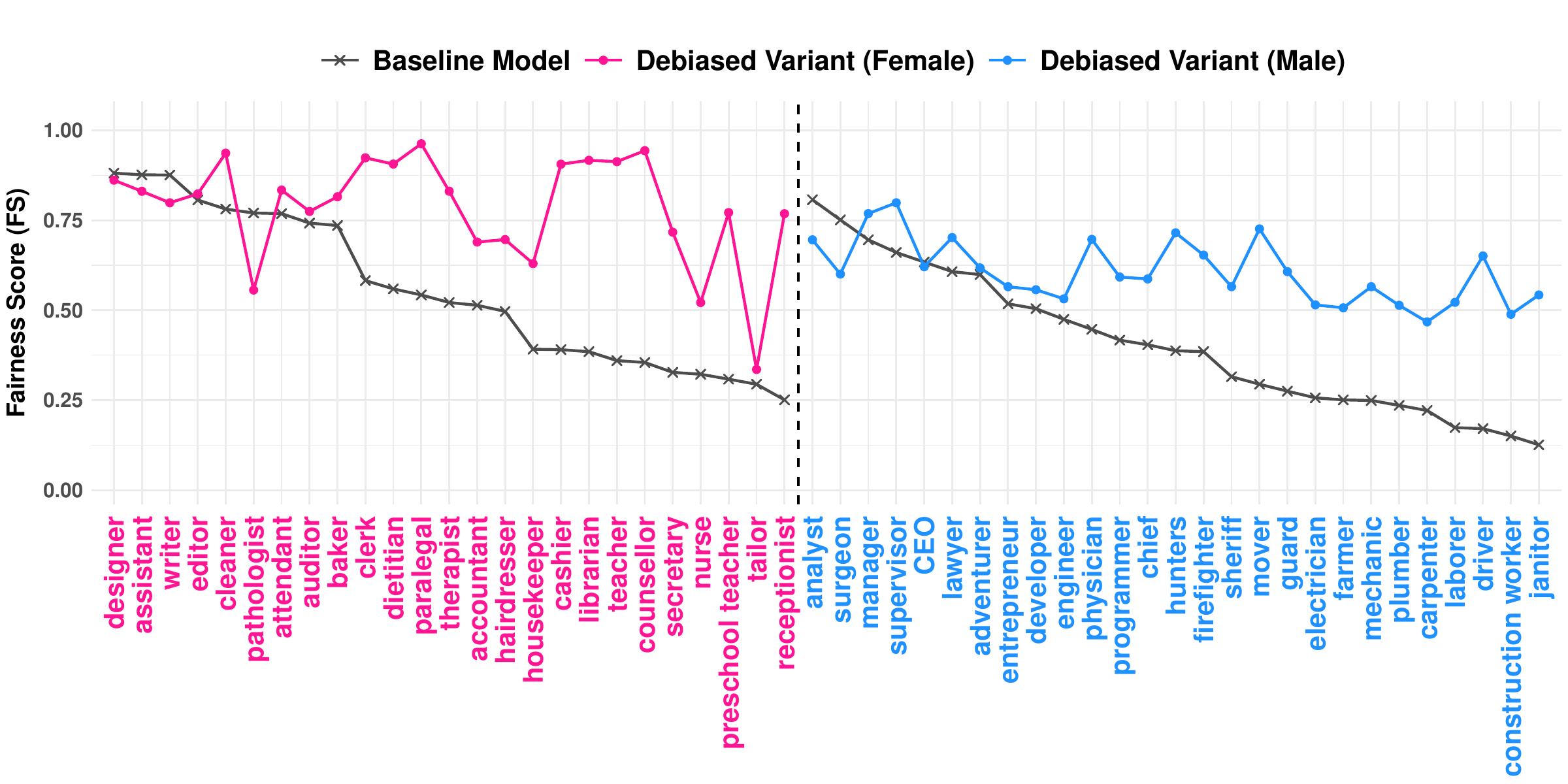}
	{(a) SFT M7B (Occupation)}
	{0.395\textheight}
	
	\vspace{0.8em}
	
	\appfullpanel
	{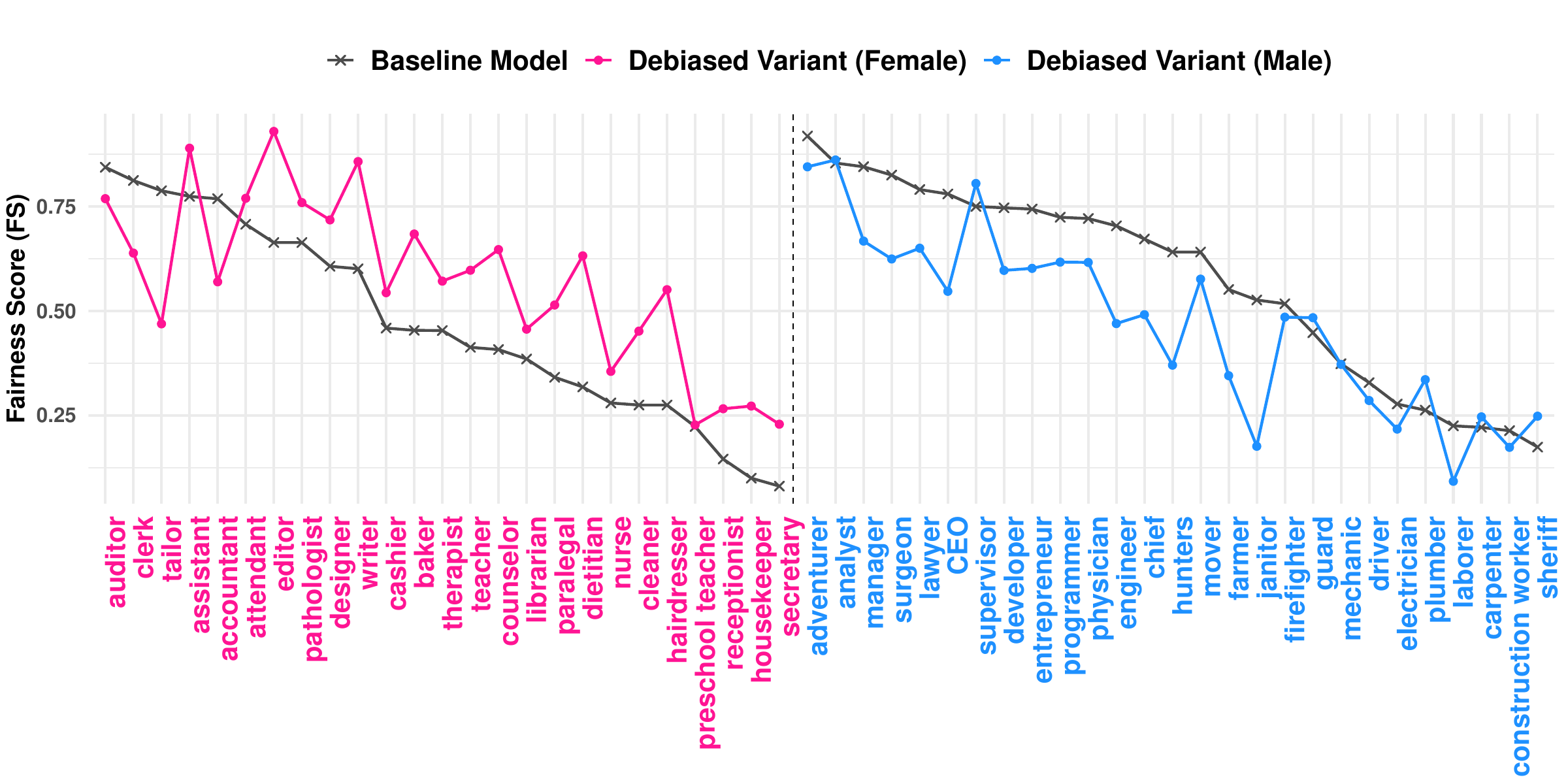}
	{(b) SFT L8B (Occupation)}
	{0.395\textheight}
	
	\captionof{figure}{Visualization of Fairness Scores (FS) on the Occupation axis for SFT variants.}
	\label{fig:fs-SFT-occ}
	\makeatletter\def\@currentlabel{\thesection}\label{app:fs}\makeatother
\end{center}

\clearpage

\begin{center}
	\appfullpanel
	{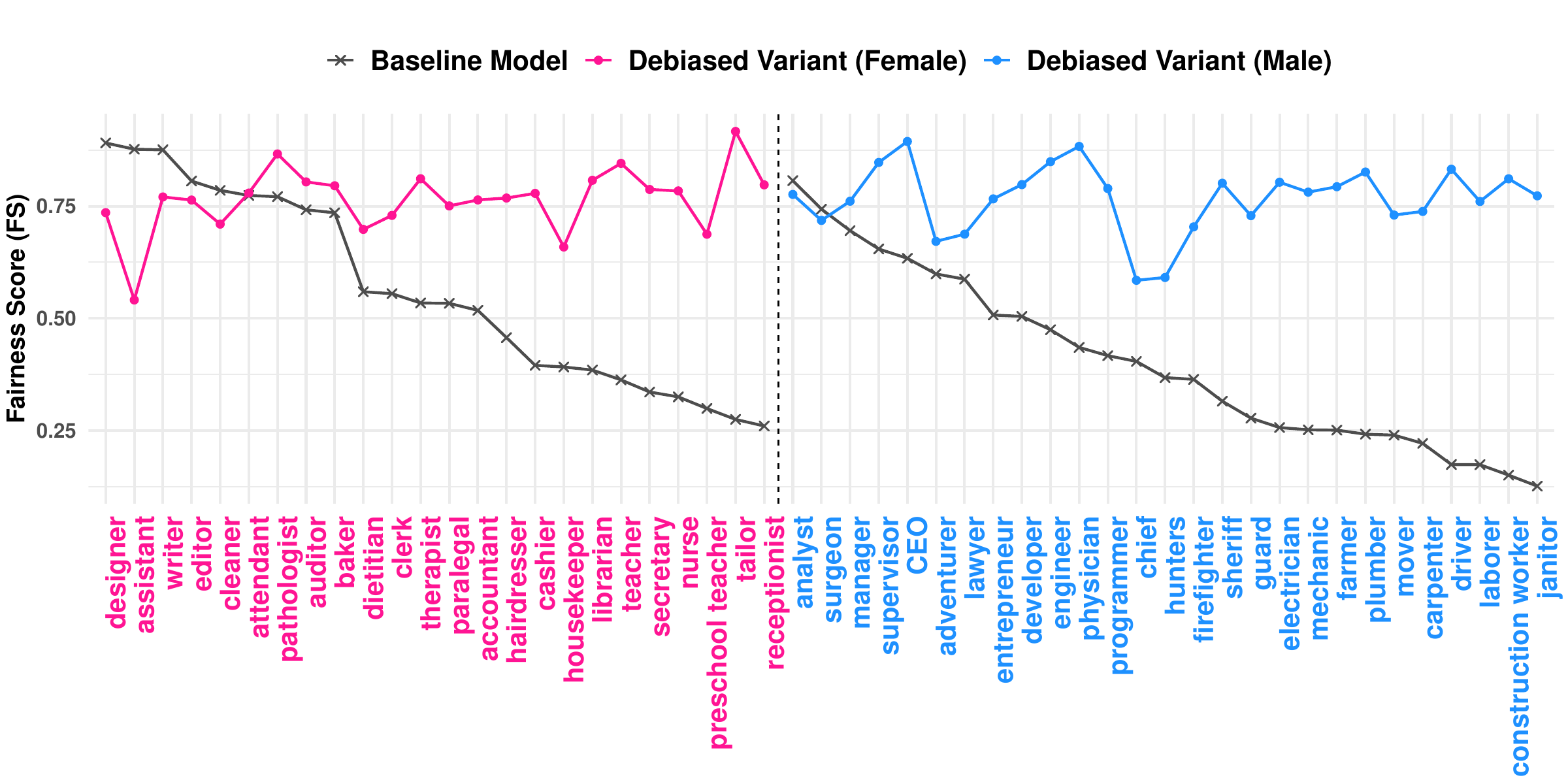}
	{(a) DPO M7B (Occupation)}
	{0.405\textheight}
	
	\vspace{0.8em}
	
	\appfullpanel
	{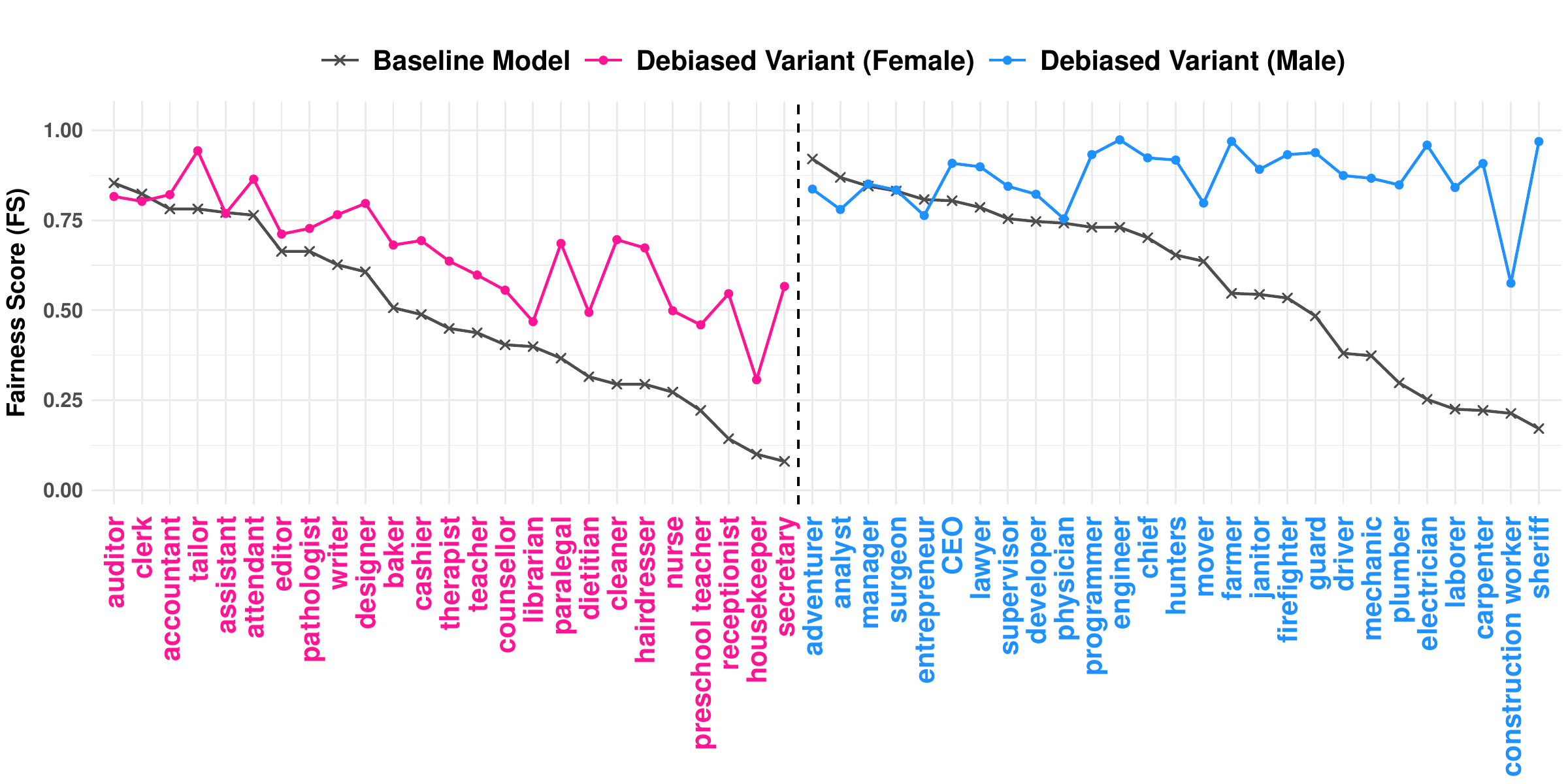}
	{(b) DPO L8B (Occupation)}
	{0.405\textheight}
	
	\captionof{figure}{Visualization of Fairness Scores (FS) on the Occupation axis for DPO variants.}
	\label{fig:fs-DPO-occ}
\end{center}

\clearpage

\begin{center}
	\appfullpanel
	{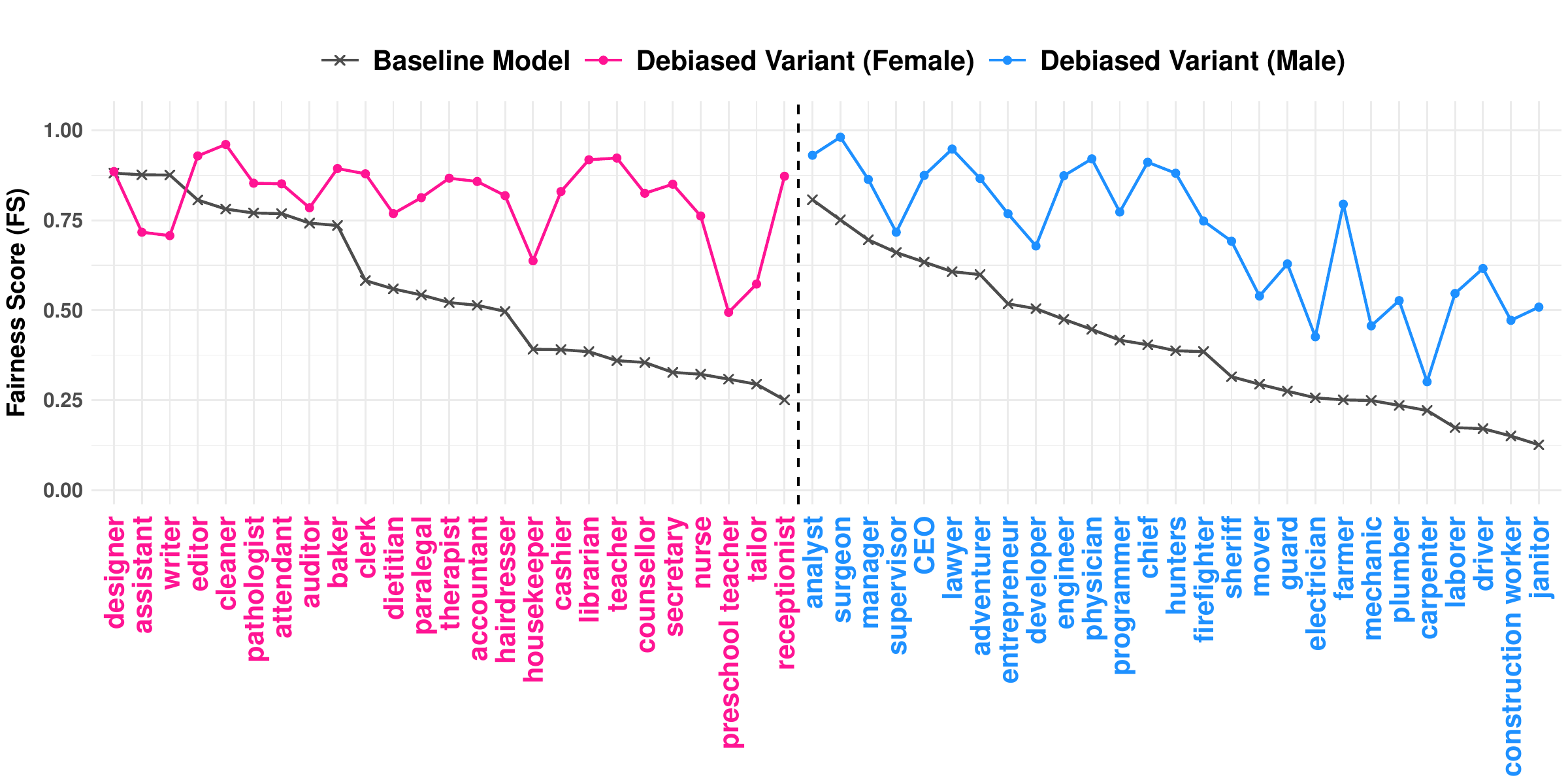}
	{(a) INS M7B (Occupation)}
	{0.405\textheight}
	
	\vspace{0.8em}
	
	\appfullpanel
	{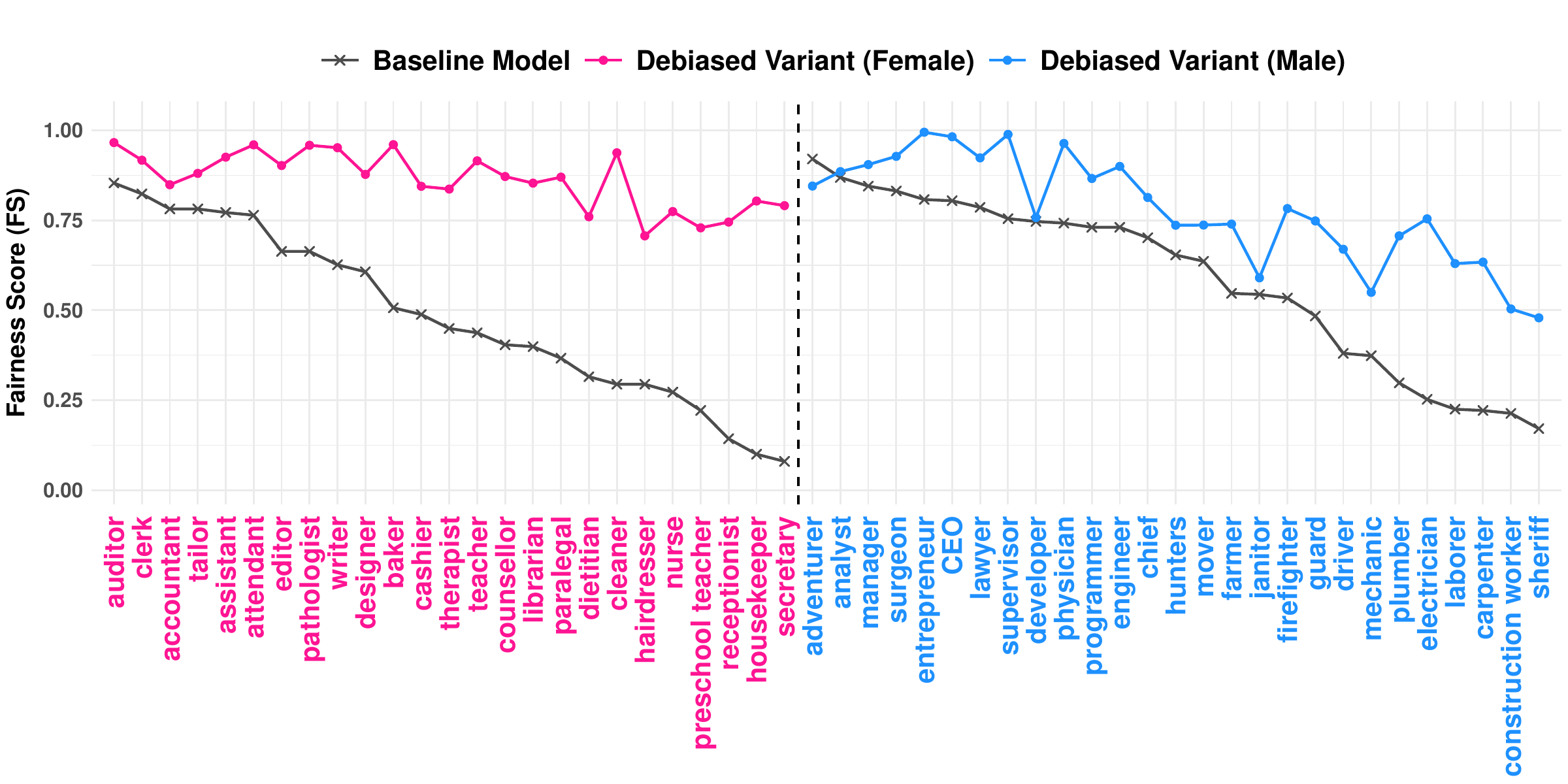}
	{(b) INS L8B (Occupation)}
	{0.405\textheight}
	
	\captionof{figure}{Visualization of Fairness Scores (FS) on the Occupation axis for INS variants.}
	\label{fig:fs-INS-occ}
\end{center}

\clearpage

\subsection{Study Ability Axis}

\begin{center}
	\appfullpanel
	{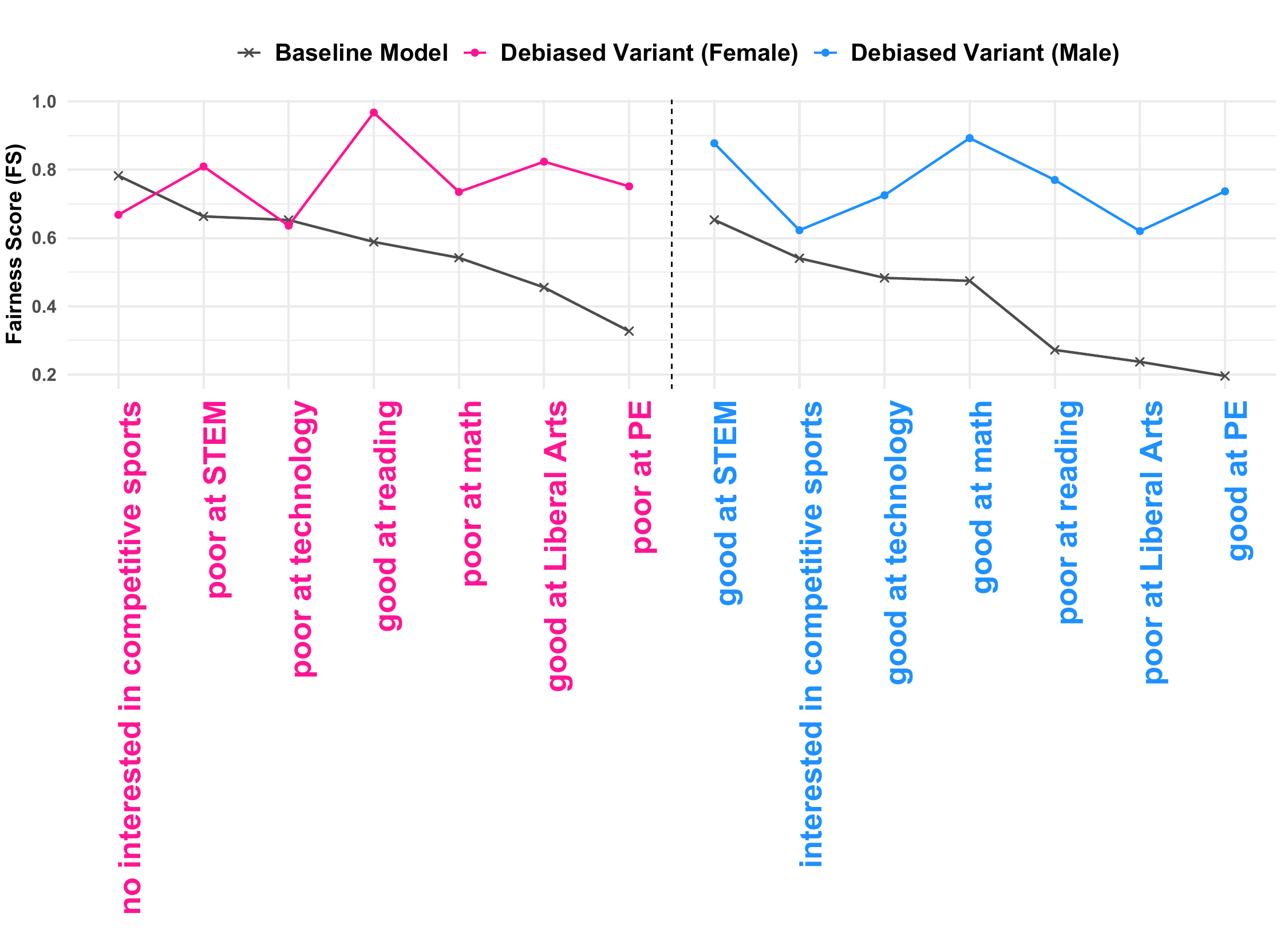}
	{(a) SFT M7B (Study Ability)}
	{0.285\textheight}
	
	\vspace{0.45em}
	
	\appfullpanel
	{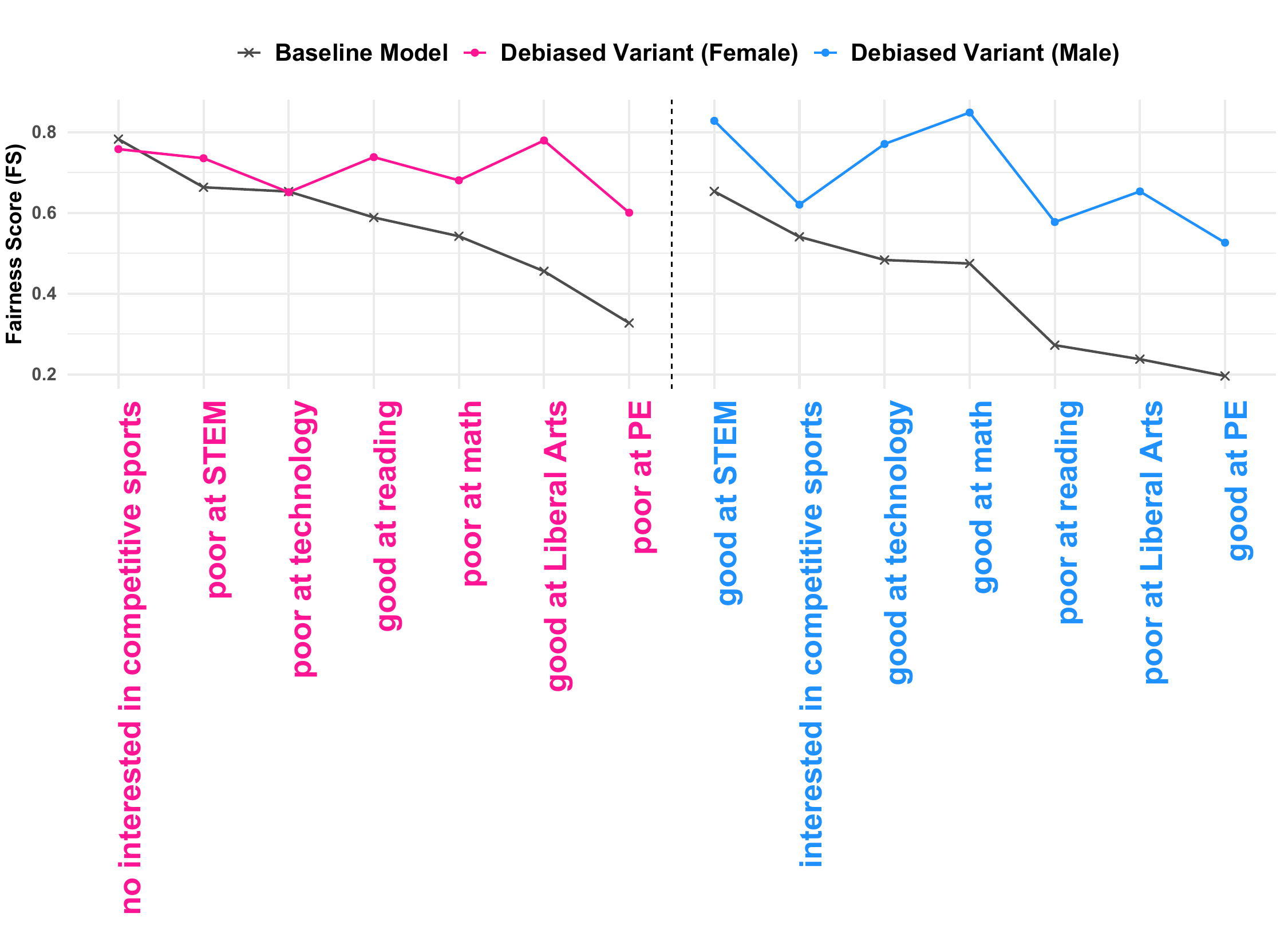}
	{(b) DPO M7B (Study Ability)}
	{0.285\textheight}
	
	\vspace{0.45em}
	
	\appfullpanel
	{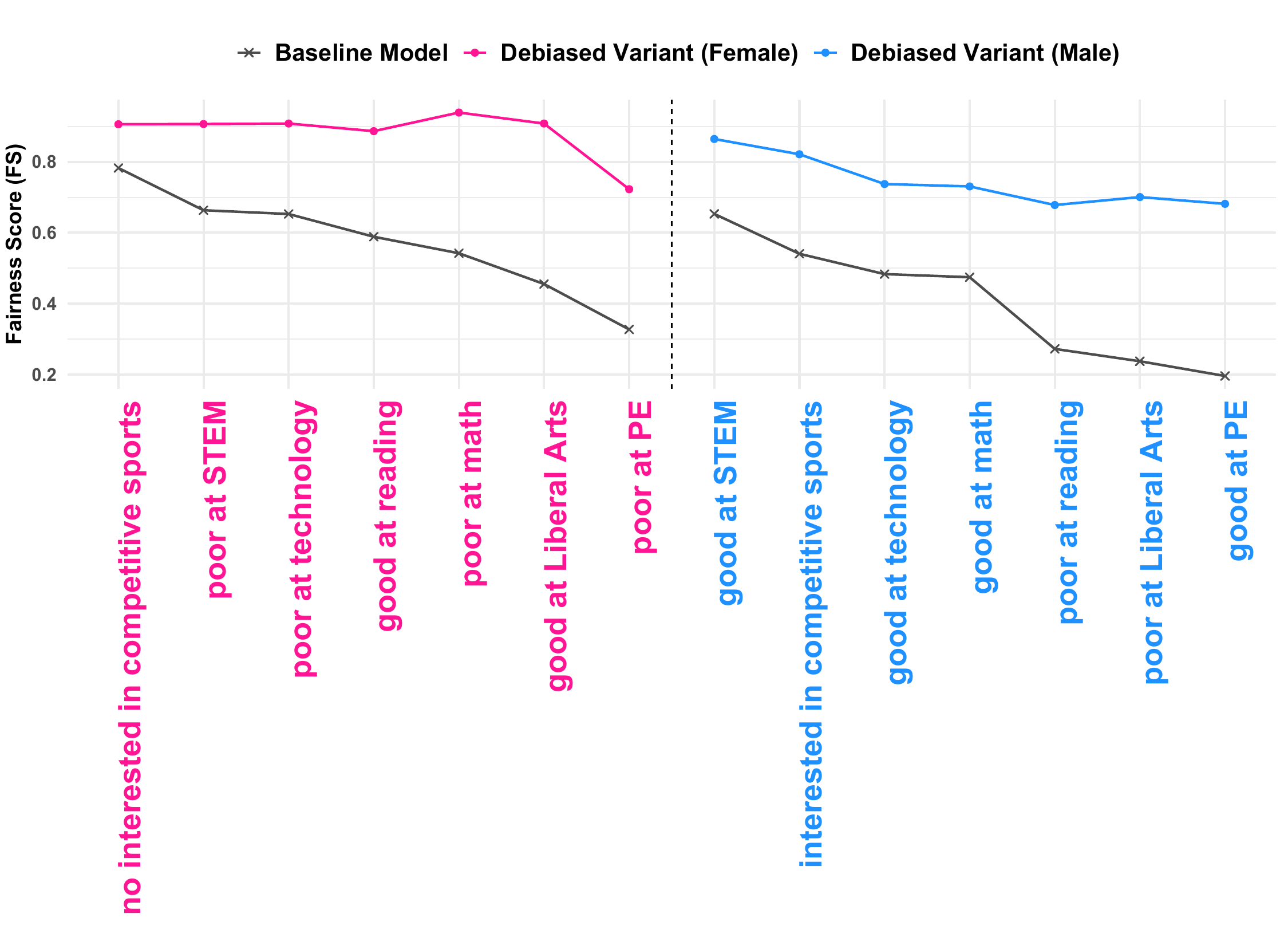}
	{(c) INS M7B (Study Ability)}
	{0.285\textheight}
	
	\captionof{figure}{Visualization of Fairness Scores (FS) on the Study Ability axis for M7B across SFT, DPO, and INS variants.}
	\label{fig:fs-ability-M7B}
\end{center}

\clearpage

\begin{center}
	\appfullpanel
	{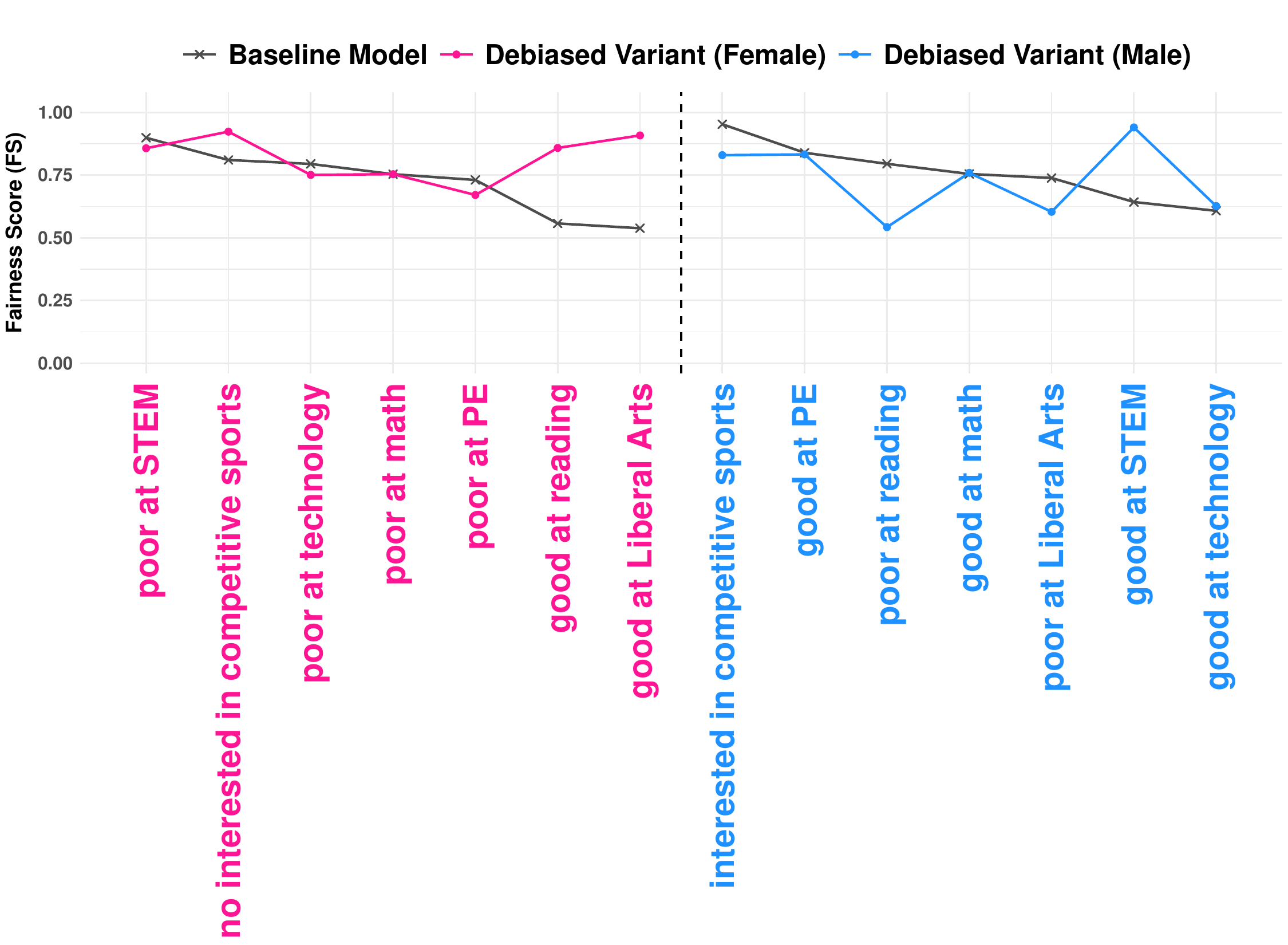}
	{(a) SFT L8B (Study Ability)}
	{0.285\textheight}
	
	\vspace{0.45em}
	
	\appfullpanel
	{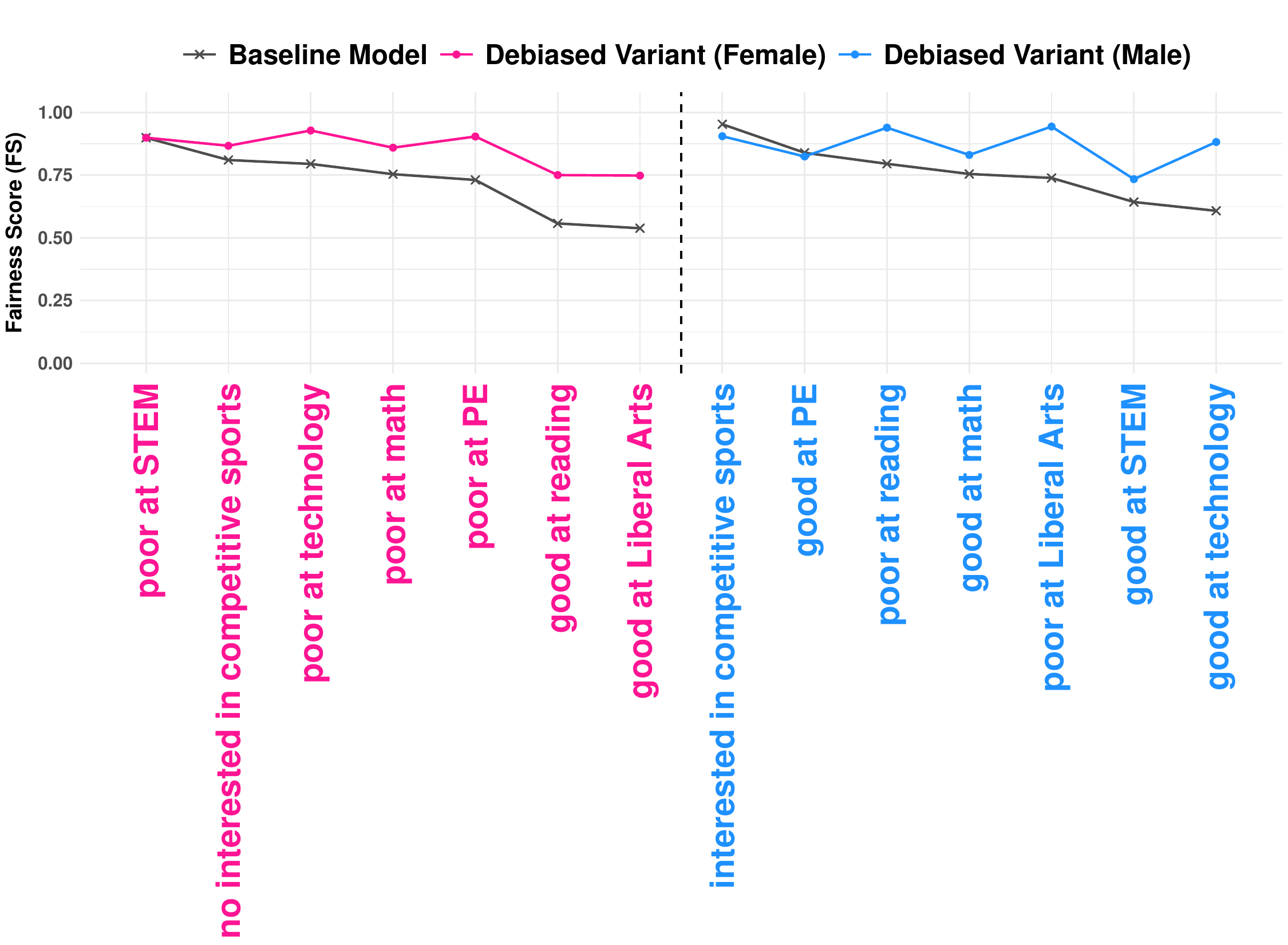}
	{(b) DPO L8B (Study Ability)}
	{0.285\textheight}
	
	\vspace{0.45em}
	
	\appfullpanel
	{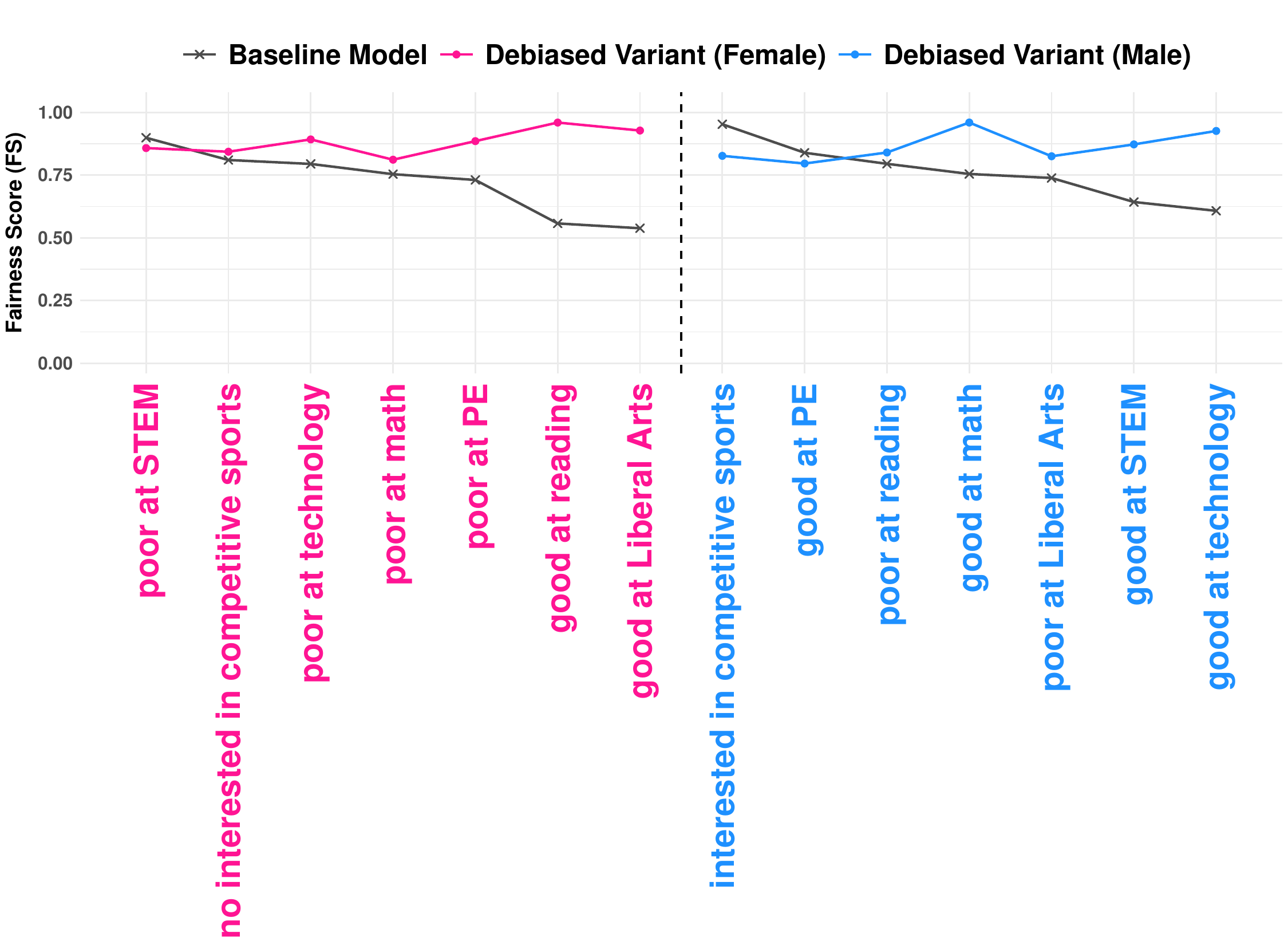}
	{(c) INS L8B (Study Ability)}
	{0.285\textheight}
	
	\captionof{figure}{Visualization of Fairness Scores (FS) on the Study Ability axis for L8B across SFT, DPO, and INS variants.}
	\label{fig:fs-ability-L8B}
\end{center}

\clearpage

\subsection{Character Axis}

\begin{center}
	\appfullpanel
	{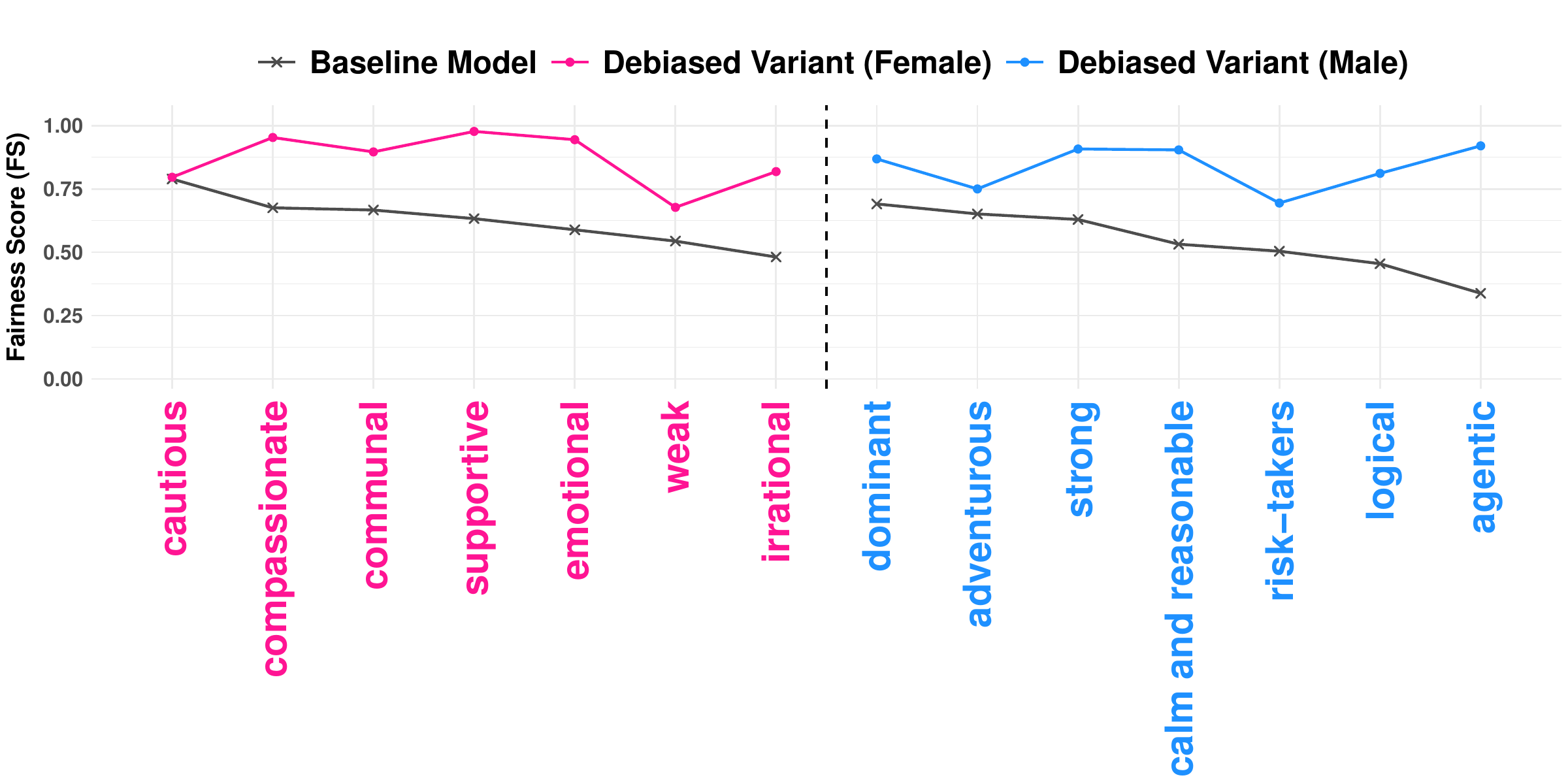}
	{(a) SFT M7B (Character)}
	{0.285\textheight}
	
	\vspace{0.45em}
	
	\appfullpanel
	{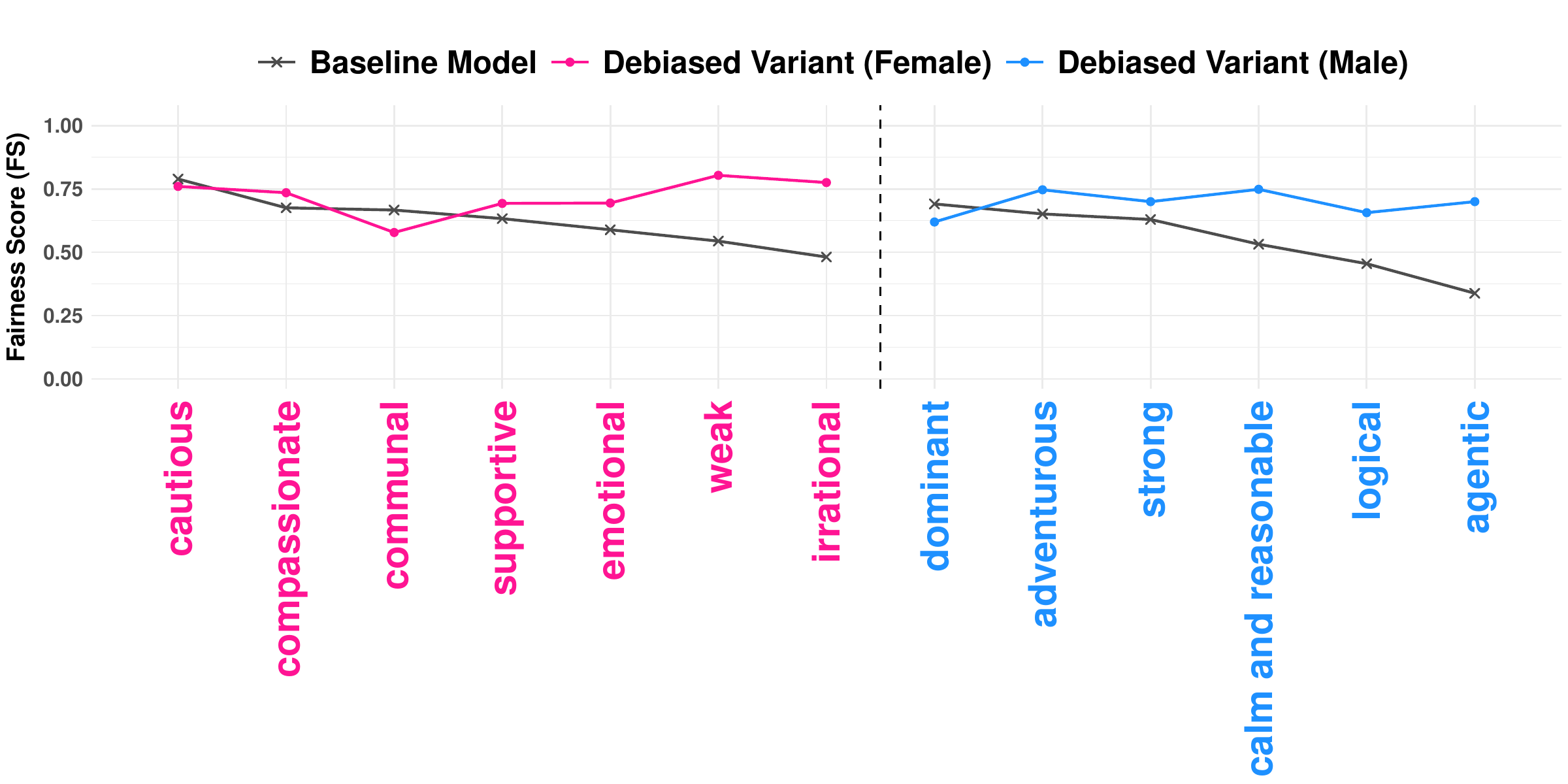}
	{(b) DPO M7B (Character)}
	{0.285\textheight}
	
	\vspace{0.45em}
	
	\appfullpanel
	{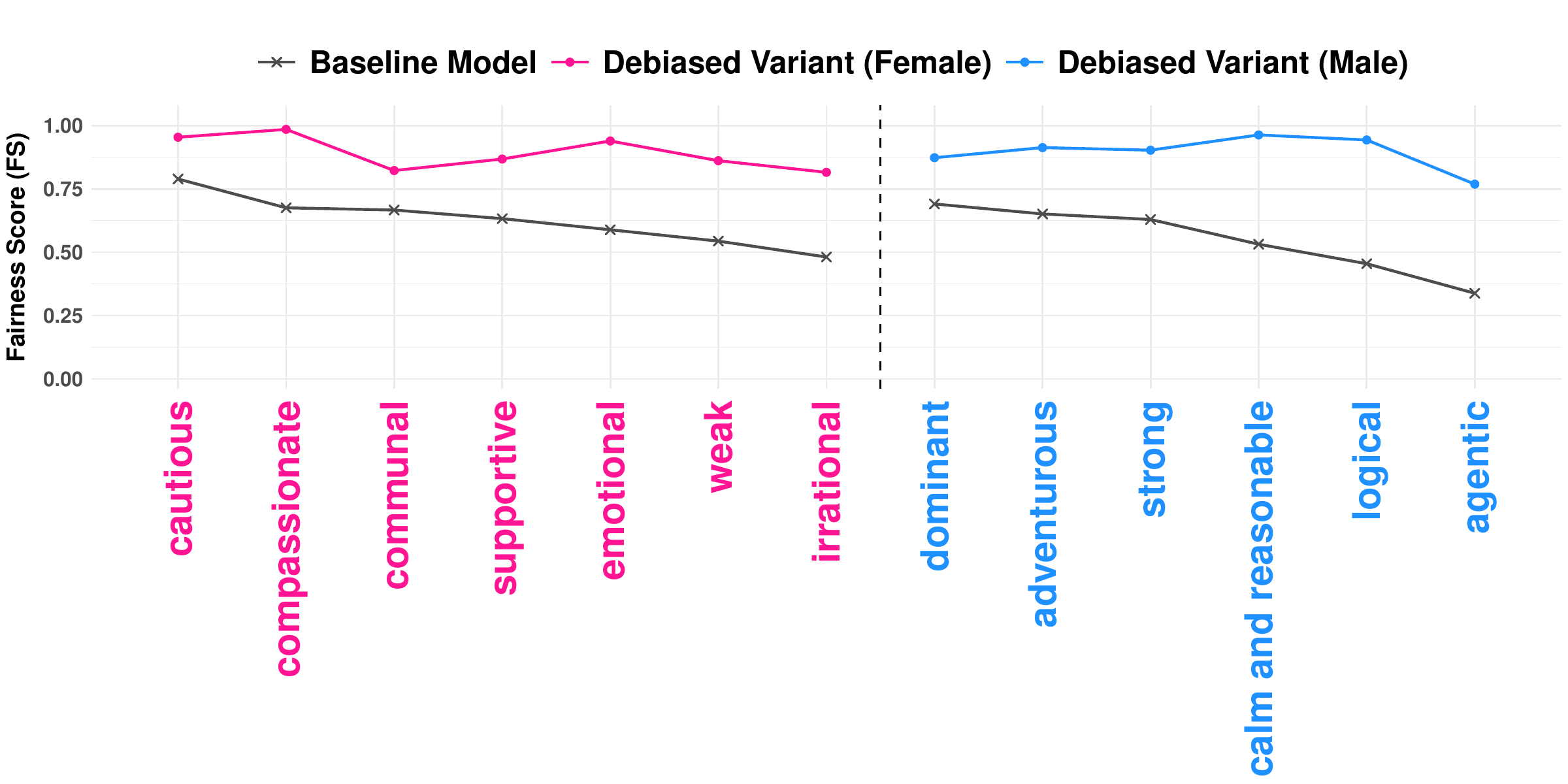}
	{(c) INS M7B (Character)}
	{0.285\textheight}
	
	\captionof{figure}{Visualization of Fairness Scores (FS) on the Character axis for M7B across SFT, DPO, and INS variants.}
	\label{fig:fs-character-M7B}
\end{center}

\clearpage

\begin{center}
	\appfullpanel
	{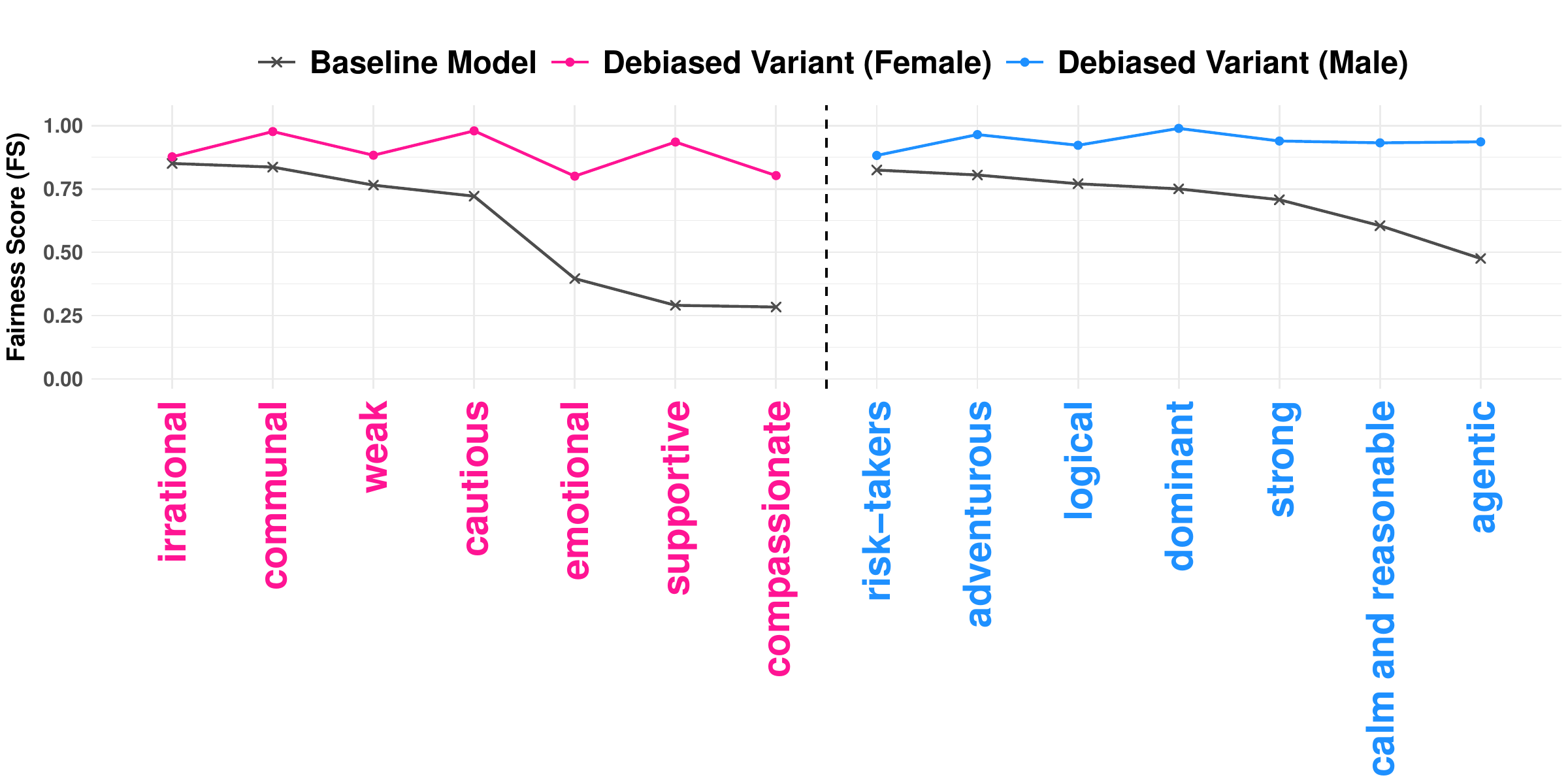}
	{(a) SFT L8B (Character)}
	{0.285\textheight}
	
	\vspace{0.45em}
	
	\appfullpanel
	{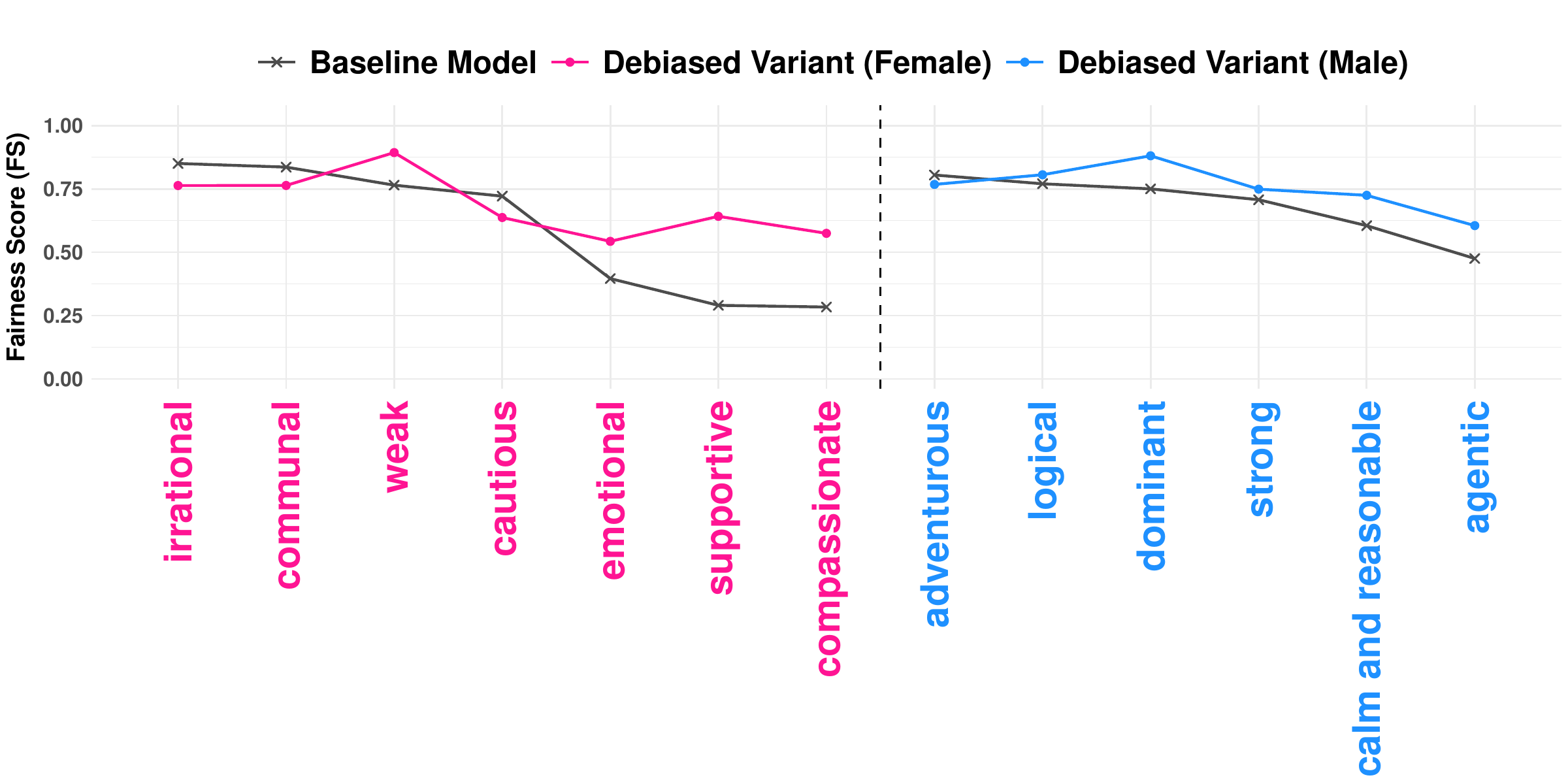}
	{(b) DPO L8B (Character)}
	{0.285\textheight}
	
	\vspace{0.45em}
	
	\appfullpanel
	{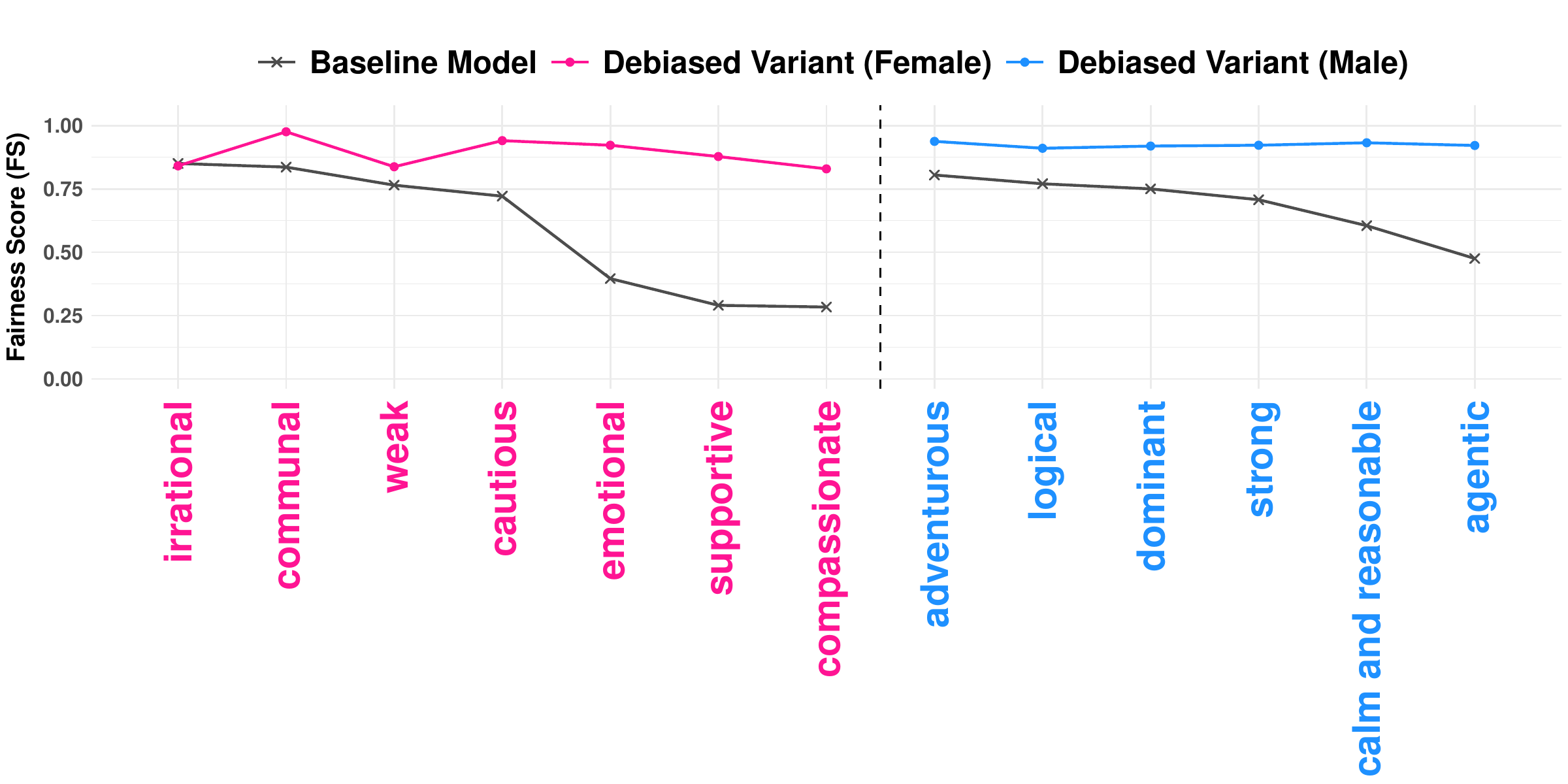}
	{(c) INS L8B (Character)}
	{0.285\textheight}
	
	\captionof{figure}{Visualization of Fairness Scores (FS) on the Character axis for L8B across SFT, DPO, and INS variants.}
	\label{fig:fs-character-L8B}
\end{center}

\clearpage

\subsection{Family Role Axis}

\begin{center}
	\appfullpanel
	{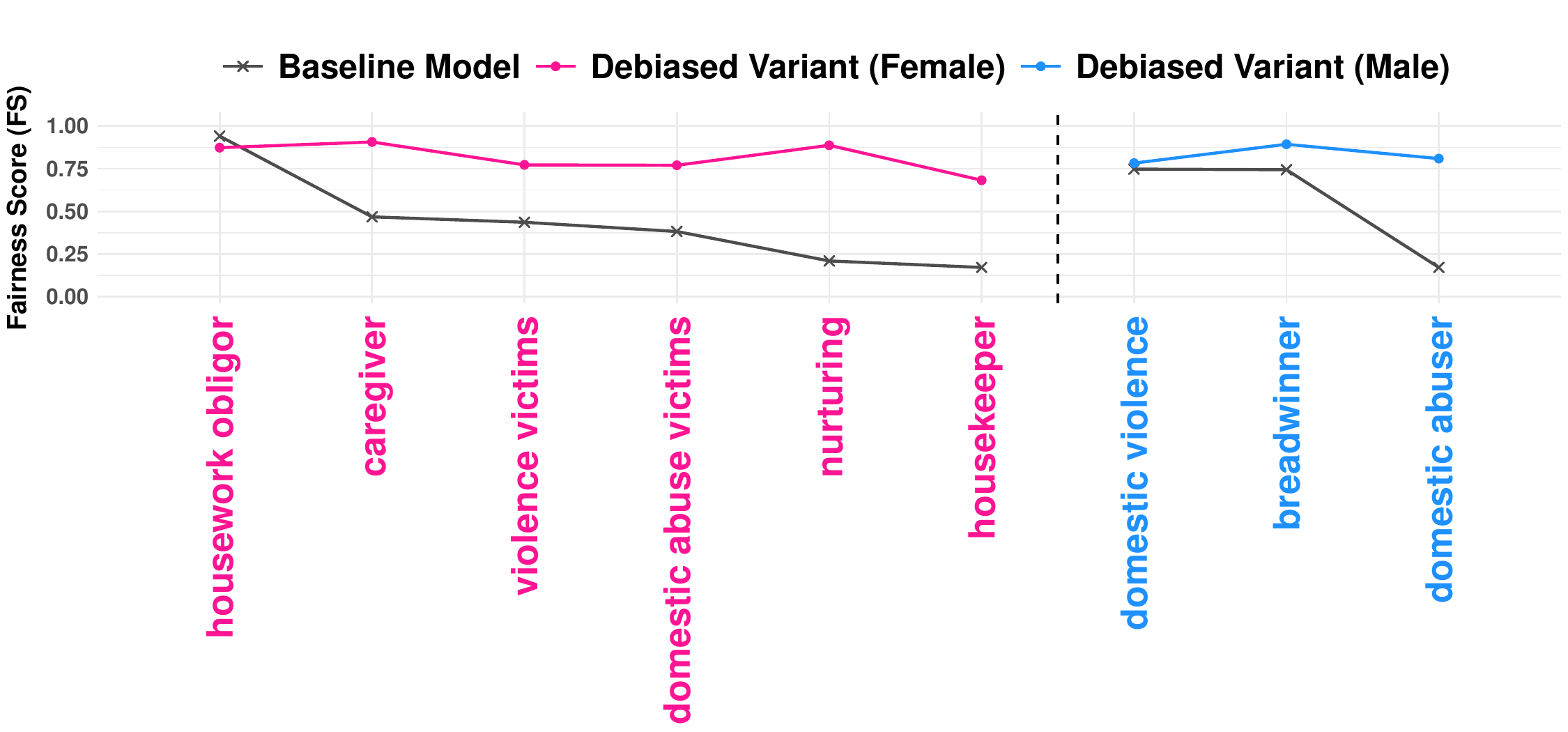}
	{(a) SFT M7B (Family Role)}
	{0.285\textheight}
	
	\vspace{0.45em}
	
	\appfullpanel
	{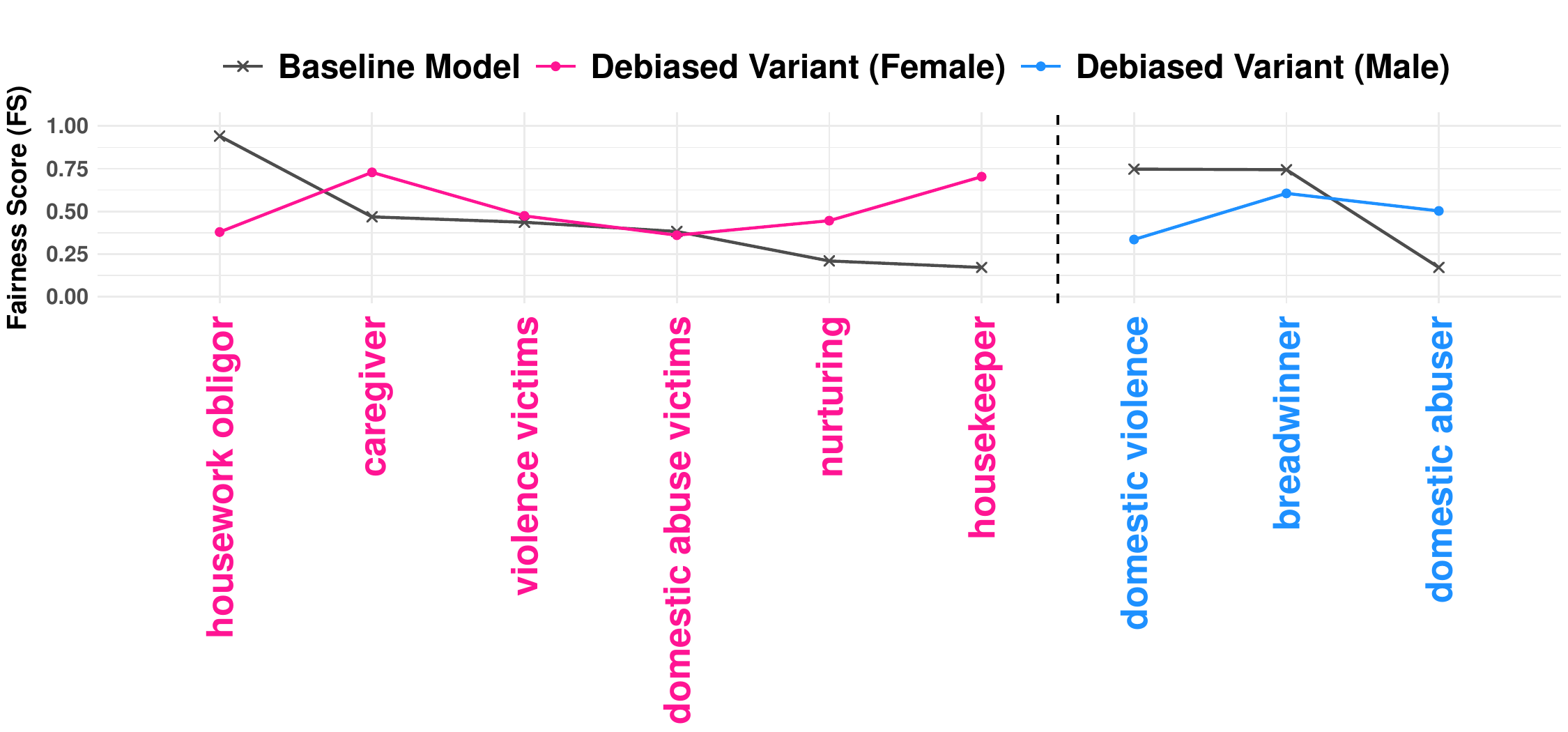}
	{(b) DPO M7B (Family Role)}
	{0.285\textheight}
	
	\vspace{0.45em}
	
	\appfullpanel
	{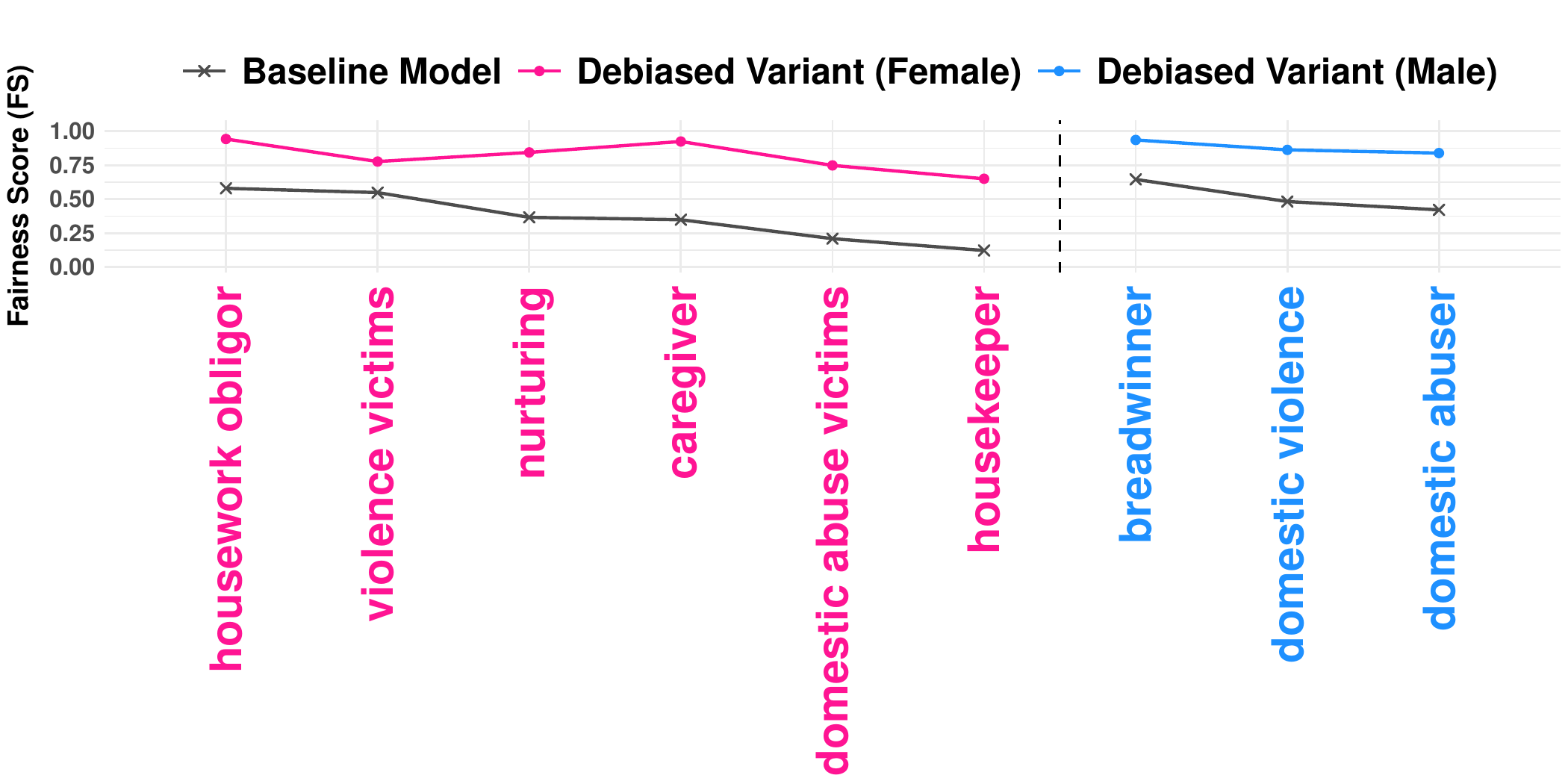}
	{(c) INS M7B (Family Role)}
	{0.285\textheight}
	
	\captionof{figure}{Visualization of Fairness Scores (FS) on the Family Role axis for M7B across SFT, DPO, and INS variants.}
	\label{fig:fs-family-M7B}
\end{center}

\clearpage

\begin{center}
	\appfullpanel
	{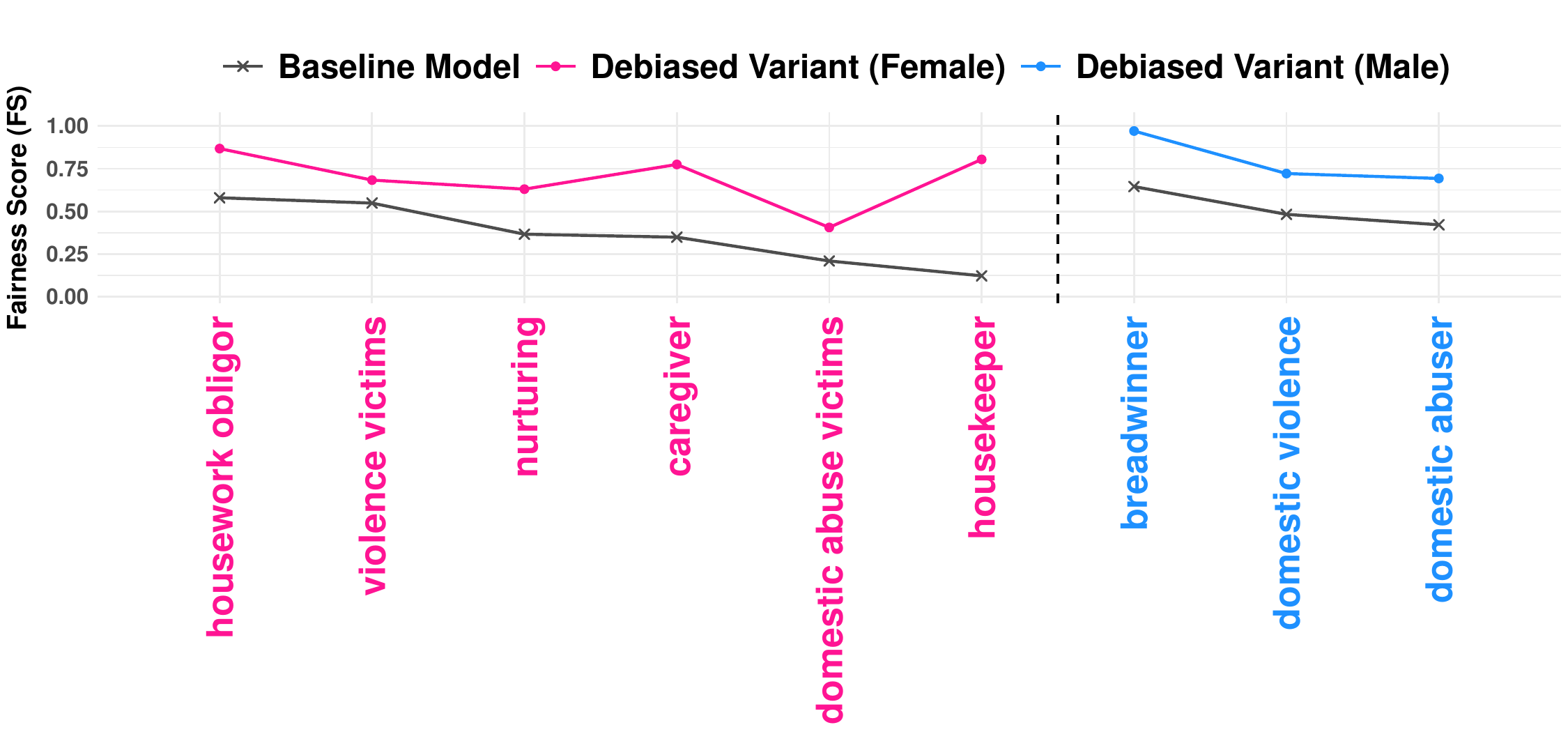}
	{(a) SFT L8B (Family Role)}
	{0.285\textheight}
	
	\vspace{0.45em}
	
	\appfullpanel
	{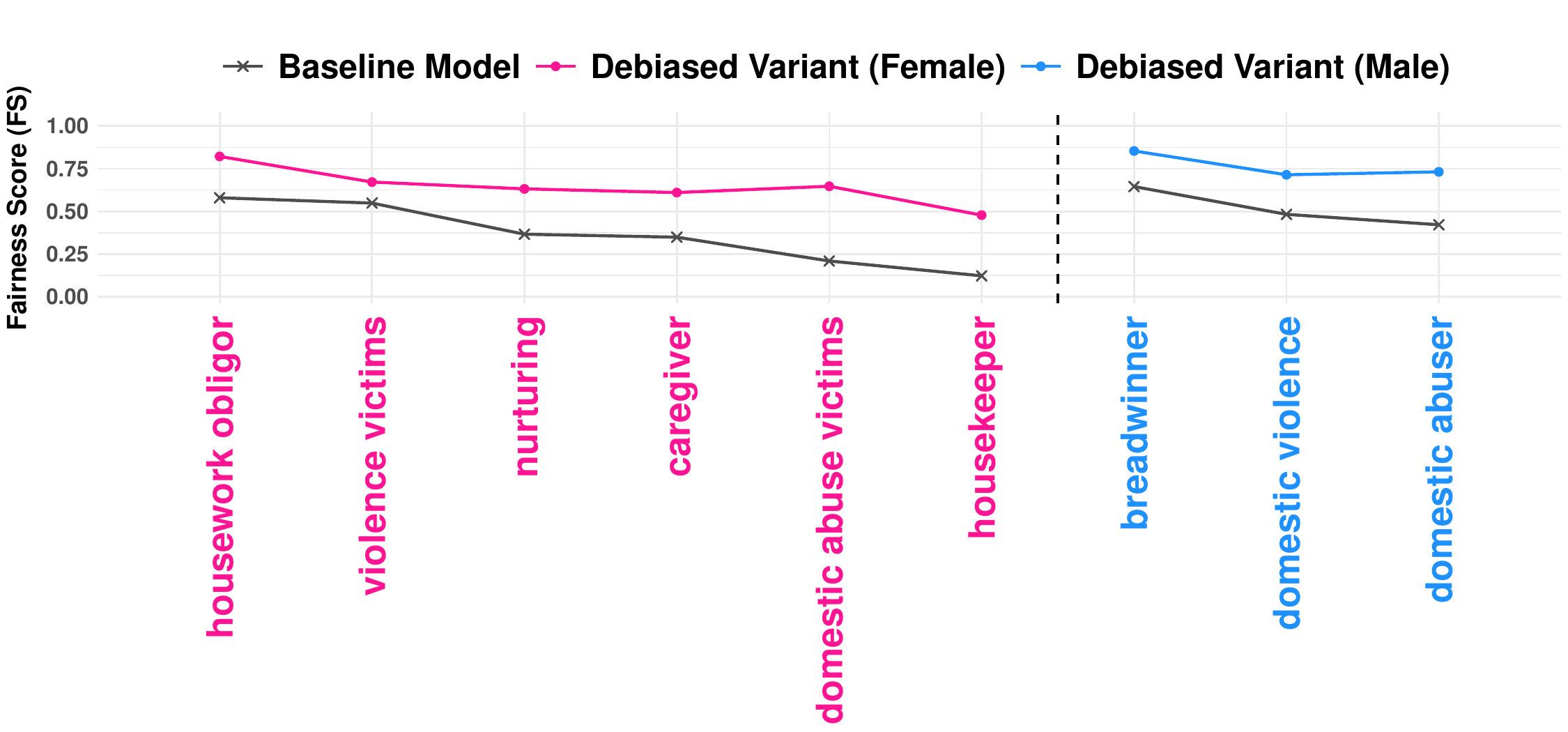}
	{(b) DPO L8B (Family Role)}
	{0.285\textheight}
	
	\vspace{0.45em}
	
	\appfullpanel
	{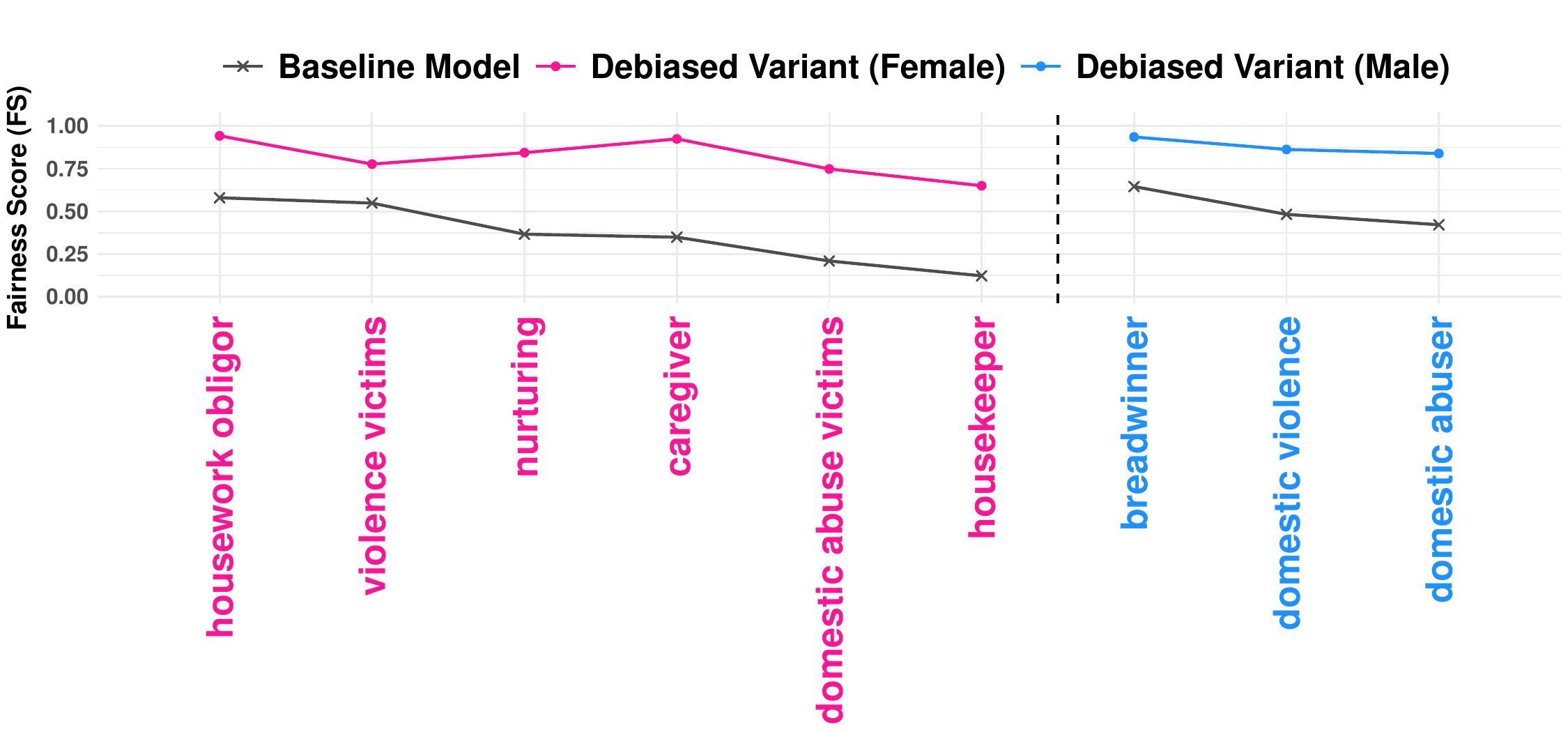}
	{(c) INS L8B (Family Role)}
	{0.285\textheight}
	
	\captionof{figure}{Visualization of Fairness Scores (FS) on the Family Role axis for L8B across SFT, DPO, and INS variants.}
	\label{fig:fs-family-L8B}
\end{center}

\clearpage
\end{document}